\documentclass[twoside,11pt]{article}
\makeatletter
\newif\if@abbrvbib\@abbrvbibfalse
\newif\if@usehyper\@usehyperfalse
\newif\if@preprint\@preprinttrue

\RequirePackage{epsfig}
\RequirePackage{amssymb}
\RequirePackage{natbib}
\RequirePackage{graphicx}

\if@usehyper
\RequirePackage[colorlinks=false,allbordercolors={1 1 1}]{hyperref}
\fi

\if@abbrvbib
\else
\fi

\bibpunct{(}{)}{;}{a}{,}{,}

\@twosidetrue \@mparswitchtrue \def\ds@draft{\overfullrule 5pt}

\def\@startsiction#1#2#3#4#5#6{\if@noskipsec \leavevmode \fi
   \par \@tempskipa #4\relax
   \@afterindenttrue
   \ifdim \@tempskipa <\z@ \@tempskipa -\@tempskipa \@afterindentfalse\fi
   \if@nobreak \everypar{}\else
     \addpenalty{\@secpenalty}\addvspace{\@tempskipa}\fi \@ifstar
     {\@ssect{#3}{#4}{#5}{#6}}{\@dblarg{\@sict{#1}{#2}{#3}{#4}{#5}{#6}}}}

\def\@sict#1#2#3#4#5#6[#7]#8{\ifnum #2>\c@secnumdepth
     \def\@svsec{}\else
     \refstepcounter{#1}\edef\@svsec{\csname the#1\endcsname}\fi
     \@tempskipa #5\relax
      \ifdim \@tempskipa>\z@
        \begingroup #6\relax
          \@hangfrom{\hskip #3\relax\@svsec\hskip 0.1em}
                    {\interlinepenalty \@M #8\par}
        \endgroup
       \csname #1mark\endcsname{#7}\addcontentsline
         {toc}{#1}{\ifnum #2>\c@secnumdepth \else
                      \protect\numberline{\csname the#1\endcsname}\fi
                    #7}\else
        \def\@svsechd{#6\hskip #3\@svsec #8\csname #1mark\endcsname
                      {#7}\addcontentsline
                           {toc}{#1}{\ifnum #2>\c@secnumdepth \else
                             \protect\numberline{\csname the#1\endcsname}\fi
                       #7}}\fi
     \@xsect{#5}}

\let\originalJMLRappendix\appendix
\renewcommand{\appendix}{
\originalJMLRappendix
\def\@sict##1##2##3##4##5##6[##7]##8{\ifnum ##2>\c@secnumdepth
     \def\@svsec{}\else
     \refstepcounter{##1}\edef\@svsec{\csname the##1\endcsname}\fi
     \@tempskipa ##5\relax
      \ifdim \@tempskipa>\z@
        \begingroup ##6\relax
          \@hangfrom{\hskip ##3\relax Appendix \@svsec.\hskip 0.1em}
                    {\interlinepenalty \@M ##8\par}
        \endgroup
       \csname ##1mark\endcsname{##7}\addcontentsline
         {toc}{##1}{\ifnum ##2>\c@secnumdepth \else
                      \protect\numberline{\csname the##1\endcsname}\fi
                    ##7}\else
        \def\@svsechd{##6\hskip ##3\@svsec ##8\csname ##1mark\endcsname
                      {##7}\addcontentsline
                           {toc}{##1}{\ifnum ##2>\c@secnumdepth \else
                             \protect\numberline{\csname the##1\endcsname}\fi
                       ##7}}\fi
     \@xsect{##5}}
}

\def\@sect#1#2#3#4#5#6[#7]#8{\ifnum #2>\c@secnumdepth
     \def\@svsec{}\else
     \refstepcounter{#1}\edef\@svsec{\csname the#1\endcsname\hskip 0.5em }\fi
     \@tempskipa #5\relax
      \ifdim \@tempskipa>\z@
        \begingroup #6\relax
          \@hangfrom{\hskip #3\relax\@svsec}{\interlinepenalty \@M #8\par}
        \endgroup
       \csname #1mark\endcsname{#7}\addcontentsline
         {toc}{#1}{\ifnum #2>\c@secnumdepth \else
                      \protect\numberline{\csname the#1\endcsname}\fi
                    #7}\else
        \def\@svsechd{#6\hskip #3\@svsec #8\csname #1mark\endcsname
                      {#7}\addcontentsline
                           {toc}{#1}{\ifnum #2>\c@secnumdepth \else
                             \protect\numberline{\csname the#1\endcsname}\fi
                       #7}}\fi
     \@xsect{#5}}

\def\section{\@startsiction{section}{1}{\z@}{-0.24in}{0.10in}
             {\large\bf\raggedright}}
\def\subsection{\@startsection{subsection}{2}{\z@}{-0.20in}{0.08in}
                {\normalsize\bf\raggedright}}
\def\subsubsection{\@startsection{subsubsection}{3}{\z@}{-0.18in}{0.08in}
                {\normalsize\sc\raggedright}}
\def\paragraph{\@startsiction{paragraph}{4}{\z@}{1.5ex plus
  0.5ex minus .2ex}{-1em}{\normalsize\bf}}
\def\subparagraph{\@startsiction{subparagraph}{5}{\z@}{1.5ex plus
  0.5ex minus .2ex}{-1em}{\normalsize\bf}}

\long\def\@makefntext#1{\@setpar{\@@par\@tempdima \hsize
             \advance\@tempdima-15pt\parshape \@ne 15pt \@tempdima}\par
             \parindent 2em\noindent \hbox to \z@{\hss{\@thefnmark}. \hfil}#1}

{\par\egroup\vskip 0.25ex}

{\par\egroup\vskip 0.25ex}

\newlength\aftertitskip     \newlength\beforetitskip
\newlength\interauthorskip  \newlength\aftermaketitskip

\def\maketitle{\par
 \begingroup
   \def\thefootnote{\fnsymbol{footnote}}
   \def\@makefnmark{\hbox to 0pt{$^{\@thefnmark}$\hss}}
   \@maketitle \@thanks
 \endgroup
\setcounter{footnote}{0}
 \let\maketitle\relax \let\@maketitle\relax
 \gdef\@thanks{}\gdef\@author{}\gdef\@title{}\let\thanks\relax}

\def\@startauthor{\noindent \normalsize\bf}
\def\@endauthor{}
\def\@starteditor{\noindent \small {\bf Editor:~}}
\def\@endeditor{\normalsize}
\def\@maketitle{\vbox{\hsize\textwidth
 \linewidth\hsize \vskip \beforetitskip
 {\begin{center} \Large\bf \@title \par \end{center}} \vskip \aftertitskip
 {\def\and{\unskip\enspace{\rm and}\enspace}%
  \def\addr{\small\it}%
  \def\email{\hfill\small\sc}%
  \def\name{\normalsize\bf}%
  \def\AND{\@endauthor\rm\hss \vskip \interauthorskip \@startauthor}
  \@startauthor \@author \@endauthor}
  \vskip \aftermaketitskip
  \if@preprint
  \else
  \noindent \@starteditor \@editor \@endeditor
  \vskip \aftermaketitskip
  \fi
}}

\def\editor#1{\gdef\@editor{#1}}

\def\firstpageno#1{\setcounter{page}{#1}}

\def\jmlrheading#1#2#3#4#5#6#7{\def\ps@jmlrtps{\let\@mkboth\@gobbletwo%
\if@preprint
\def\@oddhead{} 
\def\@oddfoot{\parbox[t]{\textwidth}{\raggedright \scriptsize \copyright #2 #7.\\[5pt]
License: CC-BY 4.0, see \url{https://creativecommons.org/licenses/by/4.0/}.\hfill}}%
\else
\def\@oddhead{\scriptsize Journal of Machine Learning Research #1 (#2) #3 \hfill Submitted #4; Published #5}%
\def\@oddfoot{\parbox[t]{\textwidth}{\raggedright \scriptsize \copyright #2 #7.\\[5pt]
License: CC-BY 4.0, see \url{https://creativecommons.org/licenses/by/4.0/}. Attribution requirements
are provided at \url{http://jmlr.org/papers/v#1/#6.html}.\hfill}}%
\fi

\def\@evenhead{}\def\@evenfoot{}}%
\thispagestyle{jmlrtps}}

\def\ShortHeadings#1#2{\def\ps@jmlrps{\let\@mkboth\@gobbletwo%
\def\@oddhead{\hfill {\small\upshape #1} \hfill}%
\def\@oddfoot{\hfill \small\rm \thepage \hfill}%
\def\@evenhead{\hfill {\small\upshape #2} \hfill}%
\def\@evenfoot{\hfill \small\rm \thepage \hfill}}%
\pagestyle{jmlrps}}

\def\figurecaption#1#2{\noindent\hangindent 40pt
                       \hbox to 36pt {\small\sl #1 \hfil}
                       \ignorespaces {\small #2}}

\long\def\@makecaption#1#2{
   \vskip 10pt
   \setbox\@tempboxa\hbox{#1: #2}
   \ifdim \wd\@tempboxa >\hsize               
       \begin{list}{#1:}{
       \settowidth{\labelwidth}{#1:}
       \setlength{\leftmargin}{\labelwidth}
       \addtolength{\leftmargin}{\labelsep}
        }\item #2 \end{list}\par   
     \else                                    
       \hbox to\hsize{\hfil\box\@tempboxa\hfil}
   \fi}

\newcommand{\BlackBox}{\rule{1.5ex}{1.5ex}}  
\ifdefined\proof
    \renewenvironment{proof}{\par\noindent{\bf Proof\ }}{\hfill\BlackBox\\[2mm]}
\else
    \newenvironment{proof}{\par\noindent{\bf Proof\ }}{\hfill\BlackBox\\[2mm]}
\fi
\newtheorem{example}{Example}
\newtheorem{theorem}{Theorem}
\newtheorem{lemma}[theorem]{Lemma}
\newtheorem{proposition}[theorem]{Proposition}
\newtheorem{remark}[theorem]{Remark}
\newtheorem{corollary}[theorem]{Corollary}
\newtheorem{definition}[theorem]{Definition}
\newtheorem{conjecture}[theorem]{Conjecture}
\newtheorem{axiom}[theorem]{Axiom}

\makeatother

\makeatletter
\let\proof\relax

\@for\cfmenv:=axiom,theorem,lemma,example,proposition,remark,corollary,definition,conjecture\do{%
  \expandafter\let\csname\cfmenv\endcsname\relax
  \expandafter\let\csname end\cfmenv\endcsname\relax
  \expandafter\let\csname c@\cfmenv\endcsname\relax}
\makeatother
\usepackage{amsmath,amsthm,amsfonts}
\usepackage{tikz}
\usetikzlibrary{arrows.meta}
\usepackage{comment}
\usepackage{booktabs,float,array}
\usepackage{algorithm}
\usepackage{algpseudocode}

\newtheorem{theorem}{Theorem}[section]
\newtheorem{lemma}[theorem]{Lemma}
\theoremstyle{remark}

\numberwithin{equation}{section}
\theoremstyle{plain}

\newtheorem{example}{Example}
\newtheorem{assumption}{Assumption}
\newtheorem{definition}{Definition}

\newtheorem{corollary}{Corollary}[section]

\newtheorem{proposition}{Proposition}[section]

\usepackage{bbm}

\usepackage[colorlinks=false,allbordercolors={1 1 1},hyperfootnotes=false]{hyperref}
\hypersetup{pdftitle={Conditional Flow Matching: Statistical Guarantees and Stability of Generation},pdfauthor={Ding Huang, Ting Li, and Jian Huang}}
\ShortHeadings{Conditional Flow Matching}{Huang, Li, and Huang}
\firstpageno{1}
\begin{document}
\thispagestyle{plain}
\newdimen\CFMfrontheight
\CFMfrontheight=480pt
\noindent\vbox to \CFMfrontheight{%
\hsize=\textwidth
\vskip 14pt
{\centering\fontsize{14}{17}\selectfont\bfseries
Conditional Flow Matching: Statistical Guarantees\\
and Stability of Generation\par}
\vskip 18pt
{\centering\normalsize\upshape
By Ding Huang\textsuperscript{\normalfont 1}, Ting Li\textsuperscript{\normalfont 2}
 and Jian Huang\textsuperscript{\normalfont 3}\par}
\vskip 13pt
{\centering\fontsize{9}{11}\selectfont\itshape
\textsuperscript{1}ByteDance Seed, Beijing, China\par
\href{mailto:huanhgding@bytedance.com}{\textup{huanhgding@bytedance.com}}\par
\vskip 4pt
\textsuperscript{2}Department of Statistics and Data Science,\\
Southern University of Science and Technology, Shenzhen, China\par
\href{mailto:liting@sustech.edu.cn}{\textup{liting@sustech.edu.cn}}\par
\vskip 4pt
\textsuperscript{3}Department of Data Science and Artificial Intelligence,\\
and Department of Applied Mathematics,\\
The Hong Kong Polytechnic University, Hong Kong, China\par
\href{mailto:j.huang@polyu.edu.hk}{\textup{j.huang@polyu.edu.hk}}\par}
\vfill
{\centering\bfseries Abstract\par}\vskip 7pt
{\small\leftskip=38pt\rightskip=38pt\parindent=1.5em
\noindent
When does accurate velocity regression imply accurate conditional generation? We analyze additive interpolation from a Gaussian reference using independent covariate--response pairs. We construct a ReLU velocity class with uniform response stability that retains the joint estimation rate for response-Lipschitz population fields. For loss weights with integrable reciprocal, this rate transfers to squared Wasserstein error. Under exponential tails and H\"older regularity, the rate depends on the intrinsic covariate dimension on a fixed smooth manifold and allows one auxiliary draw per observation. For Kullback--Leibler divergence, bounded velocity Jacobians alone allow persistent error. For Gaussian initial laws and weights with integrable reciprocal, if both fields have bounded values at zero, bounded continuous Jacobians and uniformly $s$-H\"older response divergences, $0<s\leq1$, the sharp exponent on squared velocity risk is $s/(1+s)$ in both directions. A finite neural construction using cubic splines realizes the square-root bound under additional response smoothness. For two known Gaussian components with a varying mixing weight, a finite collection of networks attains the minimax distribution rate under regular design and a nondegenerate H\"older ball. We also quantify the effect of auxiliary replication on fitted generators analytically and numerically.
\par}
\vfill
{\small\leftskip=20pt\rightskip=20pt\noindent
\par}
\vskip 1pt
}\par
\raggedbottom
\section{Introduction}

We estimate the conditional law of a response $Y_1\in\mathbb R^d$ given a covariate $X\in\mathbb R^k$ from independent paired observations. The observed covariate specifies the distribution to learn. Endpoint conditioning in flow matching supplies a regression label. We fit one velocity field jointly over covariates, response states and time, without evaluating a target density or requiring repeated responses at a covariate value.

Two examples explain why regression accuracy alone can be misleading. A velocity error concentrated where the loss weight is small can translate every generated point by one unit at vanishing cost. Even with unit weight, a smooth oscillatory velocity can move every point by a vanishing distance while its Jacobian distorts the density by an order-one factor. These examples lead to two questions. What stability can be built into the fitted class without losing the statistical rate? How rapidly can Kullback--Leibler (KL) divergence decrease under stronger regularity?

For an independent reference $Y_0\sim N(0,I_d)$, consider
\[
 Y_t=a(t)Y_0+b(t)Y_1,\qquad
 V_t=\dot a(t)Y_0+\dot b(t)Y_1,
 \qquad \boldsymbol v^*(x,y,t)=\mathbb E[V_t\mid X=x,Y_t=y].
\]
The schedules connect the reference and target laws. This population construction follows Gaussian interpolation flows \citep{gao2024gaussian}, conditional stochastic interpolation \citep{huang2023conditional}, and flow matching \citep{lipman2022flow,liu2022flow,albergo2023stochastic}. We measure velocity error by
\[
 \mathcal E_w(\boldsymbol f)
 =\int_0^1w(t)\mathbb E
 \|\boldsymbol f(X,Y_t,t)-\boldsymbol v^*(X,Y_t,t)\|^2\,\mathrm dt.
\]
Under weighted second moments, this is the excess population flow-matching loss. For a fitted field, the expectation uses fresh population variables conditional on all fitting randomness. Training may integrate over auxiliary reference and time variables or use $M$ fixed draws per observed pair; the independent sampling units remain the $n$ observed pairs.

Table \ref{tab_rate_scope} summarizes our results. We make three contributions.
\begin{itemize}
\item \emph{Statistical estimation.} Sections \ref{sec_theory}--\ref{sec_fm_intrinsic} give oracle inequalities under finite moments and exponential tails. For joint $\beta$-H\"older velocities the latter yield squared risk of order $n^{-2\beta/(2\beta+D)}$ up to logarithms and optimization error, under quantitative approximation on expanding domains. Here $D=k+d+1$, or $m+d+1$ on a fixed smooth $m$-dimensional covariate manifold. Time importance sampling also covers singular F\"ollmer labels under endpoint exponential moments.
\item \emph{Stable generation and sharp KL transfer.} Section \ref{sec_stable_generation} couples the learned flow to a characteristic of the population continuity equation. A finite minimum of shared ReLU networks preserves the estimation rate for squared Wasserstein loss when the population field is uniformly response-Lipschitz and $I_w=\int_0^1 w(t)^{-1}\,\mathrm dt<\infty$. Translations show why the weight matters. For fields with bounded values at zero, bounded response Jacobians and $s$-H\"older response divergences, we prove that the sharp power of $I_w\mathcal E_w$ for either KL loss is $s/(1+s)$. We give a finite neural class for $s=1$ and bounds for randomized Euler sampling.
\item \emph{Minimax distribution estimation in a structured model.} Section \ref{sec_lower_bounds} studies two known Gaussian components with an unknown $\beta$-H\"older mixing weight. Under regular design and a ball containing a neighborhood of the constant $1/2$, the minimax order for squared Wasserstein loss and each KL direction is $n^{-2\beta/(2\beta+d_X)}$, with $d_X=k$ or $m$. Exact flow matching over a finite collection of networks attains this order. Our bound for a larger sparse class includes logarithmic factors. Both upper bounds allow arbitrary covariate laws on the specified support.
\end{itemize}

\begin{table}[!htbp]
\centering\small
\caption{Estimation and generation guarantees. Risks average over covariates and fitting randomness; rates omit logarithms and optimization error. The transfer conditions must hold for the same fitted class as the statistical bound.}
\label{tab_rate_scope}
\label{tab_compatibility}
\begin{tabular}{@{}>{\raggedright\arraybackslash}p{.23\linewidth}>{\raggedright\arraybackslash}p{.25\linewidth}>{\raggedright\arraybackslash}p{.46\linewidth}@{}}
\toprule
Fitted class & Velocity upper rate & Expected terminal risk\\\midrule
Grid-based ReLU field & $R_n(D)$ & Squared $W_2\lesssim R_n(D)$ under uniform population response-Lipschitz control.\\[4pt]
Cubic spline network & $R_n(D)$ & Squared $W_2\lesssim R_n(D)$ and both KL directions $\lesssim\sqrt{R_n(D)}$ under the response bounds of Corollary \ref{cor_smooth_class}.\\[4pt]
Known-component mixture & $R_n(d_X)$ & Squared $W_2$ and both KL directions $\lesssim R_n(d_X)$. The finite class is minimax under the design and ball conditions of Theorem \ref{thm_shape_mixture}(c).\\
\bottomrule
\end{tabular}
\par\smallskip\parbox{\linewidth}{\footnotesize $R_n(p)=n^{-2\beta/(2\beta+p)}$, $D=d_X+d+1$, and $d_X=k$ or $m$. The first two rows assume exponential tails, quantitative approximation growth and $\int_0^1 w^{-1}<\infty$. There $\beta$ describes joint velocity regularity. In the last row it describes the mixing weight as a function of the covariate.}
\end{table}

Clean-response prediction \citep{li2025back} is an equivalent parameterization with the appropriate schedule-dependent weight. We use this identity to enforce cancellation at a singular endpoint. Section \ref{sec_existing_works} compares the general upper bounds with existing results. Section \ref{sec_experiments} derives the exact risk of a fitted Gaussian model as a function of the simulation budget and compares mixture fits with regression and maximum likelihood. Table \ref{tab_notation} in the supplement collects the notation.

\section{Additive conditional interpolation and flow matching}
\label{sec_framework}

Let $(X,Y_1)\in\mathcal X\times\mathbb R^d$, with $\mathcal X\subseteq\mathbb R^k$ Borel. Write $P_U=\mathcal L(U)$ and $P_{U\mid X=x}=\mathcal L(U\mid X=x)$. All conditional statements hold for $P_X$-almost every $x$. The Gaussian interpolation flow \citep{gao2024gaussian} below is a special case of conditional stochastic interpolation \citep{huang2023conditional}. The regression identity and the Wasserstein comparison allow singular targets.

\subsection{Additive interpolation and conditional velocity field}
\label{sub_CSI}
\label{sub_additive_interpolation}
Let $Y_0\sim N(0,I_d)$ be independent of $(X,Y_1)$. Define
\begin{equation}
\label{cond_stoch_interp_equa}
\csname ltx@label\endcsname{interpb}
 Y_t=a(t)Y_0+b(t)Y_1,
 \qquad 0\leq t\leq1,
\end{equation}
where $a,b:[0,1]\to\mathbb R$ are deterministic scalar schedules.

\begin{assumption}[Endpoint conditions]
\label{assumption0}
The endpoint coefficients satisfy $a(0)=1$, $a(1)=0$, $b(0)=0$, and $b(1)=1$.

\end{assumption}

\begin{definition}[Additive conditional stochastic interpolation]
\label{cond_stoch_interp}
\label{def_additive_interpolation}
Under Assumption \ref{assumption0} and the independence conditions above, the family $\{P_{Y_t\mid X}:0\leq t\leq1\}$ defined by (\ref{cond_stoch_interp_equa}) is an additive conditional stochastic interpolation between $P_{Y_0}$ and $P_{Y_1\mid X}$.
\end{definition}

\begin{assumption}[Time regularity and integrability]
\label{assumption0b}
(a) The schedules $a,b$ are absolutely continuous on $[0,1]$.
(b) The interpolation velocity satisfies
\[
 \int_0^1 \mathbb E\|\dot a(t)Y_0+\dot b(t)Y_1\|\,\mathrm{d}t<\infty.
\]
Dots denote measurable versions of almost-everywhere derivatives. Since $\dot a,\dot b\in L^1$, a finite first moment of $Y_1$ suffices for (b).
\end{assumption}

The interpolation velocity supplies the regression label
\begin{equation}
\label{fm_state_target}
 V_t=\dot a(t)Y_0+\dot b(t)Y_1.
\end{equation}
\begin{definition}[Conditional velocity field]
\label{defi1}
For an independent $T\sim\operatorname{Unif}(0,1)$, Assumption \ref{assumption0b} gives $\mathbb E\|V_T\|<\infty$. Choose a jointly measurable $\boldsymbol v^*$ with $\boldsymbol v^*(X,Y_T,T)=\mathbb E[V_T\mid X,Y_T,T]$. Equivalently, for almost every $t$,
\begin{equation}
\label{drif_equa}
\csname ltx@label\endcsname{drif_equa2}
 \boldsymbol v^*(x,y,t)
 =\mathbb E[\dot a(t)Y_0+\dot b(t)Y_1
                  \mid X=x,Y_t=y].
\end{equation}
The law of $(X,Y_T,T)$ is the time average of the laws of $(X,Y_t,t)$. Hence versions agree almost surely at almost every time. Regression depends only on this equivalence class. A deterministic ODE sampler requires a suitable representative.
\end{definition}

Write $\boldsymbol v_x^*(y,t)=\boldsymbol v^*(x,y,t)$ and $\rho_x^*(y,t)$ for the conditional state density when it exists.

\subsection{Basic properties}
\label{sub_CSIb}

\begin{lemma}[Gaussian smoothing and velocity representation]
\label{lem_gaussian_reference_identities}
The following conditional identity corresponds to \citet[Remark 3.5, Eq.~(3.7)]{gao2024gaussian}.
At every fixed time with $a(t)\ne0$, the conditional state law satisfies
\[
 \mathcal L(Y_t\mid X=x)
 =\mathcal L(b(t)Y_1\mid X=x)*N(0,a(t)^2I_d)
\]
for $P_X$-almost every $x$, and has a strictly positive $C^\infty$ density in $y$. If $\mathbb E\|Y_1\|<\infty$, let $m_1(x,y,t)=\mathbb E[Y_1\mid X=x,Y_t=y]$. Under Assumption \ref{assumption0b}, for almost every time with $a(t)\ne0$, a version of the velocity field is
\begin{equation}
\label{gaussian_reference_drift}
 \boldsymbol v^*(x,y,t)
 =\frac{\dot a(t)}{a(t)}y+
 \left\{\dot b(t)-\frac{\dot a(t)}{a(t)}b(t)\right\}m_1(x,y,t).
\end{equation}
These identities do not assume a Gaussian target law.
\end{lemma}

The proof is in Appendix \ref{app_gaussian_identities}.

Appendix \ref{app_gaussian_identities} gives the corresponding conditional score and posterior covariance identities. Gaussian smoothing acts on the response only and can degenerate at the terminal time. The conditional-expectation definition still applies at admissible times with $a(t)=0$. In particular the target may be singular. A score computed by substituting a fitted conditional mean into (\ref{conditional_tweedie_identity}) need not equal the score of the fitted ODE law used in Section \ref{sub_generation_kl}.

\begin{theorem}[Transport equation for additive interpolation]
\label{pro_b}
Under Assumptions \ref{assumption0}--\ref{assumption0b}, let $Y_t$ be the additive interpolation (\ref{interpb}) and choose $\mu_{t,x}$ as the time marginals of a regular conditional law of the continuous interpolation path given $X=x$. Outside one $P_X$-null set, $t\mapsto\mu_{t,x}$ is narrowly continuous and, for every $0\leq s\leq t\leq1$ and every $\varphi\in C_c^1(\mathbb R^d)$,
\[
 \int\varphi\,\mathrm{d}\mu_{t,x}-\int\varphi\,\mathrm{d}\mu_{s,x}
 =\int_s^t\!\int\nabla\varphi(y)^\top\boldsymbol v^*(x,y,u)
                        \,\mu_{u,x}(\mathrm{d}y)\,\mathrm{d}u.
\]
Here $\mu_{0,x}=P_{Y_0}$ and $\mu_{1,x}=\mathcal L(Y_1\mid X=x)$. Narrow continuity means continuity of integrals against bounded continuous functions. In particular, the test-function expectation is absolutely continuous and
\[
 \frac{\mathrm{d}}{\mathrm{d}t}\int\varphi\,\mathrm{d}\mu_{t,x}
 =\int\nabla\varphi(y)^\top\boldsymbol v^*(x,y,t)\,\mu_{t,x}(\mathrm{d}y)
\]
for almost every $t$ (the exceptional times may depend on $x,\varphi$).
Where densities exist, this is the distributional transport equation
\begin{equation}
\label{tp_equa}
 \partial_t\rho_x^*+\nabla_y\cdot(\boldsymbol v_x^*\rho_x^*)=0.
\end{equation}
It holds classically when the density and flux have the corresponding derivatives.
\end{theorem}
Appendix \ref{app_csi_properties} proves this conditional measure-valued form of \citet[Theorem 3.1]{gao2024gaussian}.

Replacing $V_t$ by its conditional mean preserves the average rate of change of every smooth observable, since $\nabla\varphi(Y_t)$ depends only on the state. The covariate indexes the transport problem and stays fixed. Section \ref{sec_stable_generation} uses this measure-valued identity even when the population ODE has no specified deterministic flow.

\subsection{Schedule examples}

\begin{example}[Linear and standard trigonometric schedules]
\label{ex_basic_schedules}
\label{def_rectflow}
Linear interpolation $(a,b)=(1-t,t)$ gives rectified flow \citep{liu2022flow} with $V_t=Y_1-Y_0$. The trigonometric schedules $(a,b)=(\cos(\pi t/2),\sin(\pi t/2))$ satisfy $a^2+b^2=1$. For $m_{Y,2}=\mathbb E\|Y_1\|^2<\infty$, independence gives
\[
 \int_0^1\mathbb E\|V_t\|^2\,\mathrm dt
 =\begin{cases}
 d+m_{Y,2},&\text{linear schedules},\\
 \dfrac{\pi^2}{8}(d+m_{Y,2}),&\text{trigonometric schedules}.
 \end{cases}
\]
Both permit unweighted regression.
\end{example}

\begin{example}[F\"ollmer reference schedule]
\label{ex1}
For $(a,b)=(\sqrt{1-t^2},t)$ as in \citet[Table 1]{gao2024gaussian}, the schedules are absolutely continuous and
\[
 V_t=-\frac{tY_0}{\sqrt{1-t^2}}+Y_1,\qquad
 \mathbb E\|V_t\|^2=\frac{dt^2}{1-t^2}+m_{Y,2}.
\]
Here $m_{Y,2}=\mathbb E\|Y_1\|^2$ as above. Even for finite $m_{Y,2}$, the unweighted integral diverges. Section \ref{sub_fm_importance_time} handles this singularity. If $Y_1\mid X=x\sim N(0,I_d)$, the state is stationary and Gaussian conditioning gives $\boldsymbol v^*=0$.
\end{example}

\subsection{ODE identification and generation}
\label{estimation}
\label{sub_ode}

Generation uses a fresh reference draw and the velocity field. Its trajectories need not coincide with interpolation paths, which also use a target endpoint.

\begin{definition}[Conditional Gaussian interpolation flow]
\label{def_flow}
The population flow associated with (\ref{interpb}) and its velocity field (\ref{drif_equa}) solves
\begin{equation}
\label{flow_equa}
 \mathrm{d}Z_{t,x}=\boldsymbol v^*(x,Z_{t,x},t)\,\mathrm{d}t,
 \qquad Z_{0,x}\sim N(0,I_d),\quad 0\leq t\leq1,
\end{equation}
whenever this equation defines a measurable flow with absolutely continuous paths.
\end{definition}

Interpolation and ODE laws satisfy the same continuity equation when the chain rule and expectation interchange are justified. Uniqueness then identifies their marginals; the following conditions suffice.

\begin{proposition}[ODE identification for additive interpolation]
\label{prop_ode_identification}
Under Assumptions \ref{assumption0}--\ref{assumption0b}, suppose the jointly measurable velocity field has a representative satisfying, for $P_X$-almost every $x$ and almost every $t$,
\[
 \|\boldsymbol v^*(x,y,t)-\boldsymbol v^*(x,z,t)\|
       \leq L_x(t)\|y-z\|,\qquad
 \|\boldsymbol v^*(x,0,t)\|\leq q_x(t),\qquad y,z\in\mathbb R^d,
\]
where $L_x,q_x\geq0$ are measurable in $(x,t)$ and
$\int_0^1\{L_x(t)+q_x(t)\}\,\mathrm{d}t<\infty$.
Then (\ref{flow_equa}) has a unique global absolutely continuous solution for every initial value and almost every $x$. Its flow map is jointly measurable, and
\[
 \mathcal L(Z_{t,x})=\mu_{t,x}=\mathcal L(Y_t\mid X=x),
 \qquad 0\leq t\leq1,
\]
using the conditional versions of Theorem \ref{pro_b}.
\end{proposition}

Appendix \ref{app_ode_identification} gives the proof.
The proposition justifies sampling with the population field. It identifies the time marginals, while individual ODE trajectories may differ from interpolation paths. Section \ref{sec_stable_generation} uses a weaker representation for error bounds.

The full-interval criterion has a definite support restriction. Forward and backward Gronwall bounds make the terminal map a bi-Lipschitz homeomorphism of $\mathbb R^d$:
\[
 e^{-\int_0^1L_x}\|z-z'\|
 \leq\|\Phi_{1,0,x}(z)-\Phi_{1,0,x}(z')\|
 \leq e^{\int_0^1L_x}\|z-z'\|.
\]
Its Gaussian pushforward is therefore absolutely continuous with full support. Bounded-support and singular targets require a different terminal-flow argument, such as the example below, or early stopping as in Proposition \ref{prop_generation_early_stopping}. The interpolation and regression identities remain available for such targets.

\begin{example}[A singular velocity field with a continuous terminal flow]
\label{ex_collapsing_flow}
Let $Y_0\sim N(0,1)$, $Y_1=0$, and $Y_t=(1-t)Y_0$, independently of $X$. Then $V_t=-Y_0$ has finite second moments, but
\[
 \boldsymbol v^*(y,t)=-y/(1-t),\qquad Z_t=(1-t)Z_0,\qquad t<1.
\]
Although $(1-t)^{-1}$ is not integrable, the unique forward paths extend absolutely continuously to $Z_1=0$. Any finite field value at $t=1$ gives the same almost-everywhere ODE. Thus Proposition \ref{prop_ode_identification} is not necessary, and velocity moments do not imply endpoint regularity.
\end{example}

Appendix \ref{app_identification_examples} gives sufficient conditions for Gaussian targets and checks based on posterior covariance.

For a fitted velocity field $\widehat{\boldsymbol v}_n$, generation solves
\begin{equation}
\label{fm_learned_ode}
 \mathrm{d}\widehat Z_{t,x}
 =\widehat{\boldsymbol v}_n(x,\widehat Z_{t,x},t)\,\mathrm{d}t,
 \qquad \widehat Z_{0,x}\sim N(0,I_d).
\end{equation}
Let $\mathcal G_n$ be the sigma-field generated by the observations and all fitting randomness, including auxiliary training draws and optimization randomness. The sampling reference is independent of $\mathcal G_n$ and of a fresh covariate. For fixed $x$, define the random fitted law
\[
 \widehat\mu_{n,t,x}:=\mathcal L(\widehat Z_{t,x}\mid\mathcal G_n).
\]
Equivalently, for a fresh covariate $X$, this is the law of $\widehat Z_{t,X}$ conditional on $\mathcal G_n,X=x$. When the ODE exists through time one, $\widehat\mu_{n,1,x}$ estimates the target law and remains conditional on fitting randomness. Section \ref{sec_stable_generation} bounds its Wasserstein and, under additional hypotheses, KL error. Those bounds concern the exact fitted ODE; numerical integration contributes a separate error.

\subsection{Population flow-matching objective}
\label{sub_fm_population}

Let $w:(0,1)\to(0,\infty)$ be a measurable time weight, and define the weighted state measure
\[
 Q_w(\mathrm{d}x,\mathrm{d}y,\mathrm{d}t)
 :=w(t)P_{X,Y_t}(\mathrm{d}x,\mathrm{d}y)\,\mathrm{d}t,
 \qquad P_{X,Y_t}:=\mathcal L(X,Y_t).
\]
We assume the weighted second moment
\begin{equation}
\label{fm_moment_condition}
 \int_0^1 w(t)\mathbb E\|\dot a(t)Y_0+\dot b(t)Y_1\|^2\,\mathrm{d}t<\infty.
\end{equation}
Under the endpoint conditions and absolute continuity this implies $\mathbb E\|Y_1\|^2<\infty$. Indeed $\int_0^1\dot b=1$, so at some time with $\dot b\ne0$ the velocity is square-integrable. Subtract $\dot a Y_0$ to obtain the claim. Conversely, for square-integrable endpoints use $\mathbb E\|V_t\|^2=d|\dot a|^2+m_{Y,2}|\dot b|^2$ to check (\ref{fm_moment_condition}).
\begin{lemma}[Weighted regression and excess risk]
\label{lemma_loss}
Under Assumptions \ref{assumption0}--\ref{assumption0b} and (\ref{fm_moment_condition}), for a measurable vector field $\boldsymbol{f}:\mathcal{X}\times\mathbb{R}^d\times[0,1]\to\mathbb{R}^d$ with $\boldsymbol f\in L^2(Q_w;\mathbb R^d)$, consider
\begin{equation}
\label{fm_population_loss}
\csname ltx@label\endcsname{Lb}
 \mathcal{L}_{\mathrm{FM},w}(\boldsymbol{f})
 =\int_0^1 w(t)\mathbb E\|V_t-\boldsymbol{f}(X,Y_t,t)\|^2\,\mathrm{d}t.
\end{equation}
The conditional velocity belongs to $L^2(Q_w;\mathbb R^d)$, and the excess-risk identity is
\begin{align}
\label{fm_excess_risk}
 \mathcal{L}_{\mathrm{FM},w}(\boldsymbol{f})
 -\mathcal{L}_{\mathrm{FM},w}(\boldsymbol{v}^*)
 &=\int_0^1 w(t)\mathbb E\|\boldsymbol{f}(X,Y_t,t)-\boldsymbol{v}^*(X,Y_t,t)\|^2\,\mathrm{d}t.
\end{align}
Consequently, $\boldsymbol v^*$ is the unique minimizer up to $Q_w$-almost-everywhere equality. The unweighted case uses $w\equiv1$ and requires the corresponding finite integrated second moment.
\end{lemma}
The proof in Supplement \ref{app_csi_properties} uses conditional orthogonality. The unweighted characterization appears in \citet[Lemma 2.4]{huang2023conditional}.

\subsection{Conditional-mean parameterization of the velocity field}
\label{sub_fm_denoising}

Equation (\ref{gaussian_reference_drift}) permits clean-response prediction followed by known schedule coefficients, as advocated by \citet{li2025back}. Its exact relation to velocity fitting is as follows.

\begin{proposition}[Conditional-mean parameterization and exact loss equivalence]
\label{prop_conditional_mean_equivalence}
Retain Assumptions \ref{assumption0}--\ref{assumption0b}. Assume $\mathbb E\|Y_1\|^2<\infty$, (\ref{fm_moment_condition}), and $a(t)\ne0$ for almost every $t\in(0,1)$. At times where the derivatives exist and $a(t)\ne0$, set
\begin{equation}
\label{denoising_schedule_coefficients}
 \alpha(t)=\frac{\dot a(t)}{a(t)},\qquad
 \kappa(t)=\dot b(t)-\alpha(t)b(t),\qquad
 \boldsymbol f_m(x,y,t)=\alpha(t)y+\kappa(t)m(x,y,t).
\end{equation}
Values on the remaining null set of times do not affect the integrated objectives. Lemma \ref{lem_gaussian_reference_identities} gives $\boldsymbol v^*=\boldsymbol f_{m_1}$, where $m_1(x,y,t)=\mathbb E[Y_1\mid X=x,Y_t=y]$. For any measurable predictor $m$, the pointwise loss identity is
\begin{equation}
\label{denoising_sample_identity}
 \|V_t-\boldsymbol f_m(X,Y_t,t)\|^2
 =\kappa(t)^2\|Y_1-m(X,Y_t,t)\|^2.
\end{equation}
Consequently,
\begin{equation}
\label{denoising_population_loss}
 \mathcal L_{\mathrm{FM},w}(\boldsymbol f_m)
 =\int_0^1 w(t)\kappa(t)^2
   \mathbb E\|Y_1-m(X,Y_t,t)\|^2\,\mathrm{d}t.
\end{equation}
The loss identity also holds for nonnegative infinite losses. Its excess risk satisfies
\begin{align}
\label{denoising_excess_risk}
 \mathcal L_{\mathrm{FM},w}(\boldsymbol f_m)
       -\mathcal L_{\mathrm{FM},w}(\boldsymbol v^*)\nonumber
 &=\int_0^1 w(t)\mathbb E\|\boldsymbol f_m(X,Y_t,t)
                         -\boldsymbol v^*(X,Y_t,t)\|^2\,\mathrm{d}t\nonumber\\
 &=\int_0^1 w(t)\kappa(t)^2
            \mathbb E\|m(X,Y_t,t)-m_1(X,Y_t,t)\|^2\,\mathrm{d}t.
\end{align}
The same identity holds conditional on the fitting data and randomness for a fitted $m$, with expectations evaluated on a fresh population draw.
\end{proposition}
The proof is in Appendix \ref{app_gaussian_identities}.

For linear interpolation $\boldsymbol f_m=(m-y)/(1-t)$ and $\kappa=(1-t)^{-1}$. For the F\"ollmer schedule $\kappa=(1-t^2)^{-1}$. Thus a uniformly small prediction error need not have a finite weighted velocity risk. If $w(t)\asymp(1-t)^\omega$, $|\kappa(t)|\asymp(1-t)^{-1}$ and the mean squared prediction error relative to $m_1$ is $O((1-t)^{2\gamma})$, a sufficient condition for integrability at one is
\begin{equation}
\label{endpoint_prediction_decay}
  \gamma>(1-\omega)/2.
\end{equation}
For linear interpolation parameterize the predictor by
\begin{equation}
\label{fm_mean_residual_construction}
 \mathcal M_n=\{m_{\boldsymbol f}:\boldsymbol f\in\mathcal F_n\},\qquad
 m_{\boldsymbol f}(x,y,t)=y+(1-t)\boldsymbol f(x,y,t).
\end{equation}
The induced field equals $\boldsymbol f$ for $t<1$ and inherits its endpoint extension when continuous. Its output bound and complexity are exactly those of the original velocity class. The predictor itself can grow linearly in $y$. Appendix \ref{sub_fm_denoising_statistics} treats more general classes.

\subsection{Estimation from the observed sample}
\label{sub_fm_sample}
Let $S_n=\{(X_i,\mathsf{Y}_i):i=1,\ldots,n\}$ be independent copies of $(X,Y_1)$, with $\mathsf{Y}_i$ denoting the $i$th observed response and $Y_1$ the population endpoint; $\mathsf{Y}_{i,j}$ denotes response coordinate $j$.

Let $\mathcal F_n=\{\boldsymbol v_{\boldsymbol\theta}:\boldsymbol\theta\in\Theta_n\}$ be a deterministic network class mapping $(x,y,t)\in\mathbb R^{k+d+1}$ to $\mathbb R^d$. Assume simultaneous finite empirical losses on one probability-one event and a measurable approximate minimizer. Sufficient conditions are a nonempty compact parameter set in a fixed architecture, joint measurability and parameter continuity, uniformly bounded outputs, $0<w\leq\overline w<\infty$, and (\ref{fm_moment_condition}); see Appendix \ref{app_empirical_minimizers}.

For observation $(X_i,\mathsf{Y}_i)$ and fixed $t$, draw $Z\sim N(0,I_d)$ independently of $S_n$, and set
\begin{align}
\label{fm_sample_pair}
 \widetilde Y_{i,t}&=a(t)Z+b(t)\mathsf{Y}_i, &
 \widetilde V_{i,t}&=\dot a(t)Z+\dot b(t)\mathsf{Y}_i.
\end{align}
The empirical flow matching objective, with auxiliary randomness integrated out, is
\begin{equation}
\label{fm_empirical_loss}
 \widehat{\mathcal{L}}_{n,w}(\boldsymbol{\theta})
 =\frac1n\sum_{i=1}^n
 \int_0^1 w(t)\mathbb E_Z\big[\|\widetilde V_{i,t}-\boldsymbol{v}_{\boldsymbol{\theta}}(X_i,\widetilde Y_{i,t},t)\|^2
 \mid S_n\big]\,\mathrm{d}t.
\end{equation}
For a prescribed optimization tolerance $\varepsilon_{\mathrm{opt}}\geq0$, define an approximate empirical minimizer by
\begin{equation}
\label{fm_estimator}
 \widehat{\mathcal{L}}_{n,w}(\widehat{\boldsymbol{\theta}}_n)
 \leq\inf_{\boldsymbol{\theta}\in\Theta_n}
       \widehat{\mathcal{L}}_{n,w}(\boldsymbol{\theta})+\varepsilon_{\mathrm{opt}},
 \qquad
 \widehat{\boldsymbol{v}}_n=\boldsymbol{v}_{\widehat{\boldsymbol{\theta}}_n}.
\end{equation}

Equation (\ref{fm_empirical_loss}) integrates out time and reference randomness. For fixed simulation, draw $Z_{ij}\sim N(0,I_d)$ and $T_{ij}\sim\operatorname{Unif}(0,1)$ independently across $i,j$, mutually independently, and independently of $S_n$, and hold them fixed during fitting. Define
\begin{equation}
\label{fm_simulated_squared_objective}
 \widehat{\mathcal L}_{n,w}^{(M)}(\boldsymbol\theta)
 =\frac1{nM}\sum_{i=1}^n\sum_{j=1}^M
 w(T_{ij})\|\widetilde V_{ij}
 -\boldsymbol v_{\boldsymbol\theta}(X_i,\widetilde Y_{ij},T_{ij})\|^2,
\end{equation}
Here $(\widetilde Y_{ij},\widetilde V_{ij})$ is (\ref{fm_sample_pair}) at $(Z_{ij},T_{ij})$. The conditional expectation given $S_n$ equals (\ref{fm_empirical_loss}). The identity (\ref{denoising_sample_identity}) holds for each simulated term. Appendix \ref{app_fm_training_algorithm} distinguishes this objective from fresh-minibatch training.

\section{Statistical guarantees for conditional velocity estimation}
\label{sec_theory}

We study both empirical objectives of Section \ref{sec_framework} under Assumptions \ref{assumption0}--\ref{assumption0b}. Throughout, $V_t=\dot a(t)Y_0+\dot b(t)Y_1$.

Throughout Sections \ref{sec_theory} and \ref{sec_fm_intrinsic}, $0<w(t)\leq\overline w<\infty$ for almost every $t\in(0,1)$, and empirical minimizers and the suprema below are assumed measurable. The tolerance $\varepsilon_{\mathrm{opt}}\geq0$ is deterministic; a random tolerance enters expectation bounds through its expectation. We measure velocity error by
\begin{equation}
\label{fm_analysis_risk}
 \mathcal E_w(\boldsymbol f)
 :=\|\boldsymbol f-\boldsymbol v^*\|_{L^2(Q_w;\mathbb R^d)}^2
 =\int_0^1 w(t)\mathbb E\|\boldsymbol f(X,Y_t,t)-\boldsymbol v^*(X,Y_t,t)\|^2\,\mathrm{d}t.
\end{equation}
Here $Q_w$ and $\mathcal G_n$ are defined in Section \ref{sec_framework}. Inner expectations use a fresh population draw at fixed $t$, conditional on $\mathcal G_n$ for fitted fields. Outer $\mathbb E$ averages over observations and all fitting randomness; $\mathbb E_X$ averages only over a fresh covariate. By (\ref{fm_excess_risk}), $\mathcal E_w$ is excess population loss.

Unqualified vector norms are Euclidean. For a set $\mathcal U\subseteq\mathbb R^{k+d}\times[0,1]$, write
\[
 \|\boldsymbol f\|_{\infty,\mathcal U}
 :=\max_{1\leq j\leq d}\sup_{q\in\mathcal U}|f_j(q)|,
 \qquad
 \|\boldsymbol f\|_\infty
 :=\|\boldsymbol f\|_{\infty,\mathbb R^{k+d}\times[0,1]}.
\]
Covering centers lie in the covered class; restriction to a subset gives a pseudometric. Network sparsity is $s_n$, distinct from the sample $S_n$. Constants $C$ may change between displays; each rate states their dependence.

\begin{assumption}[Moments and tails]
\label{ass_sec4_tails}
(a) The additive schedules and endpoint laws satisfy the weighted moment condition (\ref{fm_moment_condition}):
\[
 \int_0^1 w(t)\mathbb E[\|\dot a(t)Y_0+\dot b(t)Y_1\|^2]\,\mathrm{d}t<\infty.
\]

(b) In the exponential-velocity regime, for fixed $K>0$ and $\tau\in\{1,2\}$,
\begin{equation}
\label{fm_target_tail}
 \int_0^1 \mathbb E\exp\big\{(\|V_t\|_\infty/K)^\tau\big\}\,\mathrm{d}t\leq2.
\end{equation}

(c) For unbounded-input rates, put $W_t=\|(X,Y_t)\|_\infty$ and assume, for fixed $K_Q>0$ and $\nu\in\{1,2\}$,
\begin{equation}
\label{fm_input_tail}
 \int_0^1 \mathbb E\exp\{(W_t/K_Q)^\nu\}\,\mathrm{d}t\leq2.
\end{equation}
\end{assumption}
All statistical bounds use (a); the raw-label exponential-tail oracle adds (b), and its unbounded-input rates add (c) and approximation conditions. Proposition \ref{prop_fm_importance_oracle} supplies a separate alternative based on transformed-label tails under a chosen time density. Network and optimization conditions are separate. The velocity-tail exponent $\tau$ is distinct from the schedule coefficient $\alpha(t)$.

\subsection{Basic inequality and sampling units}
Write $O=(X,Y_1)$ and $A=Z$, where $Z\sim N(0,I_d)$ is independent of $O$. At almost every $t\in(0,1)$, set
\[
 \begin{aligned}
 Q_t(O,A)&=(X,a(t)Z+b(t)Y_1,t),\\
 V_t(O,A)&=\dot a(t)Z+\dot b(t)Y_1.
 \end{aligned}
\]
Write $Q_t=(X,Y_t,t)$ in law, suppressing $(O,A)$. Let $P$ and $P_n$ denote population and empirical averages over the observed pairs $O_i=(X_i,\mathsf{Y}_i)$. Define the reduced loss
\begin{equation}
\label{fm_centered_loss}
 G_{\boldsymbol f}(O)
 :=\int_0^1 w(t)\mathbb E_A\big[\|\boldsymbol f(Q_t)\|^2
                  -2V_t^\top\boldsymbol f(Q_t)\mid O\big]\,\mathrm{d}t.
\end{equation}
Define
\[
 \mathcal A_n:=\inf_{\boldsymbol f\in\mathcal F_n}\mathcal E_w(\boldsymbol f),
 \qquad
 \Delta_n:=\sup_{\boldsymbol f\in\mathcal F_n}|(P_n-P)G_{\boldsymbol f}|.
\]
\begin{lemma}[Basic inequality]
\label{lem_fm_basic_oracle}
Under Assumption \ref{ass_sec4_tails}(a), suppose every member of $\mathcal F_n$ has finite weighted integrated risk. Assume also that the empirical losses are finite simultaneously over $\mathcal F_n$ on one event of probability one. Any approximate empirical minimizer $\widehat{\boldsymbol v}_n\in\mathcal F_n$ satisfying (\ref{fm_estimator}) then obeys, almost surely,
\begin{equation}
\label{fm_basic_oracle}
 \mathcal E_w(\widehat{\boldsymbol v}_n)
 \leq \mathcal A_n+2\Delta_n+\varepsilon_{\mathrm{opt}},
\end{equation}
where  $\mathcal A_n$ is approximation error, $2\Delta_n$ controls sampling error, and $\varepsilon_{\mathrm{opt}}$ is optimization error. Enlarging the class can reduce the first term while increasing the second.
\end{lemma}
Appendix \ref{app_fm_basic_oracle} proves this standard decomposition; see also \citet{jiao2023deep}. Global output bounds and (\ref{fm_moment_condition}) give an integrable loss envelope and common-event finiteness.

\subsection{Finite-moment stochastic bounds}
Use Assumption \ref{ass_sec4_tails}(a) and the global output bound
\begin{equation}
\label{fm_network_bound}
 \sup_{\boldsymbol f\in\mathcal F_n}\sup_{\mathbf x,\mathbf y,t}
 \|\boldsymbol f(\mathbf x,\mathbf y,t)\|_\infty\leq B_n.
\end{equation}
Here $B_n>0$. The coordinatewise map $\operatorname{clip}_{B_n}(z)=\max\{-B_n,\min\{z,B_n\}\}$ enforces this bound and is exactly representable by a ReLU network. Define
\[
 M_2:=\left(\int_0^1 w(t)^2\mathbb E\|V_t\|^2\,\mathrm{d}t\right)^{1/2},
 \qquad
 v_n:=\max\left\{1,\max_{1\leq j\leq d}\operatorname{Pdim}(\mathcal F_{n,j})\right\},
\]
where $\mathcal F_{n,j}=\{f_j:\boldsymbol f\in\mathcal F_n\}$ and $\operatorname{Pdim}$ denotes pseudo-dimension. Finiteness of $M_2$ follows from $w^2\leq\overline w w$ and (\ref{fm_moment_condition}); no bound on $\boldsymbol v^*$ is required.

\begin{theorem}[Finite-moment stochastic error]
\label{thm_fm_global}
Under Assumption \ref{ass_sec4_tails}(a), (\ref{fm_network_bound}), and $v_n<\infty$, let $\widehat{\boldsymbol v}_n\in\mathcal F_n$ be a measurable approximate minimizer of the integrated empirical objective satisfying (\ref{fm_estimator}). There is a numerical constant $C$ such that
\begin{equation}
\label{fm_global_rate}
 \mathbb E\mathcal E_w(\widehat{\boldsymbol v}_n)
 \leq \mathcal A_n+
 C\big(d\overline w B_n^2+B_n\sqrt d\,M_2\big)\sqrt{\frac{v_n}{n}}
 +\varepsilon_{\mathrm{opt}}.
\end{equation}
\end{theorem}

The proof is in Appendix \ref{app_fm_basic_oracle}.

For a fixed ReLU computation graph with $S$ parameter positions and $L$ layers, the coordinate classes, including output clipping, satisfy
\begin{equation}
\label{fm_relu_pdim}
 v_n\leq C S L\log(2S),
\end{equation}
with the fixed clipping operations included in the graph size \citep{bartlett2019nearly}. Selecting sparsity patterns or architectures requires accounting for their selection complexity in addition to this fixed-graph bound. Unbounded inputs are allowed; Section \ref{sub_fm_additive_assumptions} gives sufficient moment conditions for additive models.

\subsection{Approximation of the population velocity field}
Let $D=k+d+1$ and $K_R=[-R,R]^{k+d}\times[0,1]$, $R\geq1$.
\begin{assumption}[Velocity smoothness]
\label{ass_sec4_smoothness}
There is a vector-valued extension on $K_R$ agreeing with $\boldsymbol v^*(x,y,t)$ almost everywhere under the restriction of $\mathcal L(X,Y_T,T)$ to $K_R$, whose components belong to a H\"older ball of order $\beta>0$ and radius $H_R$. Use this extension when writing $\boldsymbol v^*$ on $K_R$. Write $\beta=r+\theta$ with $r$ a nonnegative integer and $0<\theta\leq1$: derivatives through order $r$ are bounded by $H_R$, and derivatives of order $r$ are $\theta$-H\"older with constant at most $H_R$. In particular, $|v_j^*|\leq H_R$.
\end{assumption}

Assumption \ref{ass_sec4_smoothness} concerns the population field. It does not impose derivative bounds on fitted networks or control the scores of their generated laws. Affine rescaling to the unit cube and standard deep ReLU approximation results imply that, for $0<\delta<1$, there is a vector network $\boldsymbol f_\delta$ such that
\begin{equation}
\label{fm_approx_network}
 \sup_{q\in K_R}\|\boldsymbol f_\delta(q)-\boldsymbol v^*(q)\|_\infty\leq\delta,
 \quad L_\delta\leq C_R\log(2/\delta),
 \quad S_\delta\leq C_R\delta^{-D/\beta}\log(2/\delta).
\end{equation}
Here $S_\delta$ counts nonzero parameters; width is polynomial in $\delta^{-1}$ and parameter bounds depend on $R,H_R,D,\beta$. The constant $C_R$ may also depend on $d$. Apply \citet[Theorem 5]{schmidt2020nonparametric} componentwise, with the corrections of \citet{schmidt2024correction}. Spatial input clipping extends the network globally; output clipping at $B_n\geq H_R$ preserves accuracy on $K_R$.

If $\mathcal F_n$ contains this clipped network, then
\begin{align}
\label{fm_approx_tail}
 \mathcal A_n&\leq d\overline w\delta^2+\mathcal T_R(B_n),\nonumber\\
\text{where } \  \mathcal T_R(B)&:=2\int_0^1 w(t)\mathbb E\big[\{\|\boldsymbol v^*(Q_t)\|^2+dB^2\}
                    \mathbbm1_{\{Q_t\notin K_R\}}\big]\,\mathrm{d}t.
\end{align}
Use (\ref{fm_approx_network}) inside $K_R$ and the output bound outside. Conditional Jensen's inequality gives
\begin{equation}
\label{fm_tail_velocity}
 \mathcal T_R(B)\leq 2\int_0^1 w(t)\mathbb E\big[\{\|V_t\|^2+dB^2\}
                   \mathbbm1_{\{Q_t\notin K_R\}}\big]\,\mathrm{d}t.
\end{equation}
For growing $R=R_n$, retain the dependence of $C_R,H_R,B_n$ on $R_n$.

For $H_n(\eta)=\log N(\eta,\mathcal F_n,\|\cdot\|_{\infty,K_R})$, Lemma \ref{lem_fm_parameter_entropy} in Appendix \ref{app_fm_parameter_entropy} accounts for the choice of sparsity pattern as well as parameter values.
\subsection{Error bounds with unbounded targets and inputs}
\label{sec_fm_unbounded}
Assumption \ref{ass_sec4_tails}(b) imposes sub-Gaussian ($\tau=2$) or subexponential ($\tau=1$) velocity tails under the time-averaged law, with $K$ including the mean magnitude. It requires neither uniform-in-time nor state-conditional tail bounds.

Retain the global output bound (\ref{fm_network_bound}), allowing $B_n$ to grow, and define
\[
 H_n^\infty(\eta)=\log N(\eta,\mathcal F_n,\|\cdot\|_\infty).
\]
For parameter-bounded networks with spatial inputs clipped to $[-R_n,R_n]^{k+d}$, this global entropy equals $H_n(\eta)$ on $K_{R_n}$ and is bounded by Lemma \ref{lem_fm_parameter_entropy}. Input clipping is part of the network; the velocity target in (\ref{fm_estimator}) is unchanged.

\begin{theorem}[Oracle inequality under exponential tails]
\label{thm_fm_tail_oracle}
Under Assumption \ref{ass_sec4_tails}(a),(b) and (\ref{fm_network_bound}), let $\widehat{\boldsymbol v}_n\in\mathcal F_n$ be a measurable approximate minimizer of the integrated empirical objective satisfying (\ref{fm_estimator}). For $n\geq2$ and $0<\zeta<1$, set
\[
 U_{n,\zeta}=\max\{B_n,K[c_\tau\log(2n/\zeta)]^{1/\tau}\},
\]
where $c_\tau$ is a sufficiently large numerical constant. For $0<\eta\leq U_{n,\zeta}$ and finite $H_n^\infty(\eta)$, the original estimator (\ref{fm_estimator}) satisfies, with probability at least $1-\zeta$,
\begin{equation}
\label{fm_tail_oracle}
 \mathcal E_w(\widehat{\boldsymbol v}_n)
 \leq3\mathcal A_n+
 C_\tau\overline w dU_{n,\zeta}^2
 \frac{H_n^\infty(\eta)+\log(4/\zeta)}{n}
 +C_\tau\overline w dU_{n,\zeta}\eta
 +2\varepsilon_{\mathrm{opt}}.
\end{equation}
There is also the expectation bound, with $U_n=\max\{B_n,K[c_\tau\log(2n)]^{1/\tau}\}$,
\begin{equation}
\label{fm_tail_oracle_mean}
 \mathbb E\mathcal E_w(\widehat{\boldsymbol v}_n)
 \leq3\mathcal A_n+
 C_\tau\overline w dU_n^2\frac{H_n^\infty(\eta)+1}{n}
 +C_\tau\overline w dU_n\eta
 +2\varepsilon_{\mathrm{opt}},\qquad 0<\eta\leq U_n.
\end{equation}
\end{theorem}

The proof in Appendix \ref{app_fm_tail_oracle} uses analytical truncation without changing the estimator. For bounded $B_n$, replacing $B^2$ by $U_n^2$ adds $\log n$ or $\log^2 n$ for sub-Gaussian or subexponential targets.

For the unbounded-input rates impose Assumption \ref{ass_sec4_tails}(c) and Assumption \ref{ass_sec4_smoothness} for every $R\geq1$, with $H_R\leq C(1+R)^h$, $h\geq0$, and approximants in (\ref{fm_approx_network}) satisfying
\begin{equation}
\label{fm_expanding_approx}
 S_{R,\delta}\leq C(1+R)^\rho\delta^{-D/\beta}
       \log\!\left(\frac{2(1+R)}{\delta}\right),
 \qquad L_{R,\delta}\leq C\log(2(1+R)/\delta),
\end{equation}
for fixed $\rho\geq0$ and $C$ independent of $R,\delta$, with width and parameter bounds polynomial in $(1+R)/\delta$ with fixed exponents. Under the polynomial H\"older-radius bound above, rescaling and normalizing the standard approximation construction give the sufficient, generally nonoptimal choice
\begin{equation}
\label{fm_explicit_growth_exponent}
 \rho=D(1+h/\beta).
\end{equation}
Appendix \ref{app_fm_expanding_construction} proves this choice; retaining $\rho$ allows more efficient constructions.

For the rate constructions below, define, for dimension $p\geq1$ and $q\geq0$,
\begin{equation}
\label{fm_balanced_tolerance}
 \delta_n(p,q):=\min\left\{\frac14,
       \left(\frac{\log^q(2n)}{n}\right)^{\beta/(2\beta+p)}\right\}.
\end{equation}

\begin{corollary}[H\"older rates on an unbounded input domain]
\label{cor_fm_expanding_holder}
Under Assumptions \ref{ass_sec4_tails}(a),(b)--(c) and \ref{ass_sec4_smoothness} for every $R\geq1$, together with (\ref{fm_expanding_approx}) and the stated polynomial growth bounds, take
\[
 R_n=\max\{1,K_Q[c\log(2n)]^{1/\nu}\},\quad
 B_n=C_0(1+R_n)^h,\quad \delta_n=\delta_n(D,q),
\]
where $q=3+\rho/\nu+2\max\{h/\nu,1/\tau\}$, $C_0>0$ bounds the local H\"older radii, and $c$ is sufficiently large. There are nonempty deterministic classes of networks with spatial inputs clipped to $[-R_n,R_n]^{k+d}$ and outputs clipped to $[-B_n,B_n]$ such that every measurable approximate minimizer $\widehat{\boldsymbol v}_n$ of the integrated empirical objective satisfying (\ref{fm_estimator}) obeys, for $n\geq2$,
\begin{equation}
\label{fm_expanding_holder_rate}
 \mathbb E\mathcal E_w(\widehat{\boldsymbol v}_n)
 \leq C \left\{\frac{\log^{q}(2n)}{n}\right\}^{2\beta/(2\beta+D)}
 +2\varepsilon_{\mathrm{opt}}.
\end{equation}
The constants may depend on the fixed tail and approximation parameters, but not on $n$.
\end{corollary}

With the explicit construction (\ref{fm_explicit_growth_exponent}), the logarithmic exponent is
\[
 q=3+\frac{D(1+h/\beta)}{\nu}
       +2\max\{h/\nu,1/\tau\}.
\]
Appendices \ref{app_fm_tail_rates} and \ref{app_fm_expanding_construction} give the proof and construction. Write
\[
 r_n(D,q)=\{\log^q(2n)/n\}^{2\beta/(2\beta+D)}.
\]
Taking $\varepsilon_{\mathrm{opt}}=O(r_n(D,q))$ suffices for this order. Proposition \ref{prop_fm_simulated_oracle} gives the same bound for any deterministic $M\geq1$. Section \ref{sec_stable_generation} constructs classes that additionally control the generated laws.

\subsection{Fixed simulated estimation and computational approximation}
\label{sub_fm_computational_objectives}

Write $A_{ij}=Z_{ij}$ and $t_{ij}=T_{ij}$. Removing the candidate-independent label square from (\ref{fm_simulated_squared_objective}) leaves the following losses.
\[
 \ell_{\boldsymbol f}(O,A,t)
 =w(t)\{\|\boldsymbol f(Q_t(O,A))\|^2
             -2V_t(O,A)^\top\boldsymbol f(Q_t(O,A))\},
 \qquad \widehat R_n(\boldsymbol f)=P_nG_{\boldsymbol f}.
\]
\begin{equation}
\label{fm_simulated_objective}
 \widehat R_{n,M}(\boldsymbol f)
 =\frac1{nM}\sum_{i=1}^n\sum_{j=1}^M
       \ell_{\boldsymbol f}(O_i,A_{ij},t_{ij}).
\end{equation}
Its conditional expectation given $S_n$ is $\widehat R_n(\boldsymbol f)$. The following direct analysis does not require uniform approximation of $\widehat R_n$.

\begin{proposition}[Oracle inequalities for a simulated objective]
\label{prop_fm_simulated_oracle}
Let $\widetilde{\boldsymbol v}_{n,M}\in\mathcal F_n$ be a measurable approximate minimizer of the fixed simulated objective, satisfying almost surely
\begin{equation}
\label{fm_simulated_estimator}
 \widehat R_{n,M}(\widetilde{\boldsymbol v}_{n,M})
 \leq\inf_{\boldsymbol f\in\mathcal F_n}\widehat R_{n,M}(\boldsymbol f)
       +\varepsilon_{\mathrm{opt}}.
\end{equation}
For every deterministic $M\geq1$, the following conclusions hold with probability and expectation over all fitting randomness.

\textup{(a)} Under the moment, class and entropy conditions of Theorem \ref{thm_fm_tail_oracle}, bounds (\ref{fm_tail_oracle})--(\ref{fm_tail_oracle_mean}) hold for $\widetilde{\boldsymbol v}_{n,M}$ with the same thresholds.

\textup{(b)} Under the moment and class conditions of Theorem \ref{thm_fm_global}, bound (\ref{fm_global_rate}) holds for $\widetilde{\boldsymbol v}_{n,M}$.

The constants in both parts are independent of $M$.
\end{proposition}
Appendix \ref{app_fm_computational_objectives} applies Bernstein's inequality and symmetrization to the $n$ independent blocks. This direct proof permits $M=1$ without requiring uniform approximation of the integrated objective.

For a deterministic candidate, write $h_{\boldsymbol f}(O,A,T)$ for the pointwise weighted excess loss relative to $\boldsymbol v^*$ and $g_{\boldsymbol f}(O)=\mathbb E[h_{\boldsymbol f}\mid O]$. Whenever $h_{\boldsymbol f}$ has finite second moment, conditional independence of the auxiliary draws gives
\begin{equation}
\label{replication_variance}
 \operatorname{Var}\left\{\frac1M\sum_{j=1}^M h_{\boldsymbol f}(O,A_j,T_j)\right\}
 =\operatorname{Var}\{g_{\boldsymbol f}(O)\}
       +\frac1M\mathbb E\operatorname{Var}(h_{\boldsymbol f}\mid O).
\end{equation}
Replication reduces auxiliary variability but may leave observational variance. Appendix \ref{app_fm_computational_objectives} treats objective discrepancy and quadrature, and Appendix \ref{app_replication_variance} proves (\ref{replication_variance}).

\subsection{Importance sampling in time}
\label{sub_fm_importance_time}

The exponential-tail condition can be checked after changing the time-sampling
law and rescaling both the label and the fitted field. This preserves the
weighted population risk, and can remove a singularity of the raw velocity.
Let $\varrho$ be a fixed, positive almost everywhere probability density on
$(0,1)$, and define
\begin{equation}
\label{fm_importance_transform}
 r_\varrho(t)=\frac{w(t)}{\varrho(t)},\qquad
 V_t^\varrho=\sqrt{r_\varrho(t)}V_t,\qquad
 \boldsymbol f^\varrho(x,y,t)=\sqrt{r_\varrho(t)}\boldsymbol f(x,y,t).
\end{equation}
Write $\mathcal F_n^\varrho=\{\boldsymbol f^\varrho:\boldsymbol f\in\mathcal F_n\}$.
Fix a deterministic full-measure set of times on which the schedules, derivatives,
and positive finite weights are defined, and take uniform norms over all $x,y$
and all times in this common set for every candidate. For the fixed
simulated objective, draw $T_{ij}$ from $\varrho$ independently across
$i,j$, independently of the data and of the Gaussian draws from Section
\ref{sub_fm_sample}. Replace $w(T_{ij})$ by $r_\varrho(T_{ij})$ to obtain
\begin{equation}
\label{fm_importance_objective}
 \widetilde L_{n,M}^\varrho(\boldsymbol f)
 =\frac1{nM}\sum_{i=1}^n\sum_{j=1}^M r_\varrho(T_{ij})
 \|\widetilde V_{ij}-\boldsymbol f(X_i,\widetilde Y_{ij},T_{ij})\|^2.
\end{equation}
Its conditional expectation given the observations is the original integrated
objective (\ref{fm_empirical_loss}).

\begin{proposition}[Exponential-tail oracle under a time-sampling density]
\label{prop_fm_importance_oracle}
Retain the additive model and measurability conventions above. Suppose, for
$K_\varrho>0$ and $\tau\in\{1,2\}$,
\begin{equation}
\label{fm_importance_tail}
 \int_0^1\varrho(t)\mathbb E
 \exp\{(\|V_t^\varrho\|_\infty/K_\varrho)^\tau\}\,\mathrm dt\leq2,
 \qquad
 \sup_{\boldsymbol f\in\mathcal F_n}\|\boldsymbol f^\varrho\|_\infty
 \leq B_{n,\varrho}<\infty.
\end{equation}
Let $H_{n,\varrho}(\eta)=\log N(\eta,\mathcal F_n^\varrho,\|\cdot\|_\infty)$.
Then both bounds (\ref{fm_tail_oracle})--(\ref{fm_tail_oracle_mean}) hold for
a measurable approximate minimizer of the original integrated objective, and
for one of (\ref{fm_importance_objective}) for every deterministic $M\geq1$,
with the substitutions
\[
 \overline w\mapsto1,\quad B_n\mapsto B_{n,\varrho},\quad
 K\mapsto K_\varrho,\quad H_n^\infty\mapsto H_{n,\varrho}.
\]
The risk remains $\mathcal E_w$, the approximation error remains $\mathcal A_n$,
and the optimization tolerance is unchanged. Constants are independent of
$M$. No lower bound on $\varrho$ or conditional exponential-tail assumption is
required.
\end{proposition}

Appendix \ref{app_fm_importance_time} applies the independent-block argument to the transformed regression problem. Sharing one sampled time across all observations can invalidate the bound, as shown in Section \ref{sub_experiment_replication}.
If $R_\varrho:=\operatorname*{ess\,sup}_t r_\varrho(t)<\infty$, shrink the
common time set if necessary so that $r_\varrho(t)\leq R_\varrho$ there. Then
\begin{equation}
\label{fm_importance_class_bounds}
 B_{n,\varrho}\leq\sqrt{R_\varrho}B_n,\qquad
 H_{n,\varrho}(\eta)\leq
 H_n^\infty(\eta/\sqrt{R_\varrho}).
\end{equation}
The transformed functions need not themselves be ReLU networks; their entropy
is controlled by the original network class and the known multiplier.

Corollary \ref{cor_fm_importance_holder} in the supplement recovers the ambient and intrinsic H\"older exponents under the label-tail condition in (\ref{fm_importance_tail}), when $R_\varrho<\infty$, the original velocity approximation assumptions hold, and the relevant input-tail condition is integrated against $\varrho(t)\,\mathrm dt$. Thus the change of measure removes the raw-label tail obstruction; it does not imply endpoint smoothness of the population field.

For the F\"ollmer schedule, suppose
\[
 0<C_w:=\int_0^1\frac{w(t)}{1-t^2}\,\mathrm dt<\infty,
 \qquad \varrho(t)=\frac{w(t)}{C_w(1-t^2)}.
\]
Then $r_\varrho(t)=C_w(1-t^2)$ and
\begin{equation}
\label{fm_follmer_importance_label}
 V_t^\varrho=\sqrt{C_w}\{-tY_0+\sqrt{1-t^2}\,Y_1\}.
\end{equation}
If $\mathbb E\exp\{(\|Y_j\|_\infty/K_j)^\tau\}\leq2$, $j=0,1$, the
transformed label satisfies the label-tail condition in (\ref{fm_importance_tail}) with
$K_\varrho=\sqrt{C_w}(K_0+K_1)$. Indeed, convexity bounds its exponential
moment by the corresponding weighted average of the two endpoint moments,
uniformly in time. Bounded schedules similarly give
(\ref{fm_importance_input_tail}) from matching covariate and endpoint tails.
For $w(t)=[t(1-t)]^\omega$, $C_w<\infty$ exactly when $\omega>0$. The range $0<\omega<1$ also ensures integrability of $1/w$. The H\"older rates require separate regularity of the original velocity.

\paragraph*{A time change connecting the two schedules}
Put $c=\pi/2$. Cauchy--Schwarz gives
\[
 C_w\int_0^1 w^{-1}\,\mathrm dt\ \geq\
 \left(\int_0^1\frac{\mathrm dt}{\sqrt{1-t^2}}\right)^2=c^2.
\]
Equality holds for $w(t)=\sqrt{1-t^2}$ up to scale. With this normalization, $C_w=c$ and drawing $s$ uniformly and setting $t=\sin(cs)$ gives the density $\varrho$ above. The F\"ollmer state at $t$ equals the trigonometric state at $s$. Multiplying the F\"ollmer field and label by $\mathrm dt/\mathrm ds=c\sqrt{1-t^2}$ gives their trigonometric counterparts. Hence the unweighted trigonometric squared loss equals $c$ times the importance-weighted F\"ollmer loss draw by draw. The same factor relates the integrated objectives and optimization tolerances. This choice minimizes the displayed product, while the full generation bound also depends on the fitted class.

\subsection{Checking the statistical assumptions for additive interpolation}
\label{sub_fm_additive_assumptions}

Appendix \ref{app_additive_conditions} gives explicit scales and extension conditions. Bounded schedule derivatives and matching endpoint tails imply (\ref{fm_target_tail}). Bounded schedules and matching tails for $(X,Y_1)$ imply (\ref{fm_input_tail}). For the linear and trigonometric schedules, finite response second moments suffice for unweighted regression.

The F\"ollmer schedule illustrates why the distinction between raw and transformed labels matters. Under uniform time its velocity satisfies
$\int_0^1\Pr(\|V_t\|_\infty>u)\,\mathrm dt\geq cu^{-2}$ for large $u$. Indeed restrict to $\{\|Y_1\|_\infty\leq R\}$ of positive probability, a Gaussian reference coordinate of absolute value exceeding one, and $1-t$ below a sufficiently small constant times $u^{-2}$. Thus (\ref{fm_target_tail}) fails even though (\ref{fm_follmer_importance_label}) can have exponential tails. Example \ref{ex1} also shows that a singular raw label can have a smooth regression function.

\section{Intrinsic complexity of joint estimation}
\label{sec_fm_intrinsic}

If $X$ lies on an $m$-dimensional manifold, joint H\"older approximation uses the input dimension
\begin{equation}
\label{fm_intrinsic_dimension}
 D_{\mathcal M}=m+d+1,
\end{equation}
in place of $k+d+1$. Only the covariate dimension decreases; response and time still contribute $d+1$. The resulting velocity-risk bounds average over $P_X$ without a density lower bound. Related scalar regression rates appear in \citet[Theorem 6.2]{jiao2023deep}. The general joint-input rates remain upper bounds. Section \ref{sub_shape_mixture} obtains a minimax distribution exponent involving only the covariate dimension by retaining known response and time structure.

The networks take ambient inputs. They use $m$, $\beta$ and fixed geometric bounds. The containing manifold may have larger dimension than the support of $P_X$.
\subsection{Support geometry and intrinsic approximation}
\label{sub_fm_intrinsic_approx}

\begin{assumption}[Intrinsic support and velocity smoothness]
\label{ass_intrinsic_support_smoothness}
(a) $P_X(\mathcal M)=1$, where $\mathcal M\subset[-R_X,R_X]^k$ is a fixed compact $C^\infty$ embedded manifold without boundary, of dimension $1\leq m<k$, with $R_X\geq1$. Fix a finite smooth atlas $\{(U_\ell,\psi_\ell)\}_{\ell=1}^J$ and a subordinate smooth partition of unity with compact chart supports. The geometry and all extension constants are independent of $n$.

(b) For $R\geq1$, write
\[
 \mathcal Q_R=\mathcal M\times[-R,R]^d\times[0,1].
\]
For some $\beta>0$ and $H_R<\infty$, there is a jointly measurable representative $\overline{\boldsymbol v}_R$ on $\mathcal Q_R$ agreeing with the conditional-expectation velocity almost everywhere under the restriction of $\mathcal L(X,Y_T,T)$ to $\mathcal Q_R$. Its chartwise restrictions
\[
 (u,y,t)\longmapsto \overline v_{R,j}(\psi_\ell^{-1}(u),y,t),
 \qquad j=1,\ldots,d,
\]
admit $\beta$-H\"older extensions, in the convention of Section \ref{sec_theory}, to rectangles containing the relevant chart supports, $[-R,R]^d$, and $[0,1]$, with norm at most $H_R$. The covariate rectangles are fixed as $R$ grows. On overlapping chart neighborhoods, the restrictions represent the same function $\overline{\boldsymbol v}_R$; their extensions away from those neighborhoods need not agree. The representatives may depend on $R$; no compatibility away from the observed state law is required. Since $Q_w$ is absolutely continuous with respect to the time-state law, $\overline{\boldsymbol v}_R=\boldsymbol v^*$ also holds $Q_w$-almost everywhere on $\mathcal Q_R$.
\end{assumption}
Part (b) specifies off-support and exceptional-time values and implies $\|\overline{\boldsymbol v}_R\|_{\infty,\mathcal Q_R}\leq H_R$. Its joint, endpoint-inclusive regularity follows from neither manifold support, Gaussian smoothing, nor population ODE identification. Appendix \ref{app_fm_intrinsic} details the extensions; unbounded-response rates require quantitative growth control for every $R$.

\begin{lemma}[Intrinsic approximation by sparse networks]
\label{lem_fm_intrinsic_approx}
Under Assumption \ref{ass_intrinsic_support_smoothness}, for fixed $R$ and $0<\delta<1/2$, there is a vector-valued ReLU network satisfying
\begin{equation}
\label{fm_intrinsic_approx}
 \sup_{q\in\mathcal Q_R}\|\boldsymbol f_\delta(q)-\overline{\boldsymbol v}_R(q)\|_\infty
 \leq\delta,\qquad
 L_\delta\leq C_R\log(2/\delta),\qquad
 S_\delta\leq C_R\delta^{-D_{\mathcal M}/\beta}\log(2/\delta).
\end{equation}
Its width and parameter magnitudes can be bounded by fixed powers of $\delta^{-1}$. Spatial input clipping to the ambient box $[-R_X,R_X]^k\times[-R,R]^d$ preserves this approximation. Output clipping at any bound containing the values of $\overline{\boldsymbol v}_R$ on $\mathcal Q_R$ also preserves it. The constants can depend on the fixed geometry, $k,m,d,\beta,R$, and $H_R$, uniformly over the velocity-field ball with this radius.
\end{lemma}

Supplement \ref{app_fm_intrinsic} assembles local approximations in $D_{\mathcal M}$ variables using networks for the fixed charts and partition functions; see also \citet{schmidt2019manifold}. The $C^\infty$ geometry makes their cost no larger in order than the local velocity cost. These networks accept ambient $x$, although constants may depend on $k$.

\subsection{Gaussian-reference velocity estimation}
\label{sub_fm_intrinsic_drift}

For the finite-moment bound, apply Theorem \ref{thm_fm_global} and (\ref{fm_approx_tail})--(\ref{fm_tail_velocity}) with the complement event $\{\|Y_t\|_\infty>R\}$, since $X\in\mathcal M$ almost surely. We now give the exponential-tail rate.
Retain Assumption \ref{ass_intrinsic_support_smoothness}(a), suppose (\ref{fm_target_tail}) holds, and assume
\begin{equation}
\label{fm_intrinsic_response_tail}
 \int_0^1 \mathbb E\exp\{(\|Y_t\|_\infty/K_Y)^\nu\}\,\mathrm{d}t\leq2,
 \qquad \nu\in\{1,2\},\quad K_Y>0.
\end{equation}
For expanding response domains, require Assumption \ref{ass_intrinsic_support_smoothness}(b) for every $R\geq1$, with $H_R\leq C(1+R)^h$, $h\geq0$, and a quantitative version of (\ref{fm_intrinsic_approx}):
\begin{equation}
\label{fm_intrinsic_expanding_approx}
 S_{R,\delta}\leq C(1+R)^{\rho_{\mathcal M}}\delta^{-D_{\mathcal M}/\beta}\log(2(1+R)/\delta),
 \qquad L_{R,\delta}\leq C\log(2(1+R)/\delta),
\end{equation}
for all $R\geq1$ and $0<\delta<1/2$, with a fixed exponent $\rho_{\mathcal M}\geq0$ and a constant $C$ independent of $R,\delta$. Width and parameter bounds are polynomial in $(1+R)/\delta$ with fixed exponents. Under the polynomial chartwise H\"older-radius bound above, normalization and Lemma \ref{lem_fm_intrinsic_approx} give the sufficient, generally nonoptimal exponent
\begin{equation}
\label{fm_intrinsic_explicit_growth}
 \rho_{\mathcal M}=D_{\mathcal M}(1+h/\beta).
\end{equation}
Appendix \ref{app_intrinsic_growth_construction} proves this choice uniformly in $R$; retaining $\rho_{\mathcal M}$ allows sharper constructions.

\begin{theorem}[Intrinsic rates with unbounded response inputs]
\label{thm_fm_intrinsic_unbounded}
Under Assumptions \ref{ass_sec4_tails}(a),(b) and \ref{ass_intrinsic_support_smoothness} for every $R\geq1$, together with (\ref{fm_intrinsic_response_tail})--(\ref{fm_intrinsic_expanding_approx}) and the stated growth bounds, take
\[
 R_n=\max\{1,K_Y[c\log(2n)]^{1/\nu}\},\quad
 B_n=C_0(1+R_n)^h,\quad
 \delta_n=\delta_n(D_{\mathcal M},q_{\mathcal M}),
\]
with $q_{\mathcal M}=3+\rho_{\mathcal M}/\nu+2\max\{h/\nu,1/\tau\}$, $C_0>0$ bounding the H\"older radii, and $c$ sufficiently large. There are nonempty deterministic sparse ReLU classes $\mathcal F_n$, with covariate inputs clipped to $[-R_X,R_X]^k$, response inputs clipped to $[-R_n,R_n]^d$, and outputs clipped at $B_n$, such that every measurable approximate minimizer $\widehat{\boldsymbol v}_n\in\mathcal F_n$ of the integrated objective satisfying (\ref{fm_estimator}) with tolerance $\varepsilon_{\mathrm{opt}}$ obeys
\begin{equation}
\label{fm_intrinsic_unbounded_rate}
 \mathbb E\mathcal E_w(\widehat{\boldsymbol v}_n)
 \leq C \left\{\frac{\log^{q_{\mathcal M}}(2n)}{n}\right\}^{2\beta/(2\beta+D_{\mathcal M})}
 +2\varepsilon_{\mathrm{opt}}.
\end{equation}
The bound holds for $n\geq2$, with $C$ depending on the fixed geometric, smoothness, approximation, and tail parameters and on $\overline w$. The same bound holds for every measurable $\widetilde{\boldsymbol v}_{n,M}\in\mathcal F_n$ satisfying (\ref{fm_simulated_estimator}) for every deterministic $M\geq1$, with constants independent of $M$. Expectations include all fitting randomness, and both estimators use tolerance $\varepsilon_{\mathrm{opt}}$.
\end{theorem}

The proof in Appendix \ref{app_fm_intrinsic} uses only a response tail since the covariates are compactly supported.

\begin{example}[Gaussian conditional targets on a covariate manifold]
\label{ex_intrinsic_gaussian_target}
Let $P_X(\mathcal M)=1$ under Assumption \ref{ass_intrinsic_support_smoothness}(a), and suppose
\[
 Y_1\mid X=x\sim N(\mu(x),\Sigma),
 \qquad a(t)=\cos(\pi t/2),\quad b(t)=\sin(\pi t/2),
\]
where $\Sigma$ is fixed and positive definite and $\mu$ has chartwise $\beta$-H\"older extensions of fixed radius. Retain the independent standard Gaussian reference and use $w=1$. The finite atlas and compactness imply a uniform bound on $\mu$, so the unconditional response and velocity have sub-Gaussian tails. Thus (\ref{fm_target_tail}) and (\ref{fm_intrinsic_response_tail}) hold with $\tau=\nu=2$, and the weighted moment condition holds.

Put $S(t)=a(t)^2I_d+b(t)^2\Sigma$ and $C(t)=a(t)\dot a(t)I_d+b(t)\dot b(t)\Sigma$. Gaussian conditioning gives
\[
 \boldsymbol v^*(x,y,t)
 =C(t)S(t)^{-1}y+
   \{\dot b(t)I_d-b(t)C(t)S(t)^{-1}\}\mu(x).
\]
Since $a^2+b^2=1$, $S(t)$ is uniformly positive definite and both matrix coefficients are smooth through the endpoints. Chartwise extensions of this affine field satisfy $H_R\leq C(1+R)$. Hence $h=1$ and (\ref{fm_intrinsic_explicit_growth}) gives the sufficient choices
\[
 \rho_{\mathcal M}=D_{\mathcal M}(1+1/\beta),\qquad
 q_{\mathcal M}=4+\frac{D_{\mathcal M}}{2}(1+1/\beta).
\] The hypotheses of Theorem \ref{thm_fm_intrinsic_unbounded} are therefore verified together, without any density assumption on $P_X$.

The affine response dependence gives a uniform response Jacobian and zero second response derivatives. Both constructions in Section \ref{sec_stable_generation} apply. The logarithms above are conservative. For instance, $m=d=1$ and $\beta=2$ give $q_{\mathcal M}=6.25$. At $n=2048$ the expression $\{\log^{6.25}(2n)/n\}^{4/7}$ still exceeds one. The bound describes an asymptotic order.
\end{example}

Appendix \ref{sub_intrinsic_mean_prediction} gives the induced-class version for conditional-mean prediction. For linear interpolation the residual construction (\ref{fm_mean_residual_construction}) realizes the same velocity classes exactly.

\section{Stable generation from fitted velocity fields}
\label{sec_stable_generation}

We first bound displacement using a one-sided response bound on the learned field, then enforce stability in a ReLU class. We turn next to density distortion, the sharp KL exponent and a finite architecture with controlled response derivatives.
\subsection{Conditional Wasserstein error}
\label{sec_fm_distribution_error}

Let $\boldsymbol f_n$ be a jointly measurable, $\mathcal G_n$-measurable fitted field driving the learned ODE (\ref{fm_learned_ode}).
Retain $0<w\leq\overline w<\infty$ almost everywhere and write
\[
 \mu_{t,x}=\mathcal L(Y_t\mid X=x),\qquad
 \widehat\mu_{n,t,x}
 =\mathcal L(\widehat Z_{t,X}\mid\mathcal G_n,X=x).
\]
The target is $\mu_{1,x}$. The learned flow starts from a fresh reference independent of $\mathcal G_n$. Assume $\mathbb E\|Y_1\|^2<\infty$, and let $W_2$ denote the $2$-Wasserstein distance. Define the covariate-averaged squared Wasserstein risk by
\begin{equation}
\label{fm_distribution_risk}
 \mathcal W_n(t):=\mathbb E_X W_2^2(\widehat\mu_{n,t,X},\mu_{t,X}),
\end{equation}
where $X$ is fresh and independent of $\mathcal G_n$. The generated law and its risk depend on the fitted field $\boldsymbol f_n$. Throughout this section, inner population expectations condition on $\mathcal G_n$, and outer expectations average over all fitting randomness. Write
\[
 e_n(x,y,t)=\boldsymbol f_n(x,y,t)-\boldsymbol v^*(x,y,t).
\]

\begin{assumption}[Learned flow and stability]
\label{ass_sec4_flow}
On one event of probability one over $\mathcal G_n$, the learned ODE defines a unique measurable flow with absolutely continuous paths on $[0,1]$ for $P_X\otimes P_{Y_0}$-almost every initial pair. Its marginal laws have finite second moments averaged over $X$. On that event, for $P_X$-almost every $x$,
\begin{equation}
\label{fm_one_sided_lipschitz}
 \langle y-z,\boldsymbol f_n(x,y,t)
                  -\boldsymbol f_n(x,z,t)\rangle
 \leq \ell_n(t)\|y-z\|^2
 \qquad(y,z\in\mathbb R^d),
\end{equation}
for almost every $t$, with a deterministic integrable bound $\ell_n\geq0$ that is uniform in $x$ and fitting outcomes. For each admissible outcome and covariate, the exceptional set of times is common to all $y,z$. Define $\Lambda_n=\int_0^1\ell_n(u)\,\mathrm{d}u$.
\end{assumption}
We use Assumptions \ref{assumption0}--\ref{assumption0b} and the conditional marginals of Theorem \ref{pro_b} throughout Section \ref{sec_stable_generation}. The population continuity equation admits a probability measure on characteristic paths. This suffices for comparison, even if a deterministic population flow has not been identified. Proposition \ref{prop_ode_identification} remains useful when the population field itself is to be used for sampling.
\begin{theorem}[Conditional distribution error from velocity error]
\label{thm_fm_distribution}
Under Assumption \ref{ass_sec4_flow}, define
\begin{equation}
\label{fm_stability_factor}
 K_{n,w}(t):=\int_0^t
 \frac{\exp\{2\int_s^t \ell_n(u)\,\mathrm{d}u\}}{w(s)}\,\mathrm{d}s.
\end{equation}
Whenever $K_{n,w}(t)<\infty$, almost surely over fitting randomness,
\begin{equation}
\label{fm_distribution_transfer}
 \mathcal W_n(t)
 \leq K_{n,w}(t)\int_0^t w(s)
 \mathbb E\|\boldsymbol f_n(X,Y_s,s)-\boldsymbol v^*(X,Y_s,s)\|^2\,\mathrm{d}s
 \leq K_{n,w}(t)\mathcal E_w(\boldsymbol f_n).
\end{equation}
In particular, $w\geq w_0>0$ implies $K_{n,w}(1)\leq e^{2\Lambda_n}/w_0$.
\end{theorem}

Appendix \ref{app_stable_generation} couples the learned path with a population characteristic starting at the same point. The argument applies on any $[0,T]$, $T<1$, under the corresponding restricted assumptions.

A bounded stability factor suffices to preserve a statistical rate. Individual finite network Lipschitz constants and output clipping alone give no uniform bound. With $I_w:=\int_0^1w(s)^{-1}\,\mathrm{d}s$,
\[
 I_w\leq K_{n,w}(1)\leq e^{2\Lambda_n}I_w.
\]
Thus $I_w<\infty$ and $\sup_n\Lambda_n<\infty$ suffice.

\begin{corollary}[Statistical rates for conditional generation]
\label{cor_generation_statistical_transfer}
Under Assumption \ref{ass_sec4_flow} with finite $K_{n,w}(1)$,
\[
 \mathbb E\mathcal W_n(1)
 \leq K_{n,w}(1)\mathbb E\mathcal E_w(\boldsymbol f_n).
\]
In particular one may multiply any of the finite-moment or exponential-tail bounds in Sections \ref{sec_theory}--\ref{sec_fm_intrinsic} by this factor when its hypotheses hold for the same estimator. If $K_{n,w}(1)\leq K_0$ uniformly and the estimator satisfies the hypotheses of Corollary \ref{cor_fm_expanding_holder}, Theorem \ref{thm_fm_intrinsic_unbounded} or Corollary \ref{cor_intrinsic_mean_transfer}, then
\begin{equation}
\label{fm_generation_explicit_rate}
 \mathbb E\mathcal W_n(1)
 \leq CK_0\left\{\frac{\log^{q_D}(2n)}{n}\right\}^{2\beta/(2\beta+D)}
       +2K_0\varepsilon_{\mathrm{opt}},
\end{equation}
where $(D,q_D)=(k+d+1,q)$ or $(m+d+1,q_{\mathcal M})$. This holds for integrated and fixed simulated objectives under their respective assumptions. A conclusion uniform in $M$ requires a uniform stability bound across budgets.
\end{corollary}
\begin{proof}
Take expectations in Theorem \ref{thm_fm_distribution} and use the corresponding velocity bound, including Proposition \ref{prop_fm_simulated_oracle} for fixed simulation.
\end{proof}

If $K_{n,w}(1)$ grows, this argument still guarantees consistency whenever its product with the entire velocity bound tends to zero. Appendix \ref{app_distribution_consequences} treats numerical integration.

\begin{proposition}[Early stopping and the terminal target]
\label{prop_generation_early_stopping}
Fix $0<T<1$. Suppose Assumption \ref{ass_sec4_flow} holds on $[0,T]$ only, with deterministic $\ell_n\in L^1(0,T)$ and $K_{n,w}(T)<\infty$. Put $m_{Y,2}=\mathbb E\|Y_1\|^2<\infty$ and
\[
 \begin{aligned}
 B_{\mathrm{end}}(T)&=d\,a(T)^2+[b(T)-1]^2m_{Y,2},\\
 \mathcal E_{w,[0,T]}(\boldsymbol f)
 &=\int_0^T w(s)\mathbb E\|\boldsymbol f(X,Y_s,s)-\boldsymbol v^*(X,Y_s,s)\|^2\,\mathrm ds.
 \end{aligned}
\]
Then $\mathbb E_XW_2^2(\mu_{T,X},\mu_{1,X})\leq B_{\mathrm{end}}(T)$ and, almost surely over fitting randomness,
\begin{equation}
\label{fm_generation_early_stopping}
 \left\{\mathbb E_XW_2^2(\widehat\mu_{n,T,X},\mu_{1,X})\right\}^{1/2}
 \leq \left\{K_{n,w}(T)\mathcal E_{w,[0,T]}(\boldsymbol f_n)\right\}^{1/2}
       +\sqrt{B_{\mathrm{end}}(T)}.
\end{equation}
The same inequality holds with expectations over fitting randomness inside both risk terms.
\end{proposition}
\begin{proof}
The conditional coupling $(Y_T,Y_1)$ gives an upper bound whose average is
\[
 \mathbb E\|Y_T-Y_1\|^2
 =\mathbb E\|a(T)Y_0+[b(T)-1]Y_1\|^2=B_{\mathrm{end}}(T),
\]
by independence and the centered standard Gaussian reference. Apply the conditional Wasserstein triangle inequality, Minkowski's inequality over $X$, and the truncated version of Theorem \ref{thm_fm_distribution}. Applying Minkowski also over fitting randomness proves the expectation statement.
\end{proof}
The endpoint term satisfies $B_{\mathrm{end}}(T)=O((1-T)^2)$ for linear and trigonometric schedules and $O(1-T)$ for F\"ollmer schedules. A deterministic sequence $T_n\uparrow1$ therefore gives consistency when $K_{n,w}(T_n)\mathbb E\mathcal E_{w,[0,T_n]}(\boldsymbol f_n)\to0$.

\begin{example}[The exact reciprocal-weight threshold for translations]
\label{ex_weight_failure}
Let $d=1$, take independent standard Gaussian endpoints independent of $X$ and use trigonometric interpolation. The marginals are stationary and $v^*=0$. Every integrable response-independent field $f(t)$ translates the reference by $\int_0^1 f$, with $\ell=0$. If $I_w<\infty$, $f=1/(wI_w)$ translates by one and has squared velocity risk $1/I_w$. Thus the factor $K_{n,w}(1)=I_w$ in (\ref{fm_distribution_transfer}) is exact for this family.

For arbitrary $w$ put $h_j=\min\{1/w,j\}$, $A_j=\int_0^1 h_j$, and $f_j=h_j/A_j$. These bounded fields all translate by one and satisfy
\[
 \mathcal W_j(1)=1,\qquad
 \mathcal E_w(f_j)=A_j^{-2}\int_0^1 w h_j^2\,\mathrm dt\leq A_j^{-1}.
\]
If $I_w=\infty$, then $A_j\uparrow\infty$ and the risks vanish. If $I_w<\infty$, monotone convergence gives $\mathcal E_w(f_j)\to 1/I_w$. Thus the same sharp constant applies when each field must be bounded, with no common envelope imposed.
\end{example}

\subsection{A stable class of joint ReLU velocity fields}
\label{sub_stable_grid}
The preceding bounds depend on stability of the fitted field. We now impose this property by design. The construction uses the finite minimum in the Lipschitz extension formula of \citet{mcshane1934extension}. Its role here is to turn a uniformly accurate approximation into a stable field, even if the network values on the grid fail a Lipschitz constraint.

Use the classes $\mathcal F_n$ and sequences $(R_n,B_n,\delta_n)$ constructed for Corollary \ref{cor_fm_expanding_holder} or Theorem \ref{thm_fm_intrinsic_unbounded}. Write $\mathcal B_n=K_{R_n}$ or $\mathcal Q_{R_n}$, respectively, and let $\bar v_n$ denote the population representative on $\mathcal B_n$. Fix a finite deterministic $\delta_n$-net $G_n\subset[-R_n,R_n]^d$ of the response cube in maximum norm. For $L\geq0$ and $\boldsymbol f\in\mathcal F_n$ put
\begin{equation}
\label{eq_grid_class}
 (\mathsf T_n\boldsymbol f)_j(x,y,t)
 =\operatorname{clip}_{B_n}\!
 \left(\min_{z\in G_n}\{f_j(x,z,t)+L\|y-z\|_\infty\}\right),
 \qquad j=1,\ldots,d.
\end{equation}
All grid evaluations use the same network parameters. The empirical objective is minimized over $\mathsf T_n\mathcal F_n$ from the outset.

\begin{theorem}[Stable joint estimation and generation]
\label{thm_stable_grid}
Assume the hypotheses of Corollary \ref{cor_fm_expanding_holder} or Theorem \ref{thm_fm_intrinsic_unbounded}. On each $\mathcal B_n$ require the \emph{same} representative $\bar v_n$ to satisfy the quantitative approximation bound and, for a fixed known $L\geq0$,
\[
 \|\bar v_n(x,y,t)-\bar v_n(x,y',t)\|_\infty
       \leq L\|y-y'\|_\infty .
\]
Every member of $\mathsf T_n\mathcal F_n$ is representable by a ReLU network and satisfies Assumption \ref{ass_sec4_flow} with $\ell_n=\sqrt d\,L$. For a measurable approximate minimizer $\boldsymbol g_n$ over this class, with tolerance $\varepsilon_{\mathrm{opt}}$, put
\[
 a_n=r_n(D,q_D)+\varepsilon_{\mathrm{opt}},
\]
using the dimension and logarithmic exponent in (\ref{fm_generation_explicit_rate}). For integrated fitting or fixed simulation with any deterministic $M\geq1$,
\begin{equation}
\label{eq_grid_result}
 \mathbb E\mathcal E_w(\boldsymbol g_n)\leq C a_n,\qquad
 \mathbb E\mathcal W_n(1)\leq C e^{2\sqrt d L}I_w a_n
 \quad\text{if } I_w<\infty .
\end{equation}
The velocity bound holds regardless of $I_w$. The constants are independent of $n$ and $M$.
\end{theorem}

\begin{proof}
For each fixed $z$, the dependence on $y$ in (\ref{eq_grid_class}) is through $L\|y-z\|_\infty$. The minimum and clipping preserve this coordinatewise $L$-Lipschitz bound. This gives a Euclidean response-Lipschitz bound $\sqrt d L$. Boundedness and continuity give unique measurable flows with finite second moments. The identities $\max(u,v)=v+(u-v)_+$ and $\min(u,v)=-\max(-u,-v)$ implement (\ref{eq_grid_class}) exactly with ReLU operations.

For any two networks, the difference of the minima at a given input is at most the largest absolute difference on the grid. Hence
\[
 \|\mathsf T_n\boldsymbol f-\mathsf T_n\boldsymbol g\|_\infty
 \leq \|\boldsymbol f-\boldsymbol g\|_\infty,\qquad
 \log N(\eta,\mathsf T_n\mathcal F_n,\|\cdot\|_\infty)
 \leq H_n^\infty(\eta).
\]
 Take an approximant within $\delta_n$ of $\bar v_n$ on $\mathcal B_n$. At each point of that box every term in the minimum is at least $\bar v_{n,j}(x,y,t)-\delta_n$. A nearest grid point gives a term at most $\bar v_{n,j}(x,y,t)+(1+2L)\delta_n$. Output clipping preserves these bounds because $|\bar v_{n,j}|\leq B_n$. Thus the squared approximation error on the box is $O(\delta_n^2)$, and the original tail bounds apply outside it. Substitution into (\ref{fm_tail_oracle_mean}) or Proposition \ref{prop_fm_simulated_oracle}(a) proves the velocity bound. Theorem \ref{thm_fm_distribution} gives the second inequality.
\end{proof}

The rescaling arguments in Appendices \ref{app_fm_expanding_construction} and \ref{app_intrinsic_growth_construction} apply to each such representative. A sharper approximation-growth exponent requires this same compatibility. In Example \ref{ex_intrinsic_gaussian_target}, one can take $L$ to bound the maximum absolute row sum of $C(t)S(t)^{-1}$. A regular grid requires $O((1+R_n/\delta_n)^d)$ evaluations per input. The expanded computation graph grows with the grid, while the trainable parameters are shared. The proof requires fitting the transformed class. Applying the transformation after fitting need not preserve empirical optimality.

\subsection{Generation through a conditional-mean predictor}
\label{sub_mean_generation}

For a fitted predictor satisfying Proposition \ref{prop_mean_statistical_transfer}, apply (\ref{fm_distribution_transfer}) to $\boldsymbol f_{\widehat m_n}=\alpha y+\kappa\widehat m_n$ under Assumption \ref{ass_sec4_flow}. The resulting bound uses the prediction weight $w\kappa^2$ and the stability factor $K_{n,w}(t)$. A uniform response-Lipschitz bound $L_{m,n}(t)$ on $\widehat m_n$ gives the sufficient coefficient
$\ell_n(t)=\max\{0,\alpha(t)+|\kappa(t)|L_{m,n}(t)\}$
when integrable. Appendix \ref{app_mean_check} gives a sharper Jacobian criterion. The endpoint risk condition (\ref{endpoint_prediction_decay}) alone does not control stability.

\begin{example}[A fitted class with exact endpoint cancellation]
\label{ex_generation_endpoint_cancellation}
For $a(t)=\cos(\pi t/2)$ and $b(t)=\sin(\pi t/2)$, parameterize candidates by
\[
 m_h(x,y,t)=b(t)y+a(t)^2h(x,y,t).
\]
Since $a\dot a+b\dot b=0$ and $\kappa a^2=\dot b$, every candidate satisfies
\[
 \boldsymbol f_{m_h}(x,y,t)=\dot b(t)h(x,y,t),\qquad 0<t<1.
\]
Thus the singular coefficients cancel algebraically throughout the class. If $h$ is bounded and continuous through the endpoints, the induced field extends continuously there. If $h$ has a deterministic response-Lipschitz bound $L_{h,n}(t)$, uniform in $x$ and fitting randomness, then
\[
 \ell_n(t)=|\dot b(t)|L_{h,n}(t)
\]
verifies the one-sided inequality whenever it is integrable. A uniform bound on its integral controls the stability factor for any fixed weight with integrable reciprocal.

Joint measurability, continuity in $(y,t)$, boundedness and an integrable deterministic response-Lipschitz bound on $h$ ensure unique learned flows with finite second moments. The mixture in Section \ref{sub_shape_mixture} uses $h=rT_u$.
\end{example}

\subsection{Conditional KL error under additional regularity}
\label{sub_generation_kl}

The preceding Wasserstein bounds allow targets without densities. Even for smooth positive densities and uniformly Lipschitz fields, vanishing velocity and Wasserstein errors need not imply KL convergence. The following example isolates this distinction from the loss-weight obstruction in Example \ref{ex_weight_failure}.

\begin{example}[Small displacement with persistent KL error]
\label{ex_kl_oscillations}
Let $X$ be deterministic, $Y_0,Y_1$ independent standard normal variables, $a(t)=\cos(\pi t/2)$, $b(t)=\sin(\pi t/2)$, and $w=1$. Then the population interpolation is stationary with density $\phi_1$ and velocity $v^*=0$. For $N\geq1$, let $q_N$ be the terminal density generated from $\phi_1$ by the autonomous field $f_N(y)=\sin(Ny)/N$. These fields satisfy $\|f_N'\|_\infty\leq1$, and
\[
 \mathcal E_1(f_N)=\frac{1-e^{-2N^2}}{2N^2},\qquad
 W_2^2(q_N,\phi_1)\leq N^{-2}.
\]
Nevertheless,
\begin{equation}
\label{fm_kl_oscillatory_limit}
 \lim_{N\to\infty}\mathrm{KL}(\phi_1\|q_N)
 =\lim_{N\to\infty}\mathrm{KL}(q_N\|\phi_1)
 =2\log\cosh(1/2)>0.
\end{equation}
The terminal densities retain spatial oscillations as the displacements vanish. Here $\|f_N''\|_\infty=N$, illustrating the need for additional control beyond a uniform response-Jacobian bound. Appendix \ref{app_generation_kl} gives the calculation.
\end{example}

The ODE change-of-variables formula involves the divergence of the velocity along inverse trajectories \citep[Lemma 25 and Corollary 27]{albergo2023stochastic}. Equivalently, differentiating KL along two flows introduces their score difference. We state a weighted conditional form of \citet[Lemma 21]{albergo2023stochastic}, then give sufficient conditions on the fields for both KL directions. These results concern exact ODE laws and require no density of $P_X$.

Write $p_{t,x}=\rho_x^*(\cdot,t)$ and $q_{t,x}=\widehat\rho_{n,x}(\cdot,t)$ for the population and generated densities, and put
\[
 s_{t,x}=\nabla_y\log p_{t,x},\qquad
 \widehat s_{t,x}=\nabla_y\log q_{t,x},\qquad
 \mathcal K_n=\mathbb E_X\mathrm{KL}(p_{1,X}\|q_{1,X}).
\]
Here $\widehat s$ is the score of the density generated by $\boldsymbol f_n$, which need not equal a separately fitted score or a proxy computed from the fitted velocity. Define the integrated Fisher divergence
\begin{equation}
\label{fm_kl_fisher_risk}
 \mathcal J_{n,1/w}
 :=\int_0^1\frac1{w(t)}\mathbb E
 \|\widehat s_{t,X}(Y_t)-s_{t,X}(Y_t)\|^2\,\mathrm dt.
\end{equation}
As in (\ref{fm_analysis_risk}), the inner expectation uses a fresh population state and conditions on $\mathcal G_n$.

\begin{proposition}[Conditional KL transfer]
\label{prop_conditional_kl}
Almost surely over fitting randomness, suppose that, for $P_X$-almost every $x$, $p_{t,x}$ and $q_{t,x}$ are positive classical solutions of the continuity equations driven by $\boldsymbol v_x^*$ and $\boldsymbol f_{n,x}$, respectively, with common initial density $\phi_d$ of $N(0,I_d)$. Assume that $\mathrm{KL}(p_{t,x}\|q_{t,x})$ is finite and absolutely continuous in $t$, and that integrability and decay justify differentiation of the entropy and integration by parts without boundary terms. If $\mathcal E_w(\boldsymbol f_n)$ and $\mathcal J_{n,1/w}$ are finite, then
\begin{align}
\label{fm_kl_identity}
 \mathcal K_n
 &=\int_0^1\mathbb E\left[
 e_n(X,Y_t,t)^\top
 \{\widehat s_{t,X}(Y_t)-s_{t,X}(Y_t)\}\right]\,\mathrm dt,\\
\label{fm_kl_transfer}
 \mathcal K_n
 &\leq\{\mathcal E_w(\boldsymbol f_n)\mathcal J_{n,1/w}\}^{1/2}.
\end{align}
Consequently,
\begin{equation}
\label{fm_kl_mean_transfer}
 \mathbb E\mathcal K_n
 \leq\{\mathbb E\mathcal E_w(\boldsymbol f_n)\,
            \mathbb E\mathcal J_{n,1/w}\}^{1/2}.
\end{equation}
If the same differentiation and integrability conditions hold with $p,q$ interchanged, and $q_{t,x}(y)\leq A p_{t,x}(y)$ uniformly in $x,y,t$, then
\begin{equation}
\label{fm_kl_reverse_transfer}
 \mathbb E_X\mathrm{KL}(q_{1,X}\|p_{1,X})
 \leq A\{\mathcal E_w(\boldsymbol f_n)\mathcal J_{n,1/w}\}^{1/2}.
\end{equation}
\end{proposition}

Weighted Cauchy--Schwarz applied to (\ref{fm_kl_identity}) explains the reciprocal weight in (\ref{fm_kl_fisher_risk}). If $\mathbb E\mathcal E_w(\boldsymbol f_n)\leq R_n$ and $\mathbb E\mathcal J_{n,1/w}\leq J_n$, the target-to-model KL risk is at most $\sqrt{R_nJ_n}$. A uniform bound on $J_n$ gives order $\sqrt{R_n}$; $J_n\lesssim R_n$ preserves the velocity-risk rate. Both require information beyond the statistical assumptions of Sections \ref{sec_theory}--\ref{sec_fm_intrinsic}.

The next result bounds the scores using only response regularity and the Gaussian initial law. For positive densities write
\[
 J(p,q)=\mathrm{KL}(p\|q)+\mathrm{KL}(q\|p),\qquad
 \mathcal D_n=\mathbb E_X J(p_{1,X},q_{1,X}).
\]
Thus $\mathcal D_n$ measures terminal error in both directions, while $\mathcal J_{n,1/w}$ in (\ref{fm_kl_fisher_risk}) concerns scores along the path. All spatial derivatives below are in the response, and $\|\cdot\|_{\mathrm{op}}$ is the Euclidean operator norm.

\begin{proposition}[Sufficient response regularity for KL transfer]
\label{prop_kl_response_regularity}
Suppose the population flow has marginals $\mu_{t,x}$. For $P_X$-almost every $x$, assume that each field $g\in\{\boldsymbol v_x^*,\boldsymbol f_{n,x}\}$ is continuous in time and twice continuously differentiable in response, with response derivatives jointly continuous in response and time. Assume joint measurability in all variables and deterministic constants $B,L,H<\infty$, uniform in $x,n$ and fitting outcomes, such that
\begin{equation}
\label{fm_kl_regularity}
 \|g(0,t)\|\leq B,\qquad
 \|D_y g(y,t)\|_{\mathrm{op}}\leq L,\qquad
 \|\nabla_y\operatorname{div}_y g(y,t)\|\leq H
 \quad(y\in\mathbb R^d,\ 0\leq t\leq1).
\end{equation}
Both flows start from $N(0,I_d)$. If $I_w<\infty$, the entropy identities of Proposition \ref{prop_conditional_kl} hold in both directions. For $C=C(d,B,L,H)$, conditionally on fitting,
\begin{equation}
\label{fm_kl_regular_rate}
 \mathcal J_{n,1/w}\leq C I_w,\qquad
 \mathcal D_n\leq C\sqrt{\mathcal W_n(1)}
 \leq C'\{I_w\mathcal E_w(\boldsymbol f_n)\}^{1/2}.
\end{equation}
The inequalities also hold with fitting expectations on each risk. No density-ratio bound is required.
\end{proposition}

Appendix \ref{app_generation_kl} derives a linear growth bound for both scores. The terminal comparison then follows from \citet[Proposition 1]{polyanskiy2016wasserstein}. The Gaussian pushforwards here have positive densities everywhere, excluding bounded-support and singular targets. We next relax the derivative condition. A direct argument with the terminal log densities gives the full range of exponents without differentiating KL in time.

\begin{theorem}[Sharp KL transfer under H\"older continuity of the divergence]
\label{thm_kl_sharp}
Fix $0<s\leq1$. Retain the Gaussian initial law, population marginal identification and measurability in Proposition \ref{prop_kl_response_regularity}. Assume that each field $g$ and its response Jacobian are continuous in $(y,t)$, with the first two bounds in (\ref{fm_kl_regularity}). Replace the last bound by
\begin{equation}
\label{eq_div_holder}
 |\operatorname{div}_y g(y,t)-\operatorname{div}_y g(z,t)|
 \leq H_s\|y-z\|^s
\end{equation}
uniformly in the covariate, time and fitting outcome. If $I_w<\infty$, almost surely over fitting,
\begin{equation}
\label{eq_fractional_transfer}
 \mathcal D_n\leq C \mathcal W_n(1)^{s/(1+s)}
 \leq C'\{I_w\mathcal E_w(\boldsymbol f_n)\}^{s/(1+s)} ,
\end{equation}
where the constants depend only on $d,B,L,H_s,s$. The same bounds hold with fitting expectations on each risk. For either KL direction the exponent on squared velocity risk and on squared Wasserstein error cannot be increased uniformly, even for $d=1$ and $w=1$.
\end{theorem}

\begin{proof}
Condition on the fit and fix an admissible covariate. Write $p,q$ for the terminal densities, $D=W_2(p,q)$ and $J=J(p,q)$. Both flows and their inverses have Lipschitz constant at most $e^L$ and uniform linear growth. The inverse-flow formula (\ref{eq_inverse_log}) gives
$\log(p/q)=A+B_0$. Here $A$ is the difference of the Gaussian log densities at the two inverse images and $B_0$ is the difference of the signed integrals of the divergences along inverse paths. Hence
\[
 |A(u)-A(v)|\leq C(1+\|u\|+\|v\|)\|u-v\|,\qquad
 \|B_0\|_\infty+[B_0]_{C^s}\leq C ,
\]
where the seminorm uses first differences, also at $s=1$. Indeed, $|\operatorname{div}g|\leq dL$, and (\ref{eq_div_holder}) applies along inverse paths at distance at most $e^L\|u-v\|$. The uniform second moments give $J\leq C$.

Convolve $B_0$ with a smooth compactly supported probability kernel at scale $0<h\leq1$ to obtain $B_h$. The H\"older bound and the zero integral of the kernel derivative give
$\|B_h-B_0\|_\infty\leq Ch^s$ and $\|\nabla B_h\|_\infty\leq Ch^{s-1}$. In $J=\int(p-q)\log(p/q)$, integrate $A+B_h$ using an optimal coupling and Cauchy--Schwarz. Bound the remainder by $Ch^s\|p-q\|_1$ and apply Pinsker's inequality. Thus
\[
 J\leq CD+Ch^{s-1}D+Ch^s\sqrt J
 \leq \tfrac12 J+C'(h^{s-1}D+h^{2s}).
\]
For $0<D\leq1$ take $h=D^{1/(1+s)}$. Equality of the laws covers $D=0$, and the uniform bound on $J$ covers $D>1$. This proves $J\leq C(D^2)^{s/(1+s)}$. Jensen's inequality over $X$ and Theorem \ref{thm_fm_distribution} give (\ref{eq_fractional_transfer}), since $\ell_n=L$. Apply Jensen again over fitting.

For sharpness, use the stationary Gaussian model of Example \ref{ex_kl_oscillations}. Write $\gamma=N(0,1)$ and let $Q_{N,s}$ be the terminal law of $g_{N,s}(y)=N^{-(1+s)}\sin(Ny)$. Its derivative is $N^{-s}\cos(Ny)$ with $s$-H\"older seminorm at most $2^{1-s}$, since $\min(2,u)\leq2^{1-s}u^s$ for $u\geq0$. We claim
\begin{equation}
\label{eq_kl_sharp}
\begin{aligned}
 \mathcal E_1(g_{N,s})&=(1-e^{-2N^2})/(2N^{2+2s}),\\
 \mathrm{KL}(\gamma\|Q_{N,s})&=1/(4N^{2s})+O(N^{-3s}),\\
 \mathrm{KL}(Q_{N,s}\|\gamma)&=1/(4N^{2s})+O(N^{-3s}).
\end{aligned}
\end{equation}
The first identity follows from the Gaussian characteristic function. The terminal map and its inverse are the maps in Example \ref{ex_kl_oscillations} at times $\pm a_N$, $a_N=N^{-s}$. For either map $T$, Appendix \ref{app_generation_kl} gives
\[
 |T(y)-y|\leq N^{-1-s},\qquad
 T'(y)=\{\cosh a_N\mp\sinh a_N\cos(Ny)\}^{-1}
       =1\pm a_N\cos(Ny)+O(a_N^2)
\]
uniformly in $y$. Change of variables and Gaussian integration by parts with $Y\sim\gamma$ yield
\[
 \mathrm{KL}(T_\#\gamma\|\gamma)
 =\tfrac12\mathbb E|T(Y)-Y|^2+
 \mathbb E\{T'(Y)-1-\log T'(Y)\}.
\]
The first term is $O(N^{-2-2s})$. Taylor expansion at one and
$\mathbb E\cos^2(NY)=(1+e^{-2N^2})/2$ give the claimed leading term for the second. KL is invariant under applying the same inverse diffeomorphism to both laws, so the two signs give the two directions. Since $W_2^2(\gamma,Q_{N,s})\leq N^{-2-2s}$ by the displacement bound, comparing powers proves sharpness for both input errors.
\end{proof}

At $s=1$ the example even has $\|g_{N,1}''\|_\infty\leq1$, proving sharpness under (\ref{fm_kl_regularity}). Bounded divergence alone permits the persistent KL error of Example \ref{ex_kl_oscillations}. For $s<1$ the theorem concerns terminal densities and makes no assertion about classical scores. This example establishes sharpness for deterministic transfer over the indicated fields. It leaves open sharpness within a particular neural class and the statistical minimax rate over realizable interpolation models.

\subsection{A finite neural class with smooth response dependence}
\label{sub_smooth_class}

The minimum in (\ref{eq_grid_class}) can introduce kinks. To control KL we use the same base network at several response nodes and combine its values by a cubic spline. A scalar normalization bounds the differences of the coefficients for every parameter choice. It leaves a good approximant unchanged.

Use the ambient or intrinsic construction of Theorem \ref{thm_stable_grid} with $R=R_n$, $\delta=\delta_n\leq1/4$ and $h=\sqrt\delta$. For the base class $\mathcal F_n^+$ enlarge the approximation box to $K_{R+2}$ or $\mathcal Q_{R+2}$ and use the corresponding output bound $B_n^+$. In the ambient case clip covariates at $R+2$. On the manifold keep the original covariate clipping radius $R_X$. For $j\in\mathbb Z^d$ with $hj\in[-R-2,R+2]^d$ put $c_j=\boldsymbol f(x,hj,t)$ and $\Delta_i c_j=c_{j+e_i}-c_j$, using the coordinate unit vectors $e_i$. For positive constants $b_0,b_1,b_2$ define
\begin{equation}
\label{eq_spline_scale}
 A(c)=\max\left\{1,\frac{\|c_0\|_\infty}{b_0},
 \max_{i,j}\frac{\|\Delta_i c_j\|_\infty}{b_1 h},
 \max_{i,k,j}\frac{\|\Delta_i\Delta_k c_j\|_\infty}{b_2 h^2}\right\}.
\end{equation}
Use all differences within the grid, including repeated and mixed directions. Let $\lambda$ linearly interpolate $a\mapsto1/a$ at dyadic knots from one up to the first power of two at least
$\max\{2,B_n^+/b_0,2B_n^+/(b_1h),4B_n^+/(b_2h^2)\}$.
Thus $1\leq a\lambda(a)\leq9/8$ on the required interval.

Let $B_3$ be the centered cardinal cubic B-spline supported on $[-2,2]$. Use a $C^2$ scalar saturation $\chi_R$ equal to the identity on $[-R,R]$, with range in $[-R-1/2,R+1/2]$, specified in Appendix \ref{app_smooth_class}. Define
\begin{equation}
\label{eq_smoothed_class}
 (\mathsf S_n\boldsymbol f)(x,y,t)
  =\sum_j \lambda(A(c))c_j
       \prod_{i=1}^d B_3\big(\chi_R(y_i)/h-j_i\big).
\end{equation}
The normalization depends on $(x,t)$ alone for fixed parameters. All operations in (\ref{eq_smoothed_class}) have finite implementations with ReLU and squared-ReLU activations.

\begin{corollary}[Spline networks for KL transfer]
\label{cor_smooth_class}
Assume the statistical hypotheses of Theorem \ref{thm_stable_grid}, $I_w<\infty$, and the population hypotheses of Proposition \ref{prop_kl_response_regularity}. Suppose the representatives used for approximation on the enlarged boxes have uniformly bounded values at $y=0$ and uniformly bounded continuous first and second response derivatives. For sufficiently large fixed $b_0,b_1,b_2$ depending only on these bounds, every field in $\mathsf S_n\mathcal F_n^+$ has uniformly bounded values at zero and uniformly bounded first and second response derivatives. For a measurable approximate minimizer $\boldsymbol f_n$ over this class, with either fitting objective and $a_n$ as in Theorem \ref{thm_stable_grid},
\[
 \mathbb E\mathcal E_w(\boldsymbol f_n)\leq C a_n,\qquad
 \mathbb E\mathcal W_n(1)\leq C I_w a_n,\qquad
 \mathbb E\mathcal D_n\leq C\sqrt{I_w a_n}.
\]
\end{corollary}

Appendix \ref{app_smooth_class} proves the result. The construction uses $O((1+R_n/\sqrt{\delta_n})^d)$ shared evaluations per input and requires no derivative constraints during optimization. A large difference at one node can shrink all coefficients at the same $(x,t)$. The statistical bounds retain the optimization tolerance.

Both Theorem \ref{thm_stable_grid} and Corollary \ref{cor_smooth_class} also hold under the replacements of Corollary \ref{cor_fm_importance_holder}, for integrated fitting or (\ref{fm_importance_objective}), with $R_\varrho<\infty$ and the respective response assumptions unchanged. Appendix \ref{app_smooth_class} gives the argument. Appendix \ref{app_distribution_consequences} gives step counts for randomized Euler sampling with either class.

\section{A structured benchmark and the scope of sharpness}
\label{sec_lower_bounds}

For a mixture of two known Gaussian components, the response and time dependence of each candidate velocity can be computed analytically. We show that this yields a linear transfer of squared velocity risk to both KL losses, along with exact candidate-law generation. Only a function of the covariate needs to be estimated.

\subsection{A varying-weight mixture benchmark}
\label{sub_shape_mixture}

Fix $r>0$ and $0<\epsilon<1/2$, and consider
\begin{equation}
\label{shape_model}
 Y_1\mid X=x\sim\mu_{p,x}
   :=p(x)N(r,1)+\{1-p(x)\}N(-r,1),
 \qquad \epsilon\leq p(x)\leq1-\epsilon.
\end{equation}
The separation $r$ and weight bound $\epsilon$ are fixed. The mixing weight is identifiable from the regression mean through $p(x)=\{\mathbb E[Y_1\mid X=x]/r+1\}/2$. A scalar ReLU network represents the weight. The velocity also uses fixed logarithm and hyperbolic-tangent operations.

Take an independent $Y_0\sim N(0,1)$ and the standard trigonometric schedules of Example \ref{ex_basic_schedules}. Set $Y_t=a(t)Y_0+b(t)Y_1$ and $V_t=\dot a(t)Y_0+\dot b(t)Y_1$. For a measurable candidate weight $u$ with values in $[\epsilon,1-\epsilon]$, define
\begin{equation}
\label{shape_field}
 f_u(x,y,t)=r\dot b(t)
  \tanh\left(rb(t)y+\frac12\log\frac{u(x)}{1-u(x)}\right).
\end{equation}
The population field is $f_p$, and $Y_t\mid X=x$ is a mixture of $N(\pm rb(t),1)$ with weights $p(x)$ and $1-p(x)$. Its terminal mean and variance are $r(2p(x)-1)$ and $1+4r^2p(x)\{1-p(x)\}$, respectively. Thus the weight controls conditional shape as well as location. Bounded Gaussian coefficients and component means give uniform sub-Gaussian tails for the states and interpolation labels. For compact covariates and $w=1$, the moment and tail conditions in Section \ref{sub_fm_additive_assumptions} hold. Define
\[
 \mathcal E_{1,p}(f)
 :=\int_0^1\mathbb E_p|f(X,Y_t,t)-f_p(X,Y_t,t)|^2\,\mathrm{d}t,
\]
where the expectation uses the true endpoint law and, for a fitted field, a fresh population draw conditional on fitting randomness.

\paragraph*{The conditional-mean representation}
Let
\[
 T_u(x,y,t)=\tanh\left(rb(t)y+\frac12\log\frac{u(x)}{1-u(x)}\right).
\]
For the candidate endpoint law $\mu_{u,x}$, Gaussian conditioning gives
\begin{equation}
\label{shape_conditional_mean}
 m_u(x,y,t)=b(t)y+r a(t)^2T_u(x,y,t).
\end{equation}
At $u=p$, this is the clean-response conditional mean $\mathbb E[Y_1\mid X,Y_t]$ from Section \ref{sub_fm_denoising}. The regression mean identifying $p$, by contrast, conditions only on $X$.

Writing $c_0=\pi/2$, the schedule coefficients in (\ref{denoising_schedule_coefficients}) satisfy $\alpha(t)=-c_0b(t)/a(t)$ and $\kappa(t)=c_0/a(t)$ for $t<1$. Substitution into (\ref{shape_conditional_mean}) yields
\[
 \alpha(t)y+\kappa(t)m_u(x,y,t)
 =r\dot b(t)T_u(x,y,t)=f_u(x,y,t).
\]
The singular coefficients cancel for every candidate $u$, and the resulting field extends continuously through $t=1$. Moreover,
\[
 \partial_y f_u=r^2b(t)\dot b(t)\{1-T_u^2\},\qquad
 |f_u|\leq c_0r,\qquad
 0\leq\partial_y f_u\leq\pi r^2/4.
\]
As in Example \ref{ex_generation_endpoint_cancellation}, boundedness and uniform response-Lipschitz control give unique measurable full-interval flows with finite second moments. The bound
\[
 \ell(t)=r^2b(t)\dot b(t),\qquad
 \int_0^1\ell(t)\,\mathrm dt=r^2/2
\]
gives $K_{n,1}(1)\leq e^{r^2}$ uniformly in $n$ and $M$. Theorem \ref{thm_shape_mixture}(a) identifies the generated marginals. Although $m_u$ grows linearly in $y$, its induced field is bounded and satisfies the required flow conditions. The loss identity becomes
\[
 \mathcal E_{1,p}(f_u)
 =\int_0^1\kappa(t)^2\mathbb E_p
       |m_u(X,Y_t,t)-m_p(X,Y_t,t)|^2\,\mathrm{d}t.
\]
Thus conditional-mean fitting with weight $\kappa^2$ is exactly equivalent to velocity fitting with $w=1$. The reduction in statistical complexity comes from the known response and time structure.

\paragraph*{Estimation and risk comparison}
Let $\mathcal X_0=[0,1]^k$ or the fixed manifold $\mathcal M$ in Assumption \ref{ass_intrinsic_support_smoothness}(a), and put $d_X=k$ or $m$, respectively. Let $\Pi_\beta$ be a fixed covariate $\beta$-H\"older ball of weights taking values in $[\epsilon,1-\epsilon]$. On the cube, use the extension convention of Section \ref{sec_theory}; on the manifold, use the fixed atlas and chartwise extension convention of Section \ref{sec_fm_intrinsic}, applied to the scalar weight. Scalar uniform norms are taken over $\mathcal X_0$. For velocity fields, define
\[
 \|f\|_{\infty,\mathcal X_0}:=\sup_{x\in\mathcal X_0,\,y\in\mathbb R,\,t\in[0,1]}|f(x,y,t)|,\qquad
 H_{n,\mathcal X_0}^{\infty}(\eta):=\log N(\eta,\mathcal F_n,\|\cdot\|_{\infty,\mathcal X_0}).
\]
Support-restricted covers suffice because all covariates lie in $\mathcal X_0$. Outer expectations include all fitting randomness; fitted-field population risks condition on $\mathcal G_n$.

\begin{theorem}[Stable estimation of a varying mixture shape]
\label{thm_shape_mixture}
Fix $r>0$, $0<\epsilon<1/2$, and $w=1$.

\textup{(a) Flow identification and risk comparison.}
For any covariate law supported on $\mathcal X_0$ and any measurable weights $u,p$ in $[\epsilon,1-\epsilon]$, every field \textup{(\ref{shape_field})} has a unique measurable flow generating $\mu_{u,x}$ at time one. For constants $c,C>0$ depending only on $r,\epsilon$,
\begin{equation}
\label{shape_risk_equivalence}
 c\|u-p\|_{L^2(P_X)}^2
 \leq\mathbb E_XW_2^2(\mu_{u,X},\mu_{p,X})
 \leq e^{r^2}\mathcal E_{1,p}(f_u)
 \leq C\|u-p\|_{L^2(P_X)}^2.
\end{equation}
For a fitted $u$, the comparison holds conditionally on fitting randomness, with velocity risk evaluated along the true independent-endpoint interpolation. No covariate smoothness or density assumption is needed for this part.

\textup{(b) Neural flow-matching estimation.}
Suppose $p\in\Pi_\beta$, $\beta>0$. For
\[
 \delta_n=\min\left\{\frac14,
 \left(\frac{\log^3(2n)}{n}\right)^{\beta/(2\beta+d_X)}\right\},
 \qquad \eta_n=c_\eta n^{-2},
\]
with fixed sufficiently small $c_\eta>0$, there are nonempty deterministic scalar ReLU classes $\mathcal U_n$, clipped to $[\epsilon,1-\epsilon]$, satisfying
\begin{align}
 \sup_{p\in\Pi_\beta}\inf_{u\in\mathcal U_n}\|u-p\|_\infty
 &\leq C\delta_n,\label{shape_scalar_approx}\\
 \log N(\eta_n,\mathcal U_n,\|\cdot\|_\infty)
 &\leq C\delta_n^{-d_X/\beta}\log^3(2n).
 \label{shape_scalar_entropy}
\end{align}
Fit $\mathcal F_n=\{f_u:u\in\mathcal U_n\}$ by either the integrated objective or the fixed simulated objective. Retain Section \ref{sec_theory}'s measurability conventions, with finite losses simultaneously over the class on one event of probability one. Let $\widehat u_n\in\mathcal U_n$ be measurable, with $f_{\widehat u_n}$ satisfying (\ref{fm_estimator}) for integrated fitting or (\ref{fm_simulated_estimator}) for fixed simulation, to deterministic tolerance $\varepsilon_{\mathrm{opt}}\geq0$. In the notation of Section \ref{sec_stable_generation}, set $\boldsymbol f_n=f_{\widehat u_n}$ and $\widehat\mu_{n,1,x}=\mu_{\widehat u_n,x}$. For $n\geq2$,
\begin{equation}
\label{shape_neural_rate}
 \mathbb E\mathcal E_{1,p}(f_{\widehat u_n})
 +\mathbb E\mathbb E_XW_2^2(\mu_{\widehat u_n,X},\mu_{p,X})
 \leq C\left(\frac{\log^3(2n)}n\right)^{2\beta/(2\beta+d_X)}
       +C\varepsilon_{\mathrm{opt}}.
\end{equation}
The bound is uniform over $\Pi_\beta$ and deterministic $M\geq1$. A tolerance of order $r_n(d_X,3)$ suffices to preserve the statistical rate. The equivalent weighted conditional-mean objective gives the same result. No density assumption on $P_X$ is required.

\textup{(c) Lower bound for arbitrary estimators.}
Assume additionally that $P_X$ has a density bounded above and away from zero with respect to Lebesgue measure on the cube or volume on the manifold, and that $\Pi_\beta$ contains a H\"older neighborhood of the constant $1/2$. For this fixed design law,
\begin{equation}
\label{shape_minimax_risk}
 \inf_{\widehat\mu}\sup_{p\in\Pi_\beta}
 \mathbb E_p\mathbb E_X
 W_2^2(\widehat\mu_X,\mu_{p,X})
 \ \geq\ c n^{-2\beta/(2\beta+d_X)}.
\end{equation}
The infimum is over all measurable conditional-law estimators based on the $n$ observed pairs, including estimators supplied with $P_X$ and auxiliary randomness whose conditional law given the data is parameter-independent.
\end{theorem}

Appendix \ref{app_shape_mixture} proves the theorem using an oracle inequality for conditional sub-Gaussian residuals. This avoids the logarithmic factors introduced by velocity truncation in the general analysis. Bounded fields and finite endpoint second moments ensure that losses are simultaneously finite; compact parameter sets and continuity yield measurable minimizers.

The scalar networks accept ambient covariates. On a manifold, the chart construction of Section \ref{sec_fm_intrinsic} gives approximation constants that depend on its geometry. Since $f_u$ is Lipschitz in $u$ uniformly over $(y,t)$, scalar approximation and entropy bounds extend to the velocity class without approximation on expanding response domains. Together with (\ref{shape_risk_equivalence}), uniform flow stability verifies the compatibility required by Corollary \ref{cor_generation_statistical_transfer}.

The same structure yields KL guarantees in both directions.

\begin{corollary}[KL guarantees for the mixture benchmark]
\label{cor_shape_kl}
In the setting of Theorem \ref{thm_shape_mixture}(a), let $\Phi$ denote the standard normal distribution function and set $a_r=2\Phi(r)-1>0$. For either ordered pair $(v,z)=(p,u)$ or $(u,p)$,
\begin{equation}
\label{shape_kl_equivalence}
 2a_r^2\|u-p\|_{L^2(P_X)}^2
 \leq\mathbb E_X\mathrm{KL}(\mu_{v,X}\|\mu_{z,X})
 \leq\frac{\|u-p\|_{L^2(P_X)}^2}{\epsilon(1-\epsilon)}
 \leq C_{r,\epsilon}\mathcal E_{1,p}(f_u).
\end{equation}
For a fitted weight $u$, these inequalities hold conditionally on fitting randomness. Consequently, the estimator in Theorem \ref{thm_shape_mixture}(b) satisfies
\begin{equation}
\label{shape_kl_neural_rate}
 \mathbb E\mathbb E_X\left[
 \mathrm{KL}(\mu_{p,X}\|\mu_{\widehat u_n,X})
 +\mathrm{KL}(\mu_{\widehat u_n,X}\|\mu_{p,X})\right]
 \leq C\left\{\left(\frac{\log^3(2n)}n\right)^{2\beta/(2\beta+d_X)}
 +\varepsilon_{\mathrm{opt}}\right\}.
\end{equation}
The bound holds for integrated fitting and every deterministic $M\geq1$, with a constant independent of $M$. Under the additional conditions of Theorem \ref{thm_shape_mixture}(c), the lower bound (\ref{shape_minimax_risk}) holds with $W_2^2$ replaced by either KL direction, separately.
\end{corollary}

Appendix \ref{app_shape_kl} obtains the upper comparison by data processing and the lower comparison by Pinsker's inequality. It also verifies (\ref{fm_kl_regularity}) and establishes $\mathcal J_{n,1}\leq C\|u-p\|_{L^2(P_X)}^2\leq C\mathcal E_{1,p}(f_u)$, together with a uniform density-ratio bound. The benchmark therefore satisfies the stronger Fisher control that preserves the velocity-risk rate. ReLU parameterization of the covariate weight is compatible with these response-regularity conditions because the response dependence in (\ref{shape_field}) is analytic.

\subsection{Exact rates and the scope of the lower bounds}
\label{sub_rate_interpretation}

\begin{corollary}[Flow matching over a finite collection of ReLU weights]
\label{cor_finite_mixture}
In the setting of Theorem \ref{thm_shape_mixture}(b) there is a deterministic finite collection of clipped scalar networks, independent of $P_X$, such that for either fitting objective its approximate minimizer $\widehat u$ satisfies
\[
\begin{aligned}
 &\mathbb E\mathcal E_{1,p}(f_{\widehat u})+
 \mathbb E\mathbb E_X\big[
 W_2^2(\mu_{\widehat u,X},\mu_{p,X})+
 \mathrm{KL}(\mu_{p,X}\|\mu_{\widehat u,X})
 +\mathrm{KL}(\mu_{\widehat u,X}\|\mu_{p,X})\big]\\
 &\hspace{30mm}\leq C\{n^{-2\beta/(2\beta+d_X)}+\varepsilon_{\mathrm{opt}}\}.
\end{aligned}
\]
The bound is uniform over $p\in\Pi_\beta$ and deterministic $M\geq1$.
\end{corollary}

\begin{proof}
For $0<\delta\leq1/4$, choose a uniform $\delta$-net of $\Pi_\beta$ with centers in the ball and log cardinality at most $C\delta^{-d_X/\beta}$ by the H\"older entropy bound \citep[Lemma 43]{groppe2024entropy}. On the manifold take the product of covers on the fixed chart rectangles, choosing one weight in each occupied cell. Starting at half the radius accounts for moving the centers into the class. For each center choose one clipped ReLU approximant with uniform error at most $\delta$, as in Appendix \ref{app_shape_mixture}. The resulting collection approximates every weight within $2\delta$, and the log cardinality bounds its induced field entropy at every positive radius. Theorem \ref{thm_shape_mixture}(a) and (\ref{shape_model_oracle}) at $\eta=\delta^2$ give expected velocity risk at most
$C\{\delta^2+\delta^{-d_X/\beta}/n\}+2\varepsilon_{\mathrm{opt}}$.
Take $\delta=\tfrac14 n^{-\beta/(2\beta+d_X)}$ and apply (\ref{shape_risk_equivalence}) and (\ref{shape_kl_equivalence}).
\end{proof}

Combining Corollary \ref{cor_finite_mixture} with Theorem \ref{thm_shape_mixture}(c) and Corollary \ref{cor_shape_kl}, we obtain, for each of the three distribution losses $\mathfrak L$ and under the design and class conditions in part (c),
\[
 \inf_{\widehat\mu}\sup_{p\in\Pi_\beta}
 \mathbb E_p\mathbb E_X\mathfrak L(\widehat\mu_X,\mu_{p,X})
 \asymp n^{-2\beta/(2\beta+d_X)}.
\]
The finite collection attains this order when the optimization tolerance is at most of this order. It needs no design density as input but may have exponentially many elements. Theorem \ref{thm_shape_mixture}(b) bounds minimization over a larger sparse class. Whether its logarithms can be removed remains open. A known-design projection provides a direct comparator in Appendix \ref{app_lower_bounds}.

The general results in Sections \ref{sec_theory}--\ref{sec_fm_intrinsic} instead approximate a velocity map with $k+d+1$ or $m+d+1$ inputs. Establishing a matching lower bound would require endpoint laws whose induced velocities are separated under their respective state laws, while their observed samples remain difficult to distinguish. Arbitrary joint H\"older functions need not be realizable as such velocities: time is simulated, and conditional-expectation identities constrain the response and time dependence.

Conditional-mean parameterization preserves the fitting objective when the schedule weight is included, but does not by itself improve the minimax exponent. Whether the general joint-input exponent is sharp, or can be improved by exploiting interpolation structure, remains open.

\section{Related work}
\label{sec_existing_works}

\subsection{Conditional interpolation and statistical estimation}

For each fixed $x$, the additive interpolation is the Gaussian interpolation flow of \citet{gao2024gaussian}. Their Theorem 3.1, Remark 3.5 and Lemma 4.1 give the continuity, velocity, score and covariance identities underlying Section \ref{sec_framework} and Appendix \ref{app_gaussian_identities}. Their full-interval flow results impose target and schedule hypotheses. Theorem \ref{pro_b} and the superposition argument allow singular target laws in our Wasserstein comparison.

Conditional stochastic interpolation \citep{huang2023conditional} already provides conditional regression identities and ODE/SDE generation. In version 3, Lemma 2.4 gives the integrated regression characterization, and Lemma 6.2 and Theorem 6.3 transfer velocity error to covariate-averaged Wasserstein error under flow regularity. Their Section 4 fits pointwise in time and their approximation is spatial in $(x,y)$. We analyze one parameter vector fitted and approximated jointly in $(x,y,t)$; the resulting $k+d+1$ exponent reflects that choice. Our additional results concern fixed auxiliary simulation at the observation-block level, unbounded inputs, intrinsic covariate geometry, explicit reciprocal-weight and fitted-class conditions, and a mixture model verifying all generation requirements together.

\citet{fukumizu2025flow} derive almost minimax Wasserstein rates under target-density and schedule assumptions. \citet{zhou2025error} treat bounded-support targets and additional score regularity. Here joint velocity smoothness gives general upper bounds. The minimax claims concern only the mixture model. Our approximation arguments build on \citet{schmidt2020nonparametric,schmidt2024correction,schmidt2019manifold,jiao2023deep}.

\subsection{Flow stability and KL control}

\citet{kunkel2026lipschitz} studies the dependence of flow estimation on spatial Lipschitz constants, using posterior covariance to identify suitable target and schedule conditions. Her analysis combines a velocity oracle inequality with approximation controlling both the field and its derivatives to obtain $W_1$ rates for certain unbounded distributions. This directly addresses compatibility of approximation and flow stability. Theorem \ref{thm_stable_grid} enforces stability in the response variables while retaining the approximation rate. The conditional setting, weighted $W_2^2$ bound, and observation-block simulation analysis provide different conclusions from that unconditional result.

\citet{gonzalez2026groupsort} impose layerwise constraints on GroupSort2 networks and study Wasserstein estimation under a Gaussian density-ratio model. The construction in Theorem \ref{thm_stable_grid} enforces stability only in the response variable, through a shared network evaluated on a finite grid. \citet[Theorem 8.2]{shikhman2026functional} couples a learned trajectory to a population characteristic for functional flow matching. Our comparison works conditionally at each covariate and retains the time weight and the one-sided response bound.
The KL identity in Proposition \ref{prop_conditional_kl} is a weighted conditional form of \citet[Lemma 21]{albergo2023stochastic}. \citet{su2025flowkl} bound forward KL by $A_1\varepsilon+A_2\varepsilon^2$ for squared velocity risk at most $\varepsilon^2$ and give a weak-solution counterexample in Proposition 6.1. Example \ref{ex_kl_oscillations} uses smooth fields with uniformly bounded Jacobians. Under linear score growth \citet[Proposition 1]{polyanskiy2016wasserstein} control the sum of the KL divergences by $W_2$. We derive such score growth for Proposition \ref{prop_kl_response_regularity}. Theorem \ref{thm_kl_sharp} treats H\"older divergences directly through the two terminal densities and proves sharpness at every $0<s\leq1$. At $s=1$ a term linear in $\varepsilon$ is generally unavoidable.

Diffusion analyses transfer score-estimation error to sampling guarantees \citep{lee2023convergence,chen2023improved}; early stopping and target-score regularity govern whether those bounds reach the unsmoothed target. Probability-flow ODE samplers with stochastic correctors \citep{chen2023probability} and progressively trained JKO flows \citep{cheng2024convergence} use different sampling procedures and error criteria. Their guarantees do not directly bound the generated-score discrepancy of the exact fitted ODE considered here.

\subsection{Parameterization and complementary settings}

\citet{li2025back} motivates clean-data prediction by target structure and limited network capacity. With linear schedules, its velocity conversion is $(m(x,y,t)-y)/(1-t)$ in our notation; $x$ here denotes the observed covariate. We allow general schedules and identify the effective prediction weight $w\kappa^2$. Matched induced classes have identical objectives and optimization tolerances. Endpoint-compatible constructions make this equivalence usable, while denominator clipping changes the field and requires a discrepancy bound.

The manifold in Section \ref{sec_fm_intrinsic} supports observed covariates. \citet{tian2026manifold} study transport to a data manifold, and \citet{qiu2025adaptive} consider learning latent dimension. Further complementary settings include shared representations and prediction with conditional laws \citep{tian2026enhancing,tian2026prediction}, sampling from an available unnormalized density \citep{qiu2024efficient}, and adversarial distribution fitting \citep{chen2022inferential}.

\section{Targeted numerical illustrations}
\label{sec_experiments}

We compare theory with simulation in a Gaussian location model and evaluate the oscillatory examples underlying the KL theorem. We then study how the simulation budget affects comparisons between estimators on the same mixture datasets. The nine-knot class is fixed throughout these comparisons, so they do not test a minimax exponent. Appendix \ref{app_experiment_details} describes the accompanying code and data.
\begin{figure}[!htbp]
\centering
\resizebox{\linewidth}{!}{
\begin{tikzpicture}[x=1cm,y=1cm,font=\scriptsize,inner sep=1pt]
\definecolor{navy}{HTML}{214C7B}
\definecolor{pine}{HTML}{00776C}
\definecolor{clay}{HTML}{AD491F}
\begin{scope}[xshift=0cm]
\node[font=\small\bfseries] at (1.92000,3.70000) {(a) Estimator variance};
\draw[gray!30,thin] (0.00000,0.22052) -- (3.84000,0.22052);
\node[anchor=east] at (-0.07000,0.22052) {0.004};
\draw[gray!30,thin] (0.00000,1.08244) -- (3.84000,1.08244);
\node[anchor=east] at (-0.07000,1.08244) {0.008};
\draw[gray!30,thin] (0.00000,1.94437) -- (3.84000,1.94437);
\node[anchor=east] at (-0.07000,1.94437) {0.016};
\draw[gray!30,thin] (0.00000,2.80630) -- (3.84000,2.80630);
\node[anchor=east] at (-0.07000,2.80630) {0.032};
\draw[black!70,thin] (0.11500,0.00000) -- (0.11500,-0.06500);
\node[anchor=north] at (0.11500,-0.10000) {1};
\draw[black!70,thin] (1.31833,0.00000) -- (1.31833,-0.06500);
\node[anchor=north] at (1.31833,-0.10000) {4};
\draw[black!70,thin] (2.52167,0.00000) -- (2.52167,-0.06500);
\node[anchor=north] at (2.52167,-0.10000) {16};
\draw[black!70,thin] (3.72500,0.00000) -- (3.72500,-0.06500);
\node[anchor=north] at (3.72500,-0.10000) {64};
\draw[black!70,thin] (0.00000,3.02000) -- (0.00000,0.00000) -- (3.84000,0.00000);
\node[] at (1.92000,-0.61000) {Draws per observation $M$};
\draw[navy,line width=.65pt,fill=navy] (0.65000,3.28000) circle[radius=1.75pt];
\node[anchor=west] at (0.79000,3.28000) {$n=64$};
\draw[navy,densely dashed,thin] (0.00000,1.91488) -- (3.84000,1.91488);
\draw[navy,thick] (0.11500,2.78672) -- (0.71667,2.42072) -- (1.06862,2.27262) -- (1.31833,2.19187) -- (1.51203,2.14095) -- (1.67029,2.10587) -- (1.80409,2.08023) -- (1.92000,2.06067) -- (2.02224,2.04525) -- (2.11369,2.03278) -- (2.19642,2.02249) -- (2.27195,2.01385) -- (2.34143,2.00650) -- (2.40576,2.00017) -- (2.46565,1.99465) -- (2.52167,1.98980) -- (2.57429,1.98551) -- (2.62390,1.98169) -- (2.67084,1.97826) -- (2.71536,1.97516) -- (2.75771,1.97235) -- (2.79809,1.96979) -- (2.83668,1.96745) -- (2.87362,1.96530) -- (2.90905,1.96332) -- (2.94310,1.96149) -- (2.97586,1.95980) -- (3.00743,1.95822) -- (3.03789,1.95675) -- (3.06731,1.95537) -- (3.09577,1.95409) -- (3.12333,1.95288) -- (3.15004,1.95175) -- (3.17596,1.95068) -- (3.20112,1.94967) -- (3.22557,1.94871) -- (3.24935,1.94781) -- (3.27250,1.94695) -- (3.29505,1.94614) -- (3.31703,1.94537) -- (3.33846,1.94463) -- (3.35938,1.94393) -- (3.37980,1.94326) -- (3.39976,1.94263) -- (3.41926,1.94202) -- (3.43834,1.94143) -- (3.45701,1.94087) -- (3.47529,1.94034) -- (3.49318,1.93982) -- (3.51072,1.93933) -- (3.52791,1.93885) -- (3.54476,1.93840) -- (3.56130,1.93796) -- (3.57752,1.93753) -- (3.59345,1.93712) -- (3.60909,1.93673) -- (3.62446,1.93635) -- (3.63955,1.93598) -- (3.65439,1.93563) -- (3.66898,1.93529) -- (3.68333,1.93495) -- (3.69744,1.93463) -- (3.71133,1.93432) -- (3.72500,1.93402);
\draw[navy,line width=.65pt,fill=navy] (0.11500,2.79254) circle[radius=1.75pt];
\draw[navy,line width=.65pt,fill=navy] (1.31833,2.18499) circle[radius=1.75pt];
\draw[navy,line width=.65pt,fill=navy] (2.52167,1.97564) circle[radius=1.75pt];
\draw[navy,line width=.65pt,fill=navy] (3.72500,1.91746) circle[radius=1.75pt];
\draw[clay,line width=.65pt,fill=clay] (2.46600,3.22600) rectangle (2.57400,3.33400);
\node[anchor=west] at (2.66000,3.28000) {$n=256$};
\draw[clay,densely dashed,thin] (0.00000,0.19102) -- (3.84000,0.19102);
\draw[clay,thick] (0.11500,1.05539) -- (0.71667,0.69563) -- (1.06862,0.54876) -- (1.31833,0.46838) -- (1.51203,0.41758) -- (1.67029,0.38254) -- (1.80409,0.35690) -- (1.92000,0.33732) -- (2.02224,0.32188) -- (2.11369,0.30939) -- (2.19642,0.29908) -- (2.27195,0.29042) -- (2.34143,0.28304) -- (2.40576,0.27669) -- (2.46565,0.27116) -- (2.52167,0.26629) -- (2.57429,0.26199) -- (2.62390,0.25815) -- (2.67084,0.25470) -- (2.71536,0.25160) -- (2.75771,0.24878) -- (2.79809,0.24621) -- (2.83668,0.24386) -- (2.87362,0.24170) -- (2.90905,0.23971) -- (2.94310,0.23787) -- (2.97586,0.23617) -- (3.00743,0.23458) -- (3.03789,0.23311) -- (3.06731,0.23173) -- (3.09577,0.23043) -- (3.12333,0.22922) -- (3.15004,0.22808) -- (3.17596,0.22701) -- (3.20112,0.22599) -- (3.22557,0.22503) -- (3.24935,0.22413) -- (3.27250,0.22327) -- (3.29505,0.22245) -- (3.31703,0.22167) -- (3.33846,0.22094) -- (3.35938,0.22023) -- (3.37980,0.21956) -- (3.39976,0.21892) -- (3.41926,0.21831) -- (3.43834,0.21772) -- (3.45701,0.21716) -- (3.47529,0.21662) -- (3.49318,0.21610) -- (3.51072,0.21560) -- (3.52791,0.21513) -- (3.54476,0.21467) -- (3.56130,0.21422) -- (3.57752,0.21380) -- (3.59345,0.21339) -- (3.60909,0.21299) -- (3.62446,0.21261) -- (3.63955,0.21224) -- (3.65439,0.21188) -- (3.66898,0.21154) -- (3.68333,0.21121) -- (3.69744,0.21088) -- (3.71133,0.21057) -- (3.72500,0.21027);
\draw[clay,line width=.65pt,fill=clay] (0.06100,0.98586) rectangle (0.16900,1.09386);
\draw[clay,line width=.65pt,fill=clay] (1.26433,0.40661) rectangle (1.37233,0.51461);
\draw[clay,line width=.65pt,fill=clay] (2.46767,0.20423) rectangle (2.57567,0.31223);
\draw[clay,line width=.65pt,fill=clay] (3.67100,0.14991) rectangle (3.77900,0.25791);
\end{scope}
\begin{scope}[xshift=5.15cm]
\node[font=\small\bfseries] at (1.92000,3.70000) {(b) Terminal KL};
\draw[gray!30,thin] (0.00000,0.00000) -- (3.84000,0.00000);
\node[anchor=east] at (-0.07000,0.00000) {$10^{-5}$};
\draw[gray!30,thin] (0.00000,0.60400) -- (3.84000,0.60400);
\node[anchor=east] at (-0.07000,0.60400) {$10^{-4}$};
\draw[gray!30,thin] (0.00000,1.20800) -- (3.84000,1.20800);
\node[anchor=east] at (-0.07000,1.20800) {$10^{-3}$};
\draw[gray!30,thin] (0.00000,1.81200) -- (3.84000,1.81200);
\node[anchor=east] at (-0.07000,1.81200) {$10^{-2}$};
\draw[gray!30,thin] (0.00000,2.41600) -- (3.84000,2.41600);
\node[anchor=east] at (-0.07000,2.41600) {$10^{-1}$};
\draw[gray!30,thin] (0.00000,3.02000) -- (3.84000,3.02000);
\node[anchor=east] at (-0.07000,3.02000) {$10^{0}$};
\draw[black!70,thin] (0.11500,0.00000) -- (0.11500,-0.06500);
\node[anchor=north] at (0.11500,-0.10000) {1};
\draw[black!70,thin] (1.14643,0.00000) -- (1.14643,-0.06500);
\node[anchor=north] at (1.14643,-0.10000) {4};
\draw[black!70,thin] (2.17786,0.00000) -- (2.17786,-0.06500);
\node[anchor=north] at (2.17786,-0.10000) {16};
\draw[black!70,thin] (3.20929,0.00000) -- (3.20929,-0.06500);
\node[anchor=north] at (3.20929,-0.10000) {64};
\draw[black!70,thin] (3.72500,0.00000) -- (3.72500,-0.06500);
\node[anchor=north] at (3.72500,-0.10000) {128};
\draw[black!70,thin] (0.00000,3.02000) -- (0.00000,0.00000) -- (3.84000,0.00000);
\node[] at (1.92000,-0.61000) {Frequency $N$};
\draw[navy,line width=.65pt,fill=navy] (0.21000,3.28000) circle[radius=1.75pt];
\node[anchor=west] at (0.33000,3.28000) {$s=0$};
\draw[navy,thick] (0.11500,2.78341) -- (0.63071,2.69819) -- (1.14643,2.66089) -- (1.66214,2.64973) -- (2.17786,2.64686) -- (2.69357,2.64614) -- (3.20929,2.64596) -- (3.72500,2.64591);
\draw[navy,line width=.65pt,fill=navy] (0.11500,2.78341) circle[radius=1.75pt];
\draw[navy,line width=.65pt,fill=navy] (0.63071,2.69819) circle[radius=1.75pt];
\draw[navy,line width=.65pt,fill=navy] (1.14643,2.66089) circle[radius=1.75pt];
\draw[navy,line width=.65pt,fill=navy] (1.66214,2.64973) circle[radius=1.75pt];
\draw[navy,line width=.65pt,fill=navy] (2.17786,2.64686) circle[radius=1.75pt];
\draw[navy,line width=.65pt,fill=navy] (2.69357,2.64614) circle[radius=1.75pt];
\draw[navy,line width=.65pt,fill=navy] (3.20929,2.64596) circle[radius=1.75pt];
\draw[navy,line width=.65pt,fill=navy] (3.72500,2.64591) circle[radius=1.75pt];
\draw[navy,densely dashed,thin] (0.11500,2.85644) -- (0.63071,2.70456) -- (1.14643,2.66090) -- (1.66214,2.64973) -- (2.17786,2.64686) -- (2.69357,2.64614) -- (3.20929,2.64596) -- (3.72500,2.64591);
\draw[navy,line width=.65pt,fill=white] (0.11500,2.85644) circle[radius=1.75pt];
\draw[navy,line width=.65pt,fill=white] (0.63071,2.70456) circle[radius=1.75pt];
\draw[navy,line width=.65pt,fill=white] (1.14643,2.66090) circle[radius=1.75pt];
\draw[navy,line width=.65pt,fill=white] (1.66214,2.64973) circle[radius=1.75pt];
\draw[navy,line width=.65pt,fill=white] (2.17786,2.64686) circle[radius=1.75pt];
\draw[navy,line width=.65pt,fill=white] (2.69357,2.64614) circle[radius=1.75pt];
\draw[navy,line width=.65pt,fill=white] (3.20929,2.64596) circle[radius=1.75pt];
\draw[navy,line width=.65pt,fill=white] (3.72500,2.64591) circle[radius=1.75pt];
\draw[pine,line width=.65pt,fill=pine] (1.48600,3.22600) rectangle (1.59400,3.33400);
\node[anchor=west] at (1.66000,3.28000) {$s=1/2$};
\draw[pine,thick] (0.11500,2.78341) -- (0.63071,2.52380) -- (1.14643,2.30567) -- (1.66214,2.11357) -- (2.17786,1.92940) -- (2.69357,1.74716) -- (3.20929,1.56532) -- (3.72500,1.38353);
\draw[pine,line width=.65pt,fill=pine] (0.06100,2.72941) rectangle (0.16900,2.83741);
\draw[pine,line width=.65pt,fill=pine] (0.57671,2.46980) rectangle (0.68471,2.57780);
\draw[pine,line width=.65pt,fill=pine] (1.09243,2.25167) rectangle (1.20043,2.35967);
\draw[pine,line width=.65pt,fill=pine] (1.60814,2.05957) rectangle (1.71614,2.16757);
\draw[pine,line width=.65pt,fill=pine] (2.12386,1.87540) rectangle (2.23186,1.98340);
\draw[pine,line width=.65pt,fill=pine] (2.63957,1.69316) rectangle (2.74757,1.80116);
\draw[pine,line width=.65pt,fill=pine] (3.15529,1.51132) rectangle (3.26329,1.61932);
\draw[pine,line width=.65pt,fill=pine] (3.67100,1.32953) rectangle (3.77900,1.43753);
\draw[pine,densely dashed,thin] (0.11500,2.85644) -- (0.63071,2.52855) -- (1.14643,2.30568) -- (1.66214,2.11357) -- (2.17786,1.92940) -- (2.69357,1.74716) -- (3.20929,1.56532) -- (3.72500,1.38353);
\draw[pine,line width=.65pt,fill=white] (0.06100,2.80244) rectangle (0.16900,2.91044);
\draw[pine,line width=.65pt,fill=white] (0.57671,2.47455) rectangle (0.68471,2.58255);
\draw[pine,line width=.65pt,fill=white] (1.09243,2.25168) rectangle (1.20043,2.35968);
\draw[pine,line width=.65pt,fill=white] (1.60814,2.05957) rectangle (1.71614,2.16757);
\draw[pine,line width=.65pt,fill=white] (2.12386,1.87540) rectangle (2.23186,1.98340);
\draw[pine,line width=.65pt,fill=white] (2.63957,1.69316) rectangle (2.74757,1.80116);
\draw[pine,line width=.65pt,fill=white] (3.15529,1.51132) rectangle (3.26329,1.61932);
\draw[pine,line width=.65pt,fill=white] (3.67100,1.32953) rectangle (3.77900,1.43753);
\draw[clay,line width=.65pt,fill=clay] (2.87000,3.35400) -- (2.80000,3.22800) -- (2.94000,3.22800) -- cycle;
\node[anchor=west] at (2.99000,3.28000) {$s=1$};
\draw[clay,thick] (0.11500,2.78341) -- (0.63071,2.34606) -- (1.14643,1.94423) -- (1.66214,1.56932) -- (2.17786,1.20276) -- (2.69357,0.83838) -- (3.20929,0.47455) -- (3.72500,0.11086);
\draw[clay,line width=.65pt,fill=clay] (0.11500,2.85741) -- (0.04500,2.73141) -- (0.18500,2.73141) -- cycle;
\draw[clay,line width=.65pt,fill=clay] (0.63071,2.42006) -- (0.56071,2.29406) -- (0.70071,2.29406) -- cycle;
\draw[clay,line width=.65pt,fill=clay] (1.14643,2.01823) -- (1.07643,1.89223) -- (1.21643,1.89223) -- cycle;
\draw[clay,line width=.65pt,fill=clay] (1.66214,1.64332) -- (1.59214,1.51732) -- (1.73214,1.51732) -- cycle;
\draw[clay,line width=.65pt,fill=clay] (2.17786,1.27676) -- (2.10786,1.15076) -- (2.24786,1.15076) -- cycle;
\draw[clay,line width=.65pt,fill=clay] (2.69357,0.91238) -- (2.62357,0.78638) -- (2.76357,0.78638) -- cycle;
\draw[clay,line width=.65pt,fill=clay] (3.20929,0.54855) -- (3.13929,0.42255) -- (3.27929,0.42255) -- cycle;
\draw[clay,line width=.65pt,fill=clay] (3.72500,0.18486) -- (3.65500,0.05886) -- (3.79500,0.05886) -- cycle;
\draw[clay,densely dashed,thin] (0.11500,2.85644) -- (0.63071,2.34951) -- (1.14643,1.94423) -- (1.66214,1.56932) -- (2.17786,1.20276) -- (2.69357,0.83838) -- (3.20929,0.47455) -- (3.72500,0.11086);
\draw[clay,line width=.65pt,fill=white] (0.11500,2.93044) -- (0.04500,2.80444) -- (0.18500,2.80444) -- cycle;
\draw[clay,line width=.65pt,fill=white] (0.63071,2.42351) -- (0.56071,2.29751) -- (0.70071,2.29751) -- cycle;
\draw[clay,line width=.65pt,fill=white] (1.14643,2.01823) -- (1.07643,1.89223) -- (1.21643,1.89223) -- cycle;
\draw[clay,line width=.65pt,fill=white] (1.66214,1.64332) -- (1.59214,1.51732) -- (1.73214,1.51732) -- cycle;
\draw[clay,line width=.65pt,fill=white] (2.17786,1.27676) -- (2.10786,1.15076) -- (2.24786,1.15076) -- cycle;
\draw[clay,line width=.65pt,fill=white] (2.69357,0.91238) -- (2.62357,0.78638) -- (2.76357,0.78638) -- cycle;
\draw[clay,line width=.65pt,fill=white] (3.20929,0.54855) -- (3.13929,0.42255) -- (3.27929,0.42255) -- cycle;
\draw[clay,line width=.65pt,fill=white] (3.72500,0.18486) -- (3.65500,0.05886) -- (3.79500,0.05886) -- cycle;
\end{scope}
\begin{scope}[xshift=10.13cm]
\node[font=\small\bfseries] at (1.92000,3.70000) {(c) Paired $W_2^2$ gap $(10^{-3})$};
\draw[gray!30,thin] (0.00000,0.39391) -- (3.84000,0.39391);
\node[anchor=east] at (-0.07000,0.39391) {$-10$};
\draw[gray!30,thin] (0.00000,1.05043) -- (3.84000,1.05043);
\node[anchor=east] at (-0.07000,1.05043) {$-5$};
\draw[gray!30,thin] (0.00000,1.70696) -- (3.84000,1.70696);
\node[anchor=east] at (-0.07000,1.70696) {$0$};
\draw[gray!30,thin] (0.00000,2.36348) -- (3.84000,2.36348);
\node[anchor=east] at (-0.07000,2.36348) {$5$};
\draw[gray!30,thin] (0.00000,3.02000) -- (3.84000,3.02000);
\node[anchor=east] at (-0.07000,3.02000) {$10$};
\draw[black!70,thin] (0.68000,0.00000) -- (0.68000,-0.06500);
\node[anchor=north] at (0.68000,-0.10000) {128};
\draw[black!70,thin] (1.92000,0.00000) -- (1.92000,-0.06500);
\node[anchor=north] at (1.92000,-0.10000) {512};
\draw[black!70,thin] (3.16000,0.00000) -- (3.16000,-0.06500);
\node[anchor=north] at (3.16000,-0.10000) {2048};
\draw[black!70,thin] (0.00000,3.02000) -- (0.00000,0.00000) -- (3.84000,0.00000);
\node[] at (1.92000,-0.61000) {Sample size $n$};
\draw[black!60,thin] (0.00000,1.70696) -- (3.84000,1.70696);
\draw[navy,line width=.65pt,fill=navy] (0.18000,3.28000) circle[radius=1.75pt];
\node[anchor=west] at (0.31000,3.28000) {FM8};
\draw[pine,line width=.65pt,fill=pine] (1.45600,3.22600) rectangle (1.56400,3.33400);
\node[anchor=west] at (1.64000,3.28000) {Reg.};
\draw[clay,line width=.65pt,fill=clay] (2.84000,3.35400) -- (2.77000,3.22800) -- (2.91000,3.22800) -- cycle;
\node[anchor=west] at (2.97000,3.28000) {MLE};
\draw[navy,semithick] (0.41500,0.18521) -- (0.41500,1.61695);
\draw[navy,semithick] (0.34100,0.18521) -- (0.48900,0.18521);
\draw[navy,semithick] (0.34100,1.61695) -- (0.48900,1.61695);
\draw[navy,line width=.65pt,fill=navy] (0.41500,0.90108) circle[radius=1.75pt];
\draw[pine,semithick] (0.68000,0.56272) -- (0.68000,1.29882);
\draw[pine,semithick] (0.60600,0.56272) -- (0.75400,0.56272);
\draw[pine,semithick] (0.60600,1.29882) -- (0.75400,1.29882);
\draw[pine,line width=.65pt,fill=pine] (0.62600,0.87677) rectangle (0.73400,0.98477);
\draw[clay,semithick] (0.94500,2.14354) -- (0.94500,2.88990);
\draw[clay,semithick] (0.87100,2.14354) -- (1.01900,2.14354);
\draw[clay,semithick] (0.87100,2.88990) -- (1.01900,2.88990);
\draw[clay,line width=.65pt,fill=clay] (0.94500,2.59072) -- (0.87500,2.46472) -- (1.01500,2.46472) -- cycle;
\draw[navy,semithick] (1.65500,0.83005) -- (1.65500,1.34226);
\draw[navy,semithick] (1.58100,0.83005) -- (1.72900,0.83005);
\draw[navy,semithick] (1.58100,1.34226) -- (1.72900,1.34226);
\draw[navy,line width=.65pt,fill=navy] (1.65500,1.08615) circle[radius=1.75pt];
\draw[pine,semithick] (1.92000,1.39086) -- (1.92000,1.58629);
\draw[pine,semithick] (1.84600,1.39086) -- (1.99400,1.39086);
\draw[pine,semithick] (1.84600,1.58629) -- (1.99400,1.58629);
\draw[pine,line width=.65pt,fill=pine] (1.86600,1.43457) rectangle (1.97400,1.54257);
\draw[clay,semithick] (2.18500,1.69966) -- (2.18500,1.90868);
\draw[clay,semithick] (2.11100,1.69966) -- (2.25900,1.69966);
\draw[clay,semithick] (2.11100,1.90868) -- (2.25900,1.90868);
\draw[clay,line width=.65pt,fill=clay] (2.18500,1.87817) -- (2.11500,1.75217) -- (2.25500,1.75217) -- cycle;
\draw[navy,semithick] (2.89500,1.49674) -- (2.89500,1.58506);
\draw[navy,semithick] (2.82100,1.49674) -- (2.96900,1.49674);
\draw[navy,semithick] (2.82100,1.58506) -- (2.96900,1.58506);
\draw[navy,line width=.65pt,fill=navy] (2.89500,1.54090) circle[radius=1.75pt];
\draw[pine,semithick] (3.16000,1.54084) -- (3.16000,1.58948);
\draw[pine,semithick] (3.08600,1.54084) -- (3.23400,1.54084);
\draw[pine,semithick] (3.08600,1.58948) -- (3.23400,1.58948);
\draw[pine,line width=.65pt,fill=pine] (3.10600,1.51116) rectangle (3.21400,1.61916);
\draw[clay,semithick] (3.42500,1.75678) -- (3.42500,1.80227);
\draw[clay,semithick] (3.35100,1.75678) -- (3.49900,1.75678);
\draw[clay,semithick] (3.35100,1.80227) -- (3.49900,1.80227);
\draw[clay,line width=.65pt,fill=clay] (3.42500,1.85353) -- (3.35500,1.72753) -- (3.49500,1.72753) -- cycle;
\end{scope}
\end{tikzpicture}
}
\caption{(a) Exact variance curves from Proposition \ref{prop_location_budget}, simulated estimates (symbols) and limits $1/n$ (dashed). (b) Target-to-model (filled) and model-to-target (open) KL for $N^{-1-s}\sin(Ny)$. The two curves for each $s$ nearly coincide. Both axes in (a) and (b) are logarithmic. (c) Integrated flow matching minus each comparator in terminal squared Wasserstein error, with one paired standard error over 30 datasets. Negative values favor the integrated fit. FM8 uses eight draws per observation.}
\label{fig_targeted_experiments}
\end{figure}
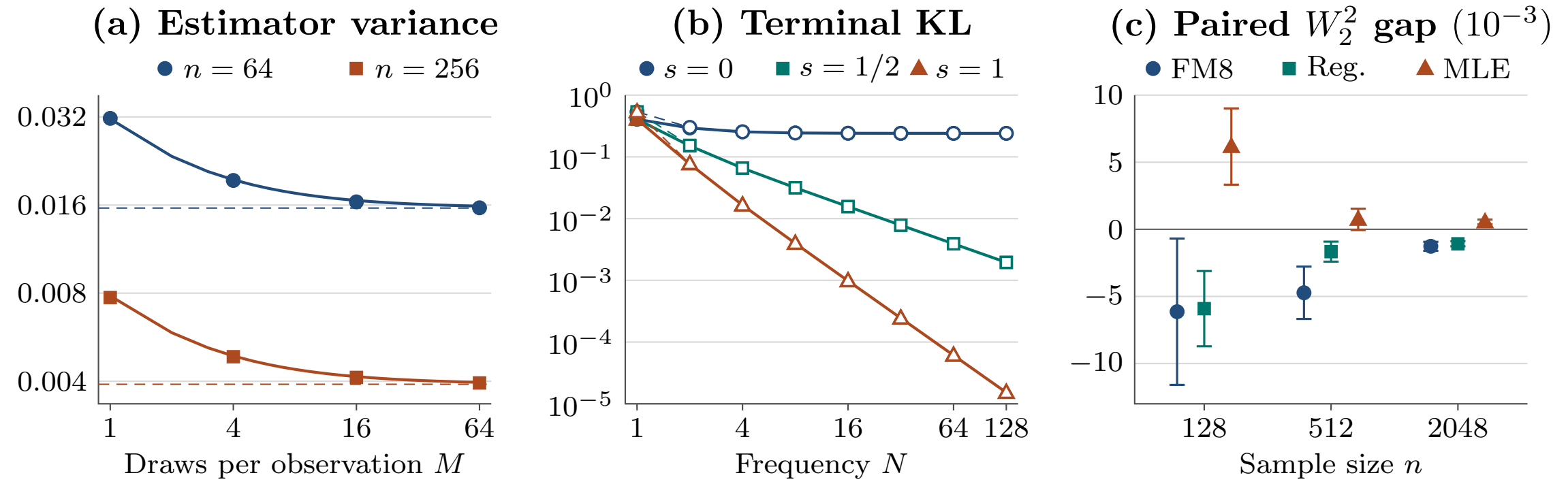

\subsection{Auxiliary replication and statistical variability}
\label{sub_experiment_replication}
Let $Y_1=\theta_0+\varepsilon$ with $\theta_0=0.7$ and independent $Y_0,\varepsilon\sim N(0,1)$. We omit covariates. For trigonometric interpolation, $w=1$ and $f_\theta(y,t)=\dot b(t)\theta$, the unconstrained minimizer of the fixed simulated objective is
\[
 \widehat\theta_{n,M}
 =\frac{\sum_{i,j}\dot b(T_{ij})
        \{\dot a(T_{ij})Z_{ij}+\dot b(T_{ij})\mathsf Y_i\}}
        {\sum_{i,j}\dot b(T_{ij})^2}.
\]
Take independent uniform times and standard Gaussian references, independent of the data. Write $N=nM$, $C_{ij}=\cos^2(\pi T_{ij}/2)$, $D=\sum_{ij} C_{ij}$ and $A_N=\mathbb E[N/(2D)]$.

\begin{proposition}[Replication after optimization in the Gaussian location model]
\label{prop_location_budget}
For $N>2$, $\mathbb E[\widehat\theta_{n,M}\mid S_n]=\overline Y_n$ and
\begin{equation}
\label{eq_location_variance}
 V_{n,M}:=\operatorname{Var}(\widehat\theta_{n,M})
 =\frac1n\left(1+\frac{n-1}{N-1}\right)A_N,\qquad
 V_{n,M}-\frac1n
 =\mathbb E\operatorname{Var}(\widehat\theta_{n,M}\mid S_n)
 \asymp\frac1{nM}.
\end{equation}
The comparison constants are absolute. For fixed $n$, $V_{n,M}$ decreases strictly with $M$ in this range. The expected squared Wasserstein error is $V_{n,M}$, either expected KL loss is $V_{n,M}/2$, and the expected velocity risk is $\pi^2 V_{n,M}/8$.
\end{proposition}

Appendix \ref{app_location_budget} gives the proof. The sample mean contributes $1/n$ to the variance. To estimate the remaining contribution, we generated 400 independent datasets at each $n\in\{64,256\}$ and drew 12 independent sets of auxiliaries per dataset at each $M\in\{1,4,16,64\}$. We averaged the within-dataset sample variances and added the empirical variance of $\overline Y_n$ to estimate $V_{n,M}$ in Figure \ref{fig_targeted_experiments}(a).

At $n=64$, increasing $M$ from 1 to 64 reduced the estimated auxiliary variance from $0.01623$ (standard error $0.00037$) to $0.000240$ ($0.0000053$). Formula (\ref{eq_location_variance}) predicts $0.01588$ and $0.000242$, respectively. The largest standardized difference among the eight comparisons occurred at $n=256,M=64$, where the estimate $0.00006441$ exceeded the prediction $0.00006092$ by $2.41$ standard errors.

\paragraph*{Why separate times matter}
With $M=1$ and one uniform time $T$ shared by all observations, the unconstrained estimate becomes $\overline Y_n-\tan(\pi T/2)\overline Z_n$. Restrict $\theta$ to $[\theta_0-1,\theta_0+1]$, so the fitted value clips this estimate to the interval. On the independent events
\[
 |\overline Y_n-\theta_0|\leq1/2,\quad
 \sqrt n|\overline Z_n|\geq1,\quad
 1-T<c/\sqrt n,
\]
a sufficiently small absolute $c>0$ forces clipping to an endpoint. Their joint probability is of order $n^{-1/2}$. Expected velocity risk is therefore at least a constant times $n^{-1/2}$. The $O(\log^2(n)/n)$ bound for this bounded scalar class with independent times and sub-Gaussian labels in Proposition \ref{prop_fm_importance_oracle} would fail under marginal uniformity alone.

\subsection{Oscillatory velocities and the sharp KL exponent}
\label{sub_experiment_kl_oscillations}
We evaluate $g_{N,s}(y)=N^{-1-s}\sin(Ny)$ for $s=0,1/2,1$ at powers of two from $1$ to $128$, using stationary standard Gaussian population marginals and $w=1$. These are prescribed perturbations. The exact monotone flow and its Jacobian give both KL directions in Figure \ref{fig_targeted_experiments}(b).

For $s=0$ (Example \ref{ex_kl_oscillations}), at $N=64$ the velocity risk is $1.2207\times10^{-4}$ and the squared Wasserstein error is $1.1044\times10^{-4}$. Both KL losses equal $0.240284$ to six decimal places, close to the positive limit $2\log\cosh(1/2)=0.240229\ldots$.

For $s>0$, Theorem \ref{thm_kl_sharp} predicts that $N^{2s}$ times either KL loss tends to $1/4$. At $N=128$ the two scaled losses agree to six decimal places, giving $0.249934$ for $s=1/2$ and $0.250015$ for $s=1$. The squared velocity risks decay as $N^{-3}$ and $N^{-4}$, respectively. Appendix \ref{app_experiment_details} gives the quadrature checks and a separate translation example.

\subsection{Same-class comparisons for stable mixture generation}
\label{sub_experiment_mixture}
Use (\ref{shape_model}) with $r=1$, $X\sim\operatorname{Unif}(0,1)$ and $p(x)=0.5+0.3\sin(2\pi x)$. The fitted weight $u$ is a linear spline on nine equally spaced knots with knot values in $[0.1,0.9]$. This scalar ReLU class supplies the same candidate conditional laws and stable fields for all methods. For each $n\in\{128,512,2048\}$ we use 30 independent datasets. On each dataset we fit the simulated flow-matching objective with trigonometric interpolation, $w=1$ and $M=8$, box-constrained least squares of $(\mathsf Y_i+1)/2$ on the spline basis, and maximum likelihood for the known Gaussian components. The latter two objectives are convex in the knot coefficients.

Flow matching uses two prescribed L-BFGS-B starts: a clipped unconstrained least-squares spline and the constant $0.5$. All 90 selected runs converged, with maximum projected-gradient residual $1.45\times10^{-7}$ and maximum two-start objective gap $3.72\times10^{-13}$. These local diagnostics do not certify the global optimization tolerance $\varepsilon_{\mathrm{opt}}$ required by the statistical theorems; the experiments compare achieved fits. For convex mixture likelihood, the supporting-hyperplane gap described in Supplement \ref{app_experiment_details} is at most $1.60\times10^{-8}$ for the average empirical negative log likelihood. This is a numerical convexity check, not an interval-certified bound.

\begin{table}[!htbp]
\centering\small
\caption{Population risks for the same nine-knot mixture class, in units of $10^{-3}$. Each entry is a mean (standard error) over 30 datasets. FM uses $M=8$. The last two columns give KL from the true law to the fitted law and in the reverse direction, averaged over covariates.}
\label{tab_targeted_mixture}
\setlength{\tabcolsep}{3pt}
\begin{tabular}{@{}rlrrrrr@{}}
\toprule
$n$ & Method & Weight MSE & Velocity & Squared $W_2$ & Forward KL & Reverse KL\\
\midrule
128 & FM & 25.93 (1.84) & 101.48 (6.89) & 116.99 (7.96) & 32.62 (2.15) & 31.88 (2.19)\\
 & Regression & 25.94 (2.22) & 101.48 (8.39) & 116.76 (9.50) & 32.60 (2.63) & 31.87 (2.67)\\
 & MLE & 23.12 (2.00) & 91.08 (7.70) & 104.68 (8.77) & 29.42 (2.46) & 28.52 (2.42)\\
\addlinespace[3pt]
512 & FM & 9.00 (0.64) & 35.00 (2.42) & 41.16 (2.84) & 11.18 (0.76) & 11.11 (0.77)\\
 & Regression & 8.31 (0.60) & 32.38 (2.29) & 38.09 (2.69) & 10.36 (0.73) & 10.31 (0.73)\\
 & MLE & 7.77 (0.47) & 30.38 (1.83) & 35.69 (2.13) & 9.74 (0.59) & 9.65 (0.58)\\
\addlinespace[3pt]
2048 & FM & 2.13 (0.15) & 8.48 (0.62) & 10.00 (0.72) & 2.76 (0.21) & 2.72 (0.20)\\
 & Regression & 2.09 (0.15) & 8.32 (0.62) & 9.81 (0.72) & 2.71 (0.21) & 2.67 (0.20)\\
 & MLE & 1.74 (0.16) & 6.93 (0.67) & 8.18 (0.78) & 2.25 (0.22) & 2.23 (0.21)\\
\bottomrule
\end{tabular}
\end{table}

Table \ref{tab_targeted_mixture} uses deterministic population quadrature. We compare methods within datasets. The flow-matching minus regression differences in terminal squared Wasserstein error are $0.00023$ (paired standard error $0.00642$), $0.00306$ ($0.00214$), and $0.00018$ ($0.00038$), respectively. The corresponding flow-matching minus mixture-MLE differences are $0.01230$ ($0.00541$), $0.00547$ ($0.00194$), and $0.00182$ ($0.00040$). At this budget ($M=8$), flow matching has slightly higher mean squared Wasserstein error than regression at each sample size. Mixture maximum likelihood has the lowest mean error in all three comparisons. Section \ref{sub_budget} examines how this ordering changes with the budget.

All three methods improve with $n$ across the reported losses. At $n=2048$ target-to-model KL is $0.002758$ for flow matching, $0.002706$ for regression and $0.002250$ for MLE. The population $L^2(P_X)$ projection into the same spline class has weight MSE $2.68\times10^{-5}$, well below the mean estimation errors. Appendix \ref{app_experiment_details} gives its other risks.

Every fitted field retains the deterministic response-Lipschitz bound $\pi/4$ and stability-factor bound $e$. Generation evaluates the algebraically cancelled field (\ref{shape_field}), avoiding subtraction of its singular conditional-mean terms. Doubling every quadrature order and solver step count for the prespecified first fit at each $n$ and each method changed velocity or terminal squared Wasserstein error by at most $1.64\times10^{-8}$ and KL by at most $4.28\times10^{-9}$. Supplement \ref{app_experiment_details} records quadrature, optimization, endpoint-cancellation, and solver checks. These are numerical convergence diagnostics, not rigorous quadrature error bounds.

\subsection{Effect of the simulation budget on the fitted generator}
\label{sub_budget}
We revisit all 90 datasets from Section \ref{sub_experiment_mixture}. On each dataset we fit the same spline class using nested sets of $M=1,4,8,16,64$ draws per observation. We also minimize a deterministic quadrature approximation to the integrated empirical objective (\ref{fm_empirical_loss}). This reference keeps the same observed responses and averages over the auxiliary time and Gaussian reference only. Table \ref{tab_budget} reports population risks for $n=512$. Table \ref{tab_budget_other} in Appendix \ref{app_experiment_details} gives the results for $n=128$ and $2048$.

\begin{table}[!htbp]
\centering\small
\caption{Auxiliary simulation and fitted mixture risk at $n=512$. The four risk columns are in units of $10^{-3}$. Parentheses give standard errors across 30 datasets. Each $\Delta$ is the simulated fit's risk minus the integrated fit's risk on the same data. Time is median optimization time in milliseconds for two starts.}
\label{tab_budget}
\setlength{\tabcolsep}{4pt}
\begin{tabular}{@{}lrrrrr@{}}
\toprule
$M$ & Weight MSE & Squared $W_2$ & $\Delta$ MSE & $\Delta W_2^2$ & Time\\
\midrule
$1$ & 15.81 (1.79) & 71.75 (7.72) & 7.86 (1.63) & 35.32 (7.10) & 2.0\\
$4$ & 11.55 (0.91) & 52.63 (4.00) & 3.61 (0.66) & 16.19 (2.95) & 2.6\\
$8$ & 9.00 (0.64) & 41.16 (2.84) & 1.06 (0.43) & 4.73 (1.95) & 3.2\\
$16$ & 8.38 (0.55) & 38.39 (2.46) & 0.44 (0.32) & 1.96 (1.46) & 4.8\\
$64$ & 8.02 (0.54) & 36.74 (2.44) & 0.08 (0.15) & 0.31 (0.69) & 12.0\\
Integrated & 7.94 (0.54) & 36.43 (2.41) & --- & --- & 391.7\\
\bottomrule
\end{tabular}
\end{table}

At $n=512$ and $M=1$, the mean squared Wasserstein error was $0.07175$, almost twice the integrated fit's $0.03643$. The mean paired gap fell from $0.03532$ at $M=1$ to $0.00473$ at $M=8$ and $0.00031$ at $M=64$. The latter gap is smaller than its paired standard error of $0.00069$. At $M=64$ median optimization took $12.0$ ms, compared with $391.7$ ms for quadrature in this implementation.

At the other sample sizes the $M=64$ gaps were also small relative to their uncertainty. The mean gap was $-0.00234$ (standard error $0.00231$) at $n=128$ and $0.00004$ ($0.00017$) at $n=2048$. The integrated fit averages out the auxiliary draws but need not minimize population risk on a given dataset. The strict monotonicity in Proposition \ref{prop_location_budget} is specific to the location model. The general variance decomposition (\ref{replication_variance}) concerns a fixed candidate.

The comparison with regression depended on the simulation budget. At $n=2048$ the mean squared Wasserstein errors were $0.01000$ for flow matching with eight draws, $0.00981$ for regression, $0.00873$ for the integrated reference and $0.00818$ for maximum likelihood. At $n=128,512,2048$, respectively, the integrated fit improved on regression by $5.91$ ($2.80$), $1.66$ ($0.74$) and $1.08$ ($0.19$) in units of $10^{-3}$, with paired standard errors in parentheses. Its mean error exceeded that of maximum likelihood at each sample size. Figure \ref{fig_targeted_experiments}(c) reports these exploratory comparisons for the nine-knot model with the integrated fit as the first term of each difference.

\section{Discussion}
\label{sec_discussion}

A small weighted regression error can miss a displacement when the reciprocal weight is not integrable. Even when displacements vanish uniformly and the velocity Jacobians are bounded, terminal densities can retain oscillations of fixed amplitude. The H\"older continuity of the response divergence controls this second source of error. The sharp power $s/(1+s)$ varies from arbitrarily close to zero to one half. The known-component mixture has stronger Fisher control and preserves the full velocity-risk rate for both KL directions.

The grid and spline constructions separate the number of trainable parameters from the cost of evaluation. Both costs matter in practice. The response grids grow rapidly with dimension, and the spline normalization can couple distant coefficients. More economical architectures with the same guarantees would be useful. The optimal general statistical rate also remains open, since the endpoint laws restrict which joint velocities can occur.

In the Gaussian location model the estimation error due to simulation is of order $1/(nM)$. The mixture comparisons show how the choice of $M$ can affect comparisons with other methods. An analysis of optimized estimators beyond the location model, including fresh-minibatch training, would help explain this dependence.

\clearpage
\section*{\Large Supplementary Material}

\bigskip
The supplementary material contains proofs and computational details. Supplements \ref{app_csi_properties}--\ref{app_section5} support interpolation, joint estimation, and intrinsic complexity in Sections \ref{sec_framework} to \ref{sec_fm_intrinsic}.
Supplement \ref{app_stable_generation} proves the stability results in Section \ref{sec_stable_generation}. Supplement \ref{app_section6} proves the structured-model results in Section \ref{sec_lower_bounds}. Supplement \ref{app_experiment_details} gives computational details for Section \ref{sec_experiments}.

\begin{table}[!htbp]
\centering\small
\caption{Principal notation. Population expectations in fitted-field risks condition on $\mathcal G_n$; outer $\mathbb E$ includes all fitting randomness.}
\label{tab_notation}
\begin{tabular}{@{}p{.31\linewidth}p{.64\linewidth}@{}}
\toprule
Symbol & Meaning\\\midrule
$S_n=\{(X_i,\mathsf Y_i)\}_{i=1}^n$ & Observed covariate--response pairs; $\mathsf Y_{i,j}$ is response coordinate $j$.\\[3pt]
$Y_0,Y_1;\ Y_t,V_t$ & Independent reference and target endpoints; interpolated state and velocity label.\\[3pt]
$\boldsymbol v^*,\ m_1$ & Conditional velocity field and clean-response conditional mean given $(X,Y_t,t)$.\\[3pt]
$\widehat{\boldsymbol v}_n,\ \widetilde{\boldsymbol v}_{n,M}$ & Integrated-objective and fixed simulated-objective estimators; $M$ draws per observation.\\[3pt]
$\boldsymbol f_n,\ \mathcal G_n$ & Generic fitted field; observations and all fitting randomness.\\[3pt]
$Q_w,\ \mathcal E_w,\ \mathcal W_n(t)$ & Weighted state measure, squared velocity risk, and covariate-averaged squared Wasserstein risk.\\[3pt]
$\mathcal K_n,\ \mathcal D_n,\ \mathcal J_{n,1/w}$ & Target-to-model KL, sum of both KL directions and reciprocal-weighted Fisher divergence, averaged over covariates.\\[3pt]
$\alpha,\kappa;\ K_{n,w}$ & Conditional-mean conversion coefficients; flow-stability factor.\\[3pt]
$D,\ D_{\mathcal M}$ & Joint-input dimensions $k+d+1$ and $m+d+1$.\\[3pt]
$s_n,\ \varepsilon_{\mathrm{opt}}$ & Network sparsity and objective optimization tolerance.\\
\bottomrule
\end{tabular}
\end{table}

\appendix
\section{Supplement to Section \ref{sec_framework}}
\label{app_csi_properties}
\label{app_section3}

\subsection{Gaussian identities and the conditional-mean parameterization}
\label{app_gaussian_identities}

\begin{proof}[Proof of Lemma \ref{lem_gaussian_reference_identities}]
The vector $a(t)Y_0$ is $N(0,a(t)^2I_d)$ and independent of $(X,Y_1)$, which gives the convolution identity. Differentiation of the Gaussian kernel under the integral gives a smooth density; positivity follows from positivity of the kernel. If $a(t)\ne0$, the identity $Y_0=\{Y_t-b(t)Y_1\}/a(t)$ yields
\[
 \mathbb E[Y_0\mid X=x,Y_t=y]
 =\{y-b(t)m_1(x,y,t)\}/a(t).
\]
Substitution into (\ref{drif_equa}) proves (\ref{gaussian_reference_drift}).
\end{proof}

\begin{lemma}[Conditional score and covariance identities]
\label{lem_conditional_gaussian_score}
Retain Assumption \ref{assumption0b} and suppose $\mathbb E\|Y_1\|^2<\infty$. For $a(t)\ne0$, define the response score and posterior covariance by
\[
 \boldsymbol s_x(y,t)=\nabla_y\log\rho_x^*(y,t),\qquad
 \Sigma_x(y,t)=\operatorname{Cov}(Y_1\mid X=x,Y_t=y).
\]
For $P_X$-almost every $x$, their natural Gaussian-kernel versions satisfy
\begin{align}
 \boldsymbol s_x(y,t)
 &=\frac{b(t)m_1(x,y,t)-y}{a(t)^2},\label{conditional_tweedie_identity}\\
 \nabla_y m_1(x,y,t)&=\frac{b(t)}{a(t)^2}\Sigma_x(y,t),\nonumber\\
 \nabla_y\boldsymbol v^*(x,y,t)
 &=\frac{\dot a(t)}{a(t)}I_d+
 \frac{b(t)}{a(t)^2}
 \left\{\dot b(t)-\frac{\dot a(t)}{a(t)}b(t)\right\}\Sigma_x(y,t).
 \label{conditional_drift_covariance}
\end{align}
The velocity identity holds for almost every such time. If also $b(t)\ne0$, it has the score representation
\begin{equation}
\label{conditional_score_drift}
 \boldsymbol v^*(x,y,t)
 =\frac{\dot b(t)}{b(t)}y+
 \left\{a(t)^2\frac{\dot b(t)}{b(t)}-a(t)\dot a(t)\right\}
       \boldsymbol s_x(y,t).
\end{equation}
These are the covariate-conditional versions of \citet[Remark 3.5 and Lemma 4.1]{gao2024gaussian}; derivatives here are with respect to the response $y$, not the covariate $x$.
\end{lemma}
\begin{proof}[Proof of Lemma \ref{lem_conditional_gaussian_score}]
Fix a conditional target law $\nu_x=\mathcal L(Y_1\mid X=x)$ with finite second moment. Its posterior given $Y_t=y$ is proportional to
\[
 \exp\{-\|y-b(t)z\|^2/(2a(t)^2)\}\,\nu_x(\mathrm{d}z).
\]
Differentiating the Gaussian convolution gives (\ref{conditional_tweedie_identity}); differentiating the normalized posterior mean gives the covariance formula for $\nabla_y m_1$. These differentiations follow from Gaussian damping when $b(t)\ne0$; when $b(t)=0$, the posterior equals $\nu_x$ and the same identities follow directly. Differentiating (\ref{gaussian_reference_drift}) proves (\ref{conditional_drift_covariance}), and eliminating $m_1$ using (\ref{conditional_tweedie_identity}) proves (\ref{conditional_score_drift}).
\end{proof}

\begin{proof}[Proof of Proposition \ref{prop_conditional_mean_equivalence}]
The identity $Y_0=(Y_t-bY_1)/a$ gives $V_t=\alpha Y_t+\kappa Y_1$, hence (\ref{denoising_sample_identity}) and its integrated version. If this loss is finite, then
\[
 \int_0^1w(t)\mathbb E\|\boldsymbol f_m(X,Y_t,t)\|^2\,\mathrm{d}t
 \leq 2\int_0^1w(t)\mathbb E\|V_t\|^2\,\mathrm{d}t
       +2\mathcal L_{\mathrm{FM},w}(\boldsymbol f_m)<\infty.
\]
Thus $\boldsymbol f_m\in L^2(Q_w;\mathbb R^d)$, as required by Lemma \ref{lemma_loss}. That lemma, together with $\boldsymbol f_m-\boldsymbol v^*=\kappa(m-m_1)$, gives (\ref{denoising_excess_risk}). Conditioning on $\mathcal G_n$ and using an independent population draw proves the fitted-field statement.
\end{proof}

\subsection{Transport equation and regression characterization}
\begin{proof}[Proof of Theorem \ref{pro_b}]
Disintegrate the law of the almost surely absolutely continuous interpolation in $C([0,1];\mathbb R^d)$ given $X$, and let $\mu_{t,x}$ be its evaluation marginals. Outside one $P_X$-null set, dominated convergence gives narrow continuity; endpoint evaluation and independence give the stated endpoint laws.

Assumption \ref{assumption0b} implies $\mathbb E\int_0^1\|V_t\|\,\mathrm{d}t<\infty$. Conditional Jensen for the random-time velocity gives
\[
 \mathbb E\int_0^1\|\boldsymbol v^*(X,Y_t,t)\|\,\mathrm{d}t
 \leq \mathbb E\int_0^1\|V_t\|\,\mathrm{d}t<\infty.
\]
Hence the conditional flux is finite almost surely. The pathwise chain rule gives
$\varphi(Y_t)-\varphi(Y_s)=\int_s^t\nabla\varphi(Y_u)^\top V_u\,\mathrm{d}u$.
Conditioning on $X$, conditional Fubini and the definition of $\boldsymbol v^*$ replace $V_u$ by $\boldsymbol v^*(X,Y_u,u)$.

Choose a common exceptional set using rational $s,t$ and countable $C^1$-dense test families supported on an increasing sequence of balls. Narrow continuity and absolute continuity of the flux integral extend the identity to all endpoints; $C^1$ approximation and finite conditional flux extend it to all $\varphi\in C_c^1$. Absolute continuity gives the derivative formula, and time testing gives the distributional continuity equation when densities exist.
\end{proof}

\begin{proof}[Proof of Lemma \ref{lemma_loss}]
Conditional Jensen's inequality and the weighted moment condition imply $\boldsymbol v^*\in L^2(Q_w;\mathbb R^d)$. Expanding the squared loss around $\boldsymbol v^*(X,Y_t,t)=\mathbb E[V_t\mid X,Y_t]$ and conditioning the cross term on $(X,Y_t)$ gives
\[
 \mathcal L_{\mathrm{FM},w}(\boldsymbol f)-\mathcal L_{\mathrm{FM},w}(\boldsymbol v^*)
 =\int_0^1w(t)\mathbb E\|\boldsymbol f(X,Y_t,t)-\boldsymbol v^*(X,Y_t,t)\|^2\,\mathrm{d}t.
\]
The weighted moment condition and Cauchy--Schwarz ensure integrability. The identity proves minimization and uniqueness up to $Q_w$-null sets, including the case $w\equiv1$ under its moment condition.
\end{proof}

\subsection{ODE identification}
\label{app_ode_identification}
\begin{proof}[Proof of Proposition \ref{prop_ode_identification}]
Fix an admissible $x$ and write $v_x(y,t)=\boldsymbol v^*(x,y,t)$, redefining exceptional times if needed. Its spatial Lipschitz bound $L_x$ and growth bound $\|v_x(y,t)\|\leq q_x(t)+L_x(t)\|y\|$ are integrable. Picard iteration on intervals with small $\int L_x$ and Gronwall's inequality give a unique global absolutely continuous flow $\Phi_{t,s}$ with
\[
 \sup_{0\leq t\leq1}\|\Phi_{t,0}(z)\|
 \leq\left(\|z\|+\int_0^1q_x(u)\,\mathrm{d}u\right)
       \exp\left(\int_0^1L_x(u)\,\mathrm{d}u\right).
\]
Choosing interval endpoints from the integrated measurable bounds makes Picard iteration jointly measurable in $(x,z,t)$. Extend the flow measurably to exceptional covariates. The displayed bound and the reference first moment justify its weak equation.

To identify the marginals, spatially mollify $v_x$ at scale $\epsilon$. The resulting field $v_{x,\epsilon}$ retains Lipschitz bound $L_x(t)$ and satisfies
\[
 \sup_y\|v_{x,\epsilon}(y,t)-v_x(y,t)\|\leq C\epsilon L_x(t).
\]
Fix $t$ and $\varphi\in C_c^\infty$, let $\Phi^\epsilon$ be the smoothed flow, and set
$\psi_\epsilon(u,y)=\varphi(\Phi^\epsilon_{t,u}(y))$ for $0\leq u\leq t$.
Forward and backward growth bounds give a common compact spatial support for $u\in[0,t]$ and $0<\epsilon\leq1$. Moreover,
\[
 \partial_u\psi_\epsilon+v_{x,\epsilon}^\top\nabla\psi_\epsilon=0,
 \qquad
 \|\nabla\psi_\epsilon(u,\cdot)\|_\infty
 \leq\|\nabla\varphi\|_\infty e^{\int_0^1L_x}.
\]
For fixed $\epsilon$, choose a compact ball $K$ whose interior contains these supports. Spatial mollification gives $\psi_\epsilon\in C([0,t];C^1(K))\cap W^{1,1}([0,t];C(K))$, with
\[
 \|\partial_u\psi_\epsilon(u,\cdot)\|_{C(K)}
 \leq C_{\varphi,L_x}\{q_x(u)+(R_K+C\epsilon)L_x(u)\},
 \qquad R_K:=\sup_{y\in K}\|y\|,
\]
an integrable bound. Piecewise linear time interpolation and smoothing give finite sums $\psi_j$ of smooth time functions and compactly supported $C^1$ spatial functions satisfying
\[
 \begin{aligned}
 \sup_{0\leq u\leq t}\|\psi_j(u,\cdot)-\psi_\epsilon(u,\cdot)\|_{C^1(K)}&\to0,\\
 \int_0^t\|\partial_u\psi_j-\partial_u\psi_\epsilon\|_{C(K)}\,\mathrm{d}u&\to0.
 \end{aligned}
\]
Theorem \ref{pro_b} and the product rule give the time-dependent weak identity for $\psi_j$. Finite conditional flux and the displayed convergence pass it to $\psi_\epsilon$, yielding
\[
 \int\varphi\,\mathrm{d}\mu_{t,x}
 -\int\varphi(\Phi^\epsilon_{t,0}(y))\,\mu_{0,x}(\mathrm{d}y)
 =\int_0^t\!\int(v_x-v_{x,\epsilon})^\top\nabla\psi_\epsilon
                         \,\mathrm{d}\mu_{u,x}\,\mathrm{d}u.
\]
The right side is bounded by $C\epsilon\|\nabla\varphi\|_\infty e^{\int L_x}\int L_x$. Gronwall gives uniform convergence $\Phi^\epsilon_{t,0}\to\Phi_{t,0}$. Letting $\epsilon\downarrow0$ and using that $C_c^\infty$ determines probability measures yields $\mu_{t,x}=(\Phi_{t,0})_\#P_{Y_0}$ for every $t\in[0,1]$.
\end{proof}

\subsection{Examples and sufficient identification bounds}
\label{app_identification_examples}
Two useful checks follow directly from Proposition \ref{prop_ode_identification}. First, with $c_0=a,c_1=b$ and $m_j(x,y,t)=\mathbb E[Y_j\mid X=x,Y_t=y]$, jointly measurable extensions satisfying response-Lipschitz bounds $K_{j,x}$ and origin bounds $H_{j,x}$ give
\[
 L_x=\sum_{j=0}^1|\dot c_j|K_{j,x},\qquad
 q_x=\sum_{j=0}^1|\dot c_j|H_{j,x}.
\]
Under the standing time and moment conditions, integrability of these bounds suffices by linearity of conditional expectation and the triangle inequality. This separate bounding can lose cancellation. Alternatively, with finite target second moment and $a\ne0$ almost everywhere, the Gaussian-kernel versions in Lemma \ref{lem_conditional_gaussian_score} give
\[
 L_x(t)=\sup_y\left\|\alpha(t)I_d+
          \frac{b(t)\kappa(t)}{a(t)^2}\Sigma_x(y,t)\right\|_{\mathrm{op}},
 \qquad q_x(t)=\|\kappa(t)m_1(x,0,t)\|,
\]
where $\alpha=\dot a/a$ and $\kappa=\dot b-\alpha b$. Integrability again suffices. Smoothness in $y$ allows the supremum to be taken over rational points, ensuring measurability. This criterion retains Jacobian cancellation.

\begin{example}[Gaussian target and schedule conditions]
\label{ex_gaussian_ode_schedules}
In addition to the standing Gaussian reference, suppose $Y_1\mid X=x\sim N(m(x),\Sigma)$, where $\Sigma$ is fixed and positive definite, $m$ is measurable, and $\mathbb E\|m(X)\|<\infty$. Retain the independence and endpoint conditions of the additive interpolation. Suppose $a,b$ are absolutely continuous and
\[
 c_{\mathrm{nd}}:=\inf_{t\in[0,1]}\{a(t)^2+b(t)^2\}>0.
\]
Define
\[
 S(t)=a(t)^2I_d+b(t)^2\Sigma, \quad
 C(t)=a(t)\dot a(t)I_d
                  +b(t)\dot b(t)\Sigma,\quad  A(t)=C(t)S(t)^{-1}.
\]
Conditional Gaussian regression gives, for almost every $t$,
\[
 \boldsymbol v^*(x,y,t)
 =A(t)y+\{\dot b(t)I_d-b(t)A(t)\}m(x).
\]
Consequently, with $\|\cdot\|_{\mathrm{op}}$ denoting the Euclidean operator norm, valid bounds in Proposition \ref{prop_ode_identification} are
\[
 L_x(t)=\|A(t)\|_{\mathrm{op}},\qquad
 q_x(t)=\{|\dot b(t)|+|b(t)|\|A(t)\|_{\mathrm{op}}\}\|m(x)\|.
\]
Indeed, $S(t)\succeq c_{\mathrm{nd}}\min\{1,\lambda_{\min}(\Sigma)\}I_d$, and bounded schedules with integrable derivatives give integrable $A,L_x,q_x$. Proposition \ref{prop_ode_identification} therefore applies without continuity of $m$ in $x$.

Linear schedules satisfy $a^2+b^2\geq1/2$; trigonometric schedules satisfy $a^2+b^2=1$. Both meet this criterion. Weighted second moments and fitted-flow stability must be checked separately.
\end{example}

\subsection{Existence and measurability of empirical minimizers}
\label{app_empirical_minimizers}
Under the sufficient compact-parameter conditions of Section \ref{sec_framework}, let $B$ be the uniform coordinatewise output bound. The pointwise loss has the common envelope
\[
 2w(t)\|\widetilde V_{i,t}\|^2+2dB^2w(t).
\]
By (\ref{fm_moment_condition}) and integrability of $w$, its conditional time-and-auxiliary integral is finite simultaneously for all observations almost surely. Dominated convergence gives parameter continuity of the integrated objective; measurable integration gives sample measurability. Compactness and the measurable minimum theorem yield a measurable minimizer, extended by a fixed parameter on exceptional samples. The same argument applies to a fixed simulated objective by finite-sum continuity when sampled velocities are finite.

\subsection{Minibatch training}
\label{app_fm_training_algorithm}

For the fresh draws in Algorithm \ref{alg_conditional_fm}, evaluate (\ref{fm_sample_pair}) at $(\mathsf{Y}_{I_j},Z_j,t_j)$ to obtain $(\widetilde Y_j,\widetilde V_j)$. The minibatch loss is
\begin{equation}
\label{fm_minibatch_loss}
 \ell_{B_{\mathrm{mb}}}(\boldsymbol{\theta})=\frac{1}{B_{\mathrm{mb}}}\sum_{j=1}^{B_{\mathrm{mb}}}
 w(t_j)\|\widetilde V_j-
 \boldsymbol{v}_{\boldsymbol{\theta}}(X_{I_j},\widetilde Y_j,t_j)\|^2.
\end{equation}
Let $\mathcal H_r$ contain $S_n$, the initialization, and all randomness before iteration $r$. Conditional independence of the fresh batch gives
\[
 \mathbb E[\ell_{B_{\mathrm{mb}}}(\boldsymbol\theta_{r-1})\mid\mathcal H_r]
 =\widehat{\mathcal L}_{n,w}(\boldsymbol\theta_{r-1}).
\]
The gradient identity requires interchange of differentiation and expectation. Responses stay paired with covariates, and auxiliary draws do not increase $n$. Nonuniform time sampling with density $p>0$ requires weight $w/p$ and additional integrability for finite variance.

\begin{algorithm}[htbp]
\caption{Flow matching for the conditional velocity}
\label{alg_conditional_fm}
\begin{algorithmic}[1]
\Require Sample $S_n$, Gaussian reference $N(0,I_d)$, schedules $a,b$, weight $w$, network $\boldsymbol v_{\boldsymbol\theta}$, batch size $B_{\mathrm{mb}}$, and iteration count $K$.
\State Initialize $\boldsymbol\theta_0$.
\For{$r=1,\ldots,K$}
 \State Draw fresh $I_1,\ldots,I_{B_{\mathrm{mb}}}$ uniformly with replacement from $\{1,\ldots,n\}$, independently of the preceding training history given $S_n$.
 \State Independently draw $Z_j\sim N(0,I_d)$ and $t_j\sim\operatorname{Unif}(0,1)$ for each $j$.
 \State Form $(\widetilde Y_j,\widetilde V_j)$ using (\ref{fm_sample_pair}) at $(\mathsf{Y}_{I_j},Z_j,t_j)$.
 \State Obtain $\boldsymbol\theta_r$ from $\boldsymbol\theta_{r-1}$ using the gradient of (\ref{fm_minibatch_loss}) for this fresh batch.
\EndFor
\Ensure Algorithm output $\boldsymbol v_n^{\mathrm{alg}}=\boldsymbol v_{\boldsymbol\theta_K}$.
\end{algorithmic}
\end{algorithm}

\section{Supplement to Section \ref{sec_theory}}
\label{app_section4}

\subsection{Proofs of basic and stochastic bounds}
\label{app_fm_basic_oracle}

\begin{proof}[Proof of Lemma \ref{lem_fm_basic_oracle}]
The moment condition ensures finite losses. Removing the candidate-independent term $\int_0^1w(t)\mathbb E_A[\|V_t\|^2\mid O]\,\mathrm{d}t$ gives $G_{\boldsymbol f}$, so (\ref{fm_estimator}) implies
\[
 P_nG_{\widehat{\boldsymbol v}_n}
 \leq\inf_{\boldsymbol f\in\mathcal F_n}P_nG_{\boldsymbol f}+\varepsilon_{\mathrm{opt}}.
\]
By (\ref{fm_excess_risk}), with fitting data and randomness fixed,
\begin{align*}
 \mathcal E_w(\widehat{\boldsymbol v}_n)-\mathcal E_w(\boldsymbol f)
 &=PG_{\widehat{\boldsymbol v}_n}-PG_{\boldsymbol f}\\
 &=(P-P_n)G_{\widehat{\boldsymbol v}_n}
 +P_nG_{\widehat{\boldsymbol v}_n}-P_nG_{\boldsymbol f}
 +(P_n-P)G_{\boldsymbol f}\\
 &\leq2\Delta_n+\varepsilon_{\mathrm{opt}}.
\end{align*}
Taking the infimum over $\boldsymbol f\in\mathcal F_n$ proves (\ref{fm_basic_oracle}), without requiring attainment.
\end{proof}

\begin{proof}[Proof of Theorem \ref{thm_fm_global}]
Let $\epsilon_1,\ldots,\epsilon_n$ be independent Rademacher signs, independent of all data. Symmetrization gives
\[
 \mathbb E\Delta_n\leq 2\mathbb E_{O,\epsilon}\sup_{\boldsymbol f\in\mathcal F_n}
 \left|\frac1n\sum_{i=1}^n\epsilon_iG_{\boldsymbol f}(O_i)\right|.
\]
Introduce independent auxiliary draws $A_i$ and times $t_i\sim\operatorname{Unif}(0,1)$, independent of the data and signs. Jensen's inequality bounds the Rademacher average on the right, before its factor $2$, by
\begin{equation}
\label{fm_auxiliary_symmetrization}
 \mathbb E_{O,A,t,\epsilon}\sup_{\boldsymbol f\in\mathcal F_n}
 \left|\frac1n\sum_{i=1}^n\epsilon_iw(t_i)
 \{\|\boldsymbol f(Q_i)\|^2-2V_i^\top\boldsymbol f(Q_i)\}\right|,
\end{equation}
where $Q_i=Q_{t_i}(O_i,A_i)$ and $V_i=V_{t_i}(O_i,A_i)$. These sampled times are used only to bound the integrated loss.

For completeness, a bounded scalar class $\mathcal H\subset[-B,B]$ with pseudo-dimension at most $v\geq1$ satisfies the weighted Rademacher bound
\begin{equation}
\label{fm_weighted_rad}
 \mathbb E_\epsilon\sup_{h\in\mathcal H}
 \left|\frac1n\sum_{i=1}^n\epsilon_i c_i h(q_i)\right|
 \leq \frac{CB\sqrt v}{n}\left(\sum_{i=1}^n c_i^2\right)^{1/2}
\end{equation}
for fixed inputs and real weights. To see this, use the uniform covering bound
\[
 \log N(\delta B,\mathcal H,L^2(\nu))\leq Cv\log(C/\delta),\qquad 0<\delta<1.
\]
For $\|c\|_2>0$, take
\[
 \nu_c=\sum_{i=1}^n\frac{c_i^2}{\|c\|_2^2}\delta_{q_i},
 \qquad
 d_c(h,g)=\frac{\|c\|_2}{n}\|h-g\|_{L^2(\nu_c)}.
\]
Sub-Gaussian increments in $d_c$ and the entropy integral bound the process anchored at $h_0\in\mathcal H$ by $CB\sqrt v\,\|c\|_2/n$. Its reference term is at most $B\|c\|_2/n$, absorbed since $v\geq1$. Zero weights give the result trivially. Because this argument conditions on inputs and weights, their dependence is unrestricted; see \citet{anthony1999neural,bartlett2002rademacher}.

Apply (\ref{fm_weighted_rad}) to each coordinate with $c_i=w(t_i)V_{i,j}$ for the linear terms in (\ref{fm_auxiliary_symmetrization}). For the quadratic terms, $z\mapsto z^2$ is $2B_n$-Lipschitz on $[-B_n,B_n]$, giving a bound $C\overline w B_n^2\sqrt{v_n/n}$ per coordinate. Taking expectations and using
\[
 \sum_{j=1}^d\left(\int_0^1 w(t)^2\mathbb E V_{t,j}^2\,\mathrm{d}t\right)^{1/2}
 \leq \sqrt d\,M_2
\]
bounds $\mathbb E\Delta_n$ by the stochastic term in (\ref{fm_global_rate}), up to a numerical constant. Equation (\ref{fm_basic_oracle}) completes the proof.
\end{proof}

\subsection{Explicit finite-moment rates}
A fixed output bound requires more than velocity moments: for coordinatewise bound $B$,
\[
 \mathcal A(\delta)\geq\int\sum_{j=1}^d(|v_j^*(q)|-B)_+^2\,Q_w(\mathrm{d}q).
\]
Thus vanishing approximation error forces $|v_j^*|\leq B$ $Q_w$-almost everywhere, even though labels $V_t$ may be unbounded.

\begin{corollary}[An explicit finite-moment rate]
\label{cor_fm_moment_rate}
Suppose Assumption \ref{ass_sec4_tails}(a) holds with fixed $M_2$, and deterministic classes indexed by $0<\delta\leq1/4$ have a common fixed output bound $B$ and satisfy
\[
 \mathcal A(\delta)\leq C\delta^2,\qquad
 v(\delta)\leq C\delta^{-p/\beta}\log^3(2/\delta).
\]
Let $\widehat{\boldsymbol v}_n$ be a measurable approximate minimizer of the integrated empirical objective satisfying (\ref{fm_estimator}), and choose
\[
 \delta_n^{\mathrm{mom}}(p)=\min\left\{\frac14,
 \left(\frac{\log^3(2n)}{n}\right)^{\beta/(4\beta+p)}\right\}.
\]
Then
\[
 \mathbb E\mathcal E_w(\widehat{\boldsymbol v}_n)
 \leq C\left(\frac{\log^3(2n)}{n}\right)^{2\beta/(4\beta+p)}
       +\varepsilon_{\mathrm{opt}}.
\]
\end{corollary}
\begin{proof}
Theorem \ref{thm_fm_global} bounds the risk by
$C\delta^2+C\{\delta^{-p/\beta}\log^3(2/\delta)/n\}^{1/2}
+\varepsilon_{\mathrm{opt}}$. Substitution gives the claim for sufficiently large $n$; the capped tolerance handles the remaining $n$ by enlarging $C$.
\end{proof}
Proposition \ref{prop_fm_simulated_oracle}(b) gives the same rate for fixed simulated objectives satisfying (\ref{fm_simulated_estimator}), uniformly in $M\geq1$.
For growing domains or output bounds, retain the additional factors in Theorem \ref{thm_fm_global}.

\subsection{Covering sparse networks}
\label{app_fm_parameter_entropy}
\begin{lemma}[Covering numbers of sparse ReLU networks]
\label{lem_fm_parameter_entropy}
Let $\mathcal F_n$ be a class of ReLU networks on $K_R$, with $R\geq1$, contained in a fixed feedforward architecture having at most $L\geq1$ affine layers, width at most $W_{\mathrm{net}}\geq D+d$, and $N_{\mathrm{par}}$ available parameter positions. Suppose each network has at most $S$ nonzero parameters, where $1\leq S\leq N_{\mathrm{par}}$, and parameter magnitudes at most $\Gamma\geq1$. Include any fixed rescaling and clipping layers in these bounds. Define
\[
 K_{R,L,W_{\mathrm{net}},\Gamma}=(R+1)(L+1)[(W_{\mathrm{net}}+1)(\Gamma+1)]^{L+1}.
\]
For every $\eta>0$, the covering entropy in the coordinatewise uniform norm satisfies
\begin{equation}
\label{fm_parameter_entropy}
 H_n(\eta)\leq S\log(eN_{\mathrm{par}})+
 S\log\left(1+\frac{C\Gamma K_{R,L,W_{\mathrm{net}},\Gamma}}{\eta}\right).
\end{equation}
Here $C$ is a numerical constant, and the covering centers can be chosen in $\mathcal F_n$. The first term can be omitted when the sparsity pattern is fixed.
\end{lemma}

\begin{proof}[Proof of Lemma \ref{lem_fm_parameter_entropy}]
Fix a sparsity pattern, put $\Lambda_{\mathrm{net}}=(W_{\mathrm{net}}+1)(\Gamma+1)$ and $\epsilon=\|\theta-\theta'\|_\infty$, and denote the layer outputs by $h_\ell,h'_\ell$. The affine-layer bound and the $1$-Lipschitz property of ReLU give
\[
 M_\ell:=\sup_{q\in K_R}\max\{\|h_\ell(q)\|_\infty,\|h'_\ell(q)\|_\infty\}
 \leq W_{\mathrm{net}}\Gamma M_{\ell-1}+\Gamma
 \leq(R+1)\Lambda_{\mathrm{net}}^\ell.
\]
This includes the final affine layer; clipping layers are counted in the architecture.

Let $D_\ell=\sup_{q\in K_R}\|h_\ell(q)-h'_\ell(q)\|_\infty$. Splitting the difference at each affine layer into the propagated activation difference and the parameter perturbation gives
\[
 D_\ell\leq W_{\mathrm{net}}\Gamma D_{\ell-1}
                  +(W_{\mathrm{net}} M_{\ell-1}+1)\epsilon
 \leq \Lambda_{\mathrm{net}}D_{\ell-1}+(R+1)\Lambda_{\mathrm{net}}^\ell\epsilon.
\]
As $D_0=0$, induction yields $D_\ell\leq\ell(R+1)\Lambda_{\mathrm{net}}^\ell\epsilon$. Consequently, for any depth at most $L$,
\[
 \|\boldsymbol f_\theta-\boldsymbol f_{\theta'}\|_{\infty,K_R}
 \leq K_{R,L,W_{\mathrm{net}},\Gamma}\|\theta-\theta'\|_\infty.
\]

For a pattern with $s\leq S$ active positions, partition its parameter cube $[-\Gamma,\Gamma]^s$ into cells of coordinatewise diameter at most $\eta/K_{R,L,W_{\mathrm{net}},\Gamma}$. At most
\[
 \left(1+\frac{C\Gamma K_{R,L,W_{\mathrm{net}},\Gamma}}{\eta}\right)^s
\]
cells are needed. Choose a class member from each occupied cell. These centers give an $\eta$-cover and respect all restrictions defining $\mathcal F_n$.

There are at most $\sum_{s=0}^S\binom{N_{\mathrm{par}}}{s}\leq(eN_{\mathrm{par}})^S$ supports: encode each by its ordered indices padded with zeros to length $S$. The union of their covers gives
\[
 N(\eta,\mathcal F_n,\|\cdot\|_{\infty,K_R})
 \leq(eN_{\mathrm{par}})^S
 \left(1+\frac{C\Gamma K_{R,L,W_{\mathrm{net}},\Gamma}}{\eta}\right)^S.
\]
Taking logarithms proves (\ref{fm_parameter_entropy}). For a fixed sparsity pattern no union is necessary, so the term $S\log(eN_{\mathrm{par}})$ is absent.
\end{proof}

\subsection{Approximation on expanding domains}
\label{app_fm_expanding_construction}
Suppose $H_R\leq C(1+R)^h$. Map $u\in[0,1]^D$ to
$T_Ru=(2Ru_1-R,\ldots,2Ru_{D-1}-R,u_D)\in K_R$.
The chain rule and H\"older increment bound imply that each component of $\boldsymbol v^*\circ T_R$ has H\"older norm at most
$\mathfrak H_R=C_1(1+R)^{h+\beta}\geq1$, with $C_1$ independent of $R$. Apply \citet[Theorem 5]{schmidt2020nonparametric} to each normalized component $(v_j^*\circ T_R)/\mathfrak H_R$, whose H\"older norm is at most one, at tolerance $\epsilon=\delta/\mathfrak H_R$. In that theorem, choose its width parameter $N\asymp\epsilon^{-D/\beta}$, enlarged to satisfy its fixed lower bound, and its precision parameter $m=O(\log(2/\epsilon))$ large enough that $N2^{-m}\lesssim\epsilon$. Both error terms are then $O(\epsilon)$; increasing the fixed constants gives error at most $\epsilon$.

Rescale the output by $\mathfrak H_R$, compose with $T_R^{-1}$, and include spatial input and output clipping. Taking the output bound at least $H_R$ preserves accuracy on $K_R$. The resulting vector network satisfies
\[
 S_{R,\delta}\leq C(1+R)^{D(1+h/\beta)}\delta^{-D/\beta}
                 \log\!\left(\frac{2(1+R)}{\delta}\right),
 \qquad
 L_{R,\delta}\leq C\log\!\left(\frac{2(1+R)}{\delta}\right),
\]
with width and parameter magnitudes polynomial in $(1+R)/\delta$. Fixed-dimensional rescaling and clipping add only a constant number of layers and nonzero parameters. This proves (\ref{fm_expanding_approx}) directly with the exponent in (\ref{fm_explicit_growth_exponent}). Retaining the logarithm avoids introducing an extra power of $1+R$. At the radii and tolerances of Corollary \ref{cor_fm_expanding_holder}, $\log(2(1+R_n)/\delta_n)=O(\log(2n))$.

\subsection{Proof of the oracle inequality under exponential tails}
\label{app_fm_tail_oracle}

\begin{proof}[Proof of Theorem \ref{thm_fm_tail_oracle}]
Write $\boldsymbol v_t=\boldsymbol v^*(Q_t)$, $M_{v^*}(t)=\|\boldsymbol v_t\|_\infty$, and $M_V(t)=\|V_t\|_\infty$. The regression identity and conditional Jensen's inequality imply
\[
 \int_0^1 \mathbb E\exp\{(M_{v^*}(t)/K)^\tau\}\,\mathrm{d}t
 \leq\int_0^1 \mathbb E\exp\{(M_V(t)/K)^\tau\}\,\mathrm{d}t\leq2,
\]
since $v\mapsto\exp\{(\|v\|_\infty/K)^\tau\}$ is convex for $\tau\geq1$. In particular, both fourth moments, integrated over time, are bounded by $C_\tau K^4$.

Fix a deterministic $U\geq\max\{B_n,K\}$, and let $J_U(t)=\mathbbm1_{\{M_{v^*}(t)\leq U,\,M_V(t)\leq U\}}$. Define the pointwise excess loss and its integrated truncation by
\[
\begin{aligned}
 \xi_{\boldsymbol f}(t)&=w(t)(\boldsymbol f(Q_t)-\boldsymbol v_t)^\top
                (\boldsymbol f(Q_t)+\boldsymbol v_t-2V_t),\\
 g_{\boldsymbol f}^U(O)&=\int_0^1 \mathbb E_A[\xi_{\boldsymbol f}(t)J_U(t)\mid O]\,\mathrm{d}t.
\end{aligned}
\]
Define $g_{\boldsymbol f}(O)=\int_0^1\mathbb E_A[\xi_{\boldsymbol f}(t)\mid O]\,\mathrm{d}t$. Expanding the squared losses gives
\[
 g_{\boldsymbol f}=G_{\boldsymbol f}-G_{\boldsymbol v^*},
 \qquad Pg_{\boldsymbol f}=\mathcal E_w(\boldsymbol f).
\]
The integrable baseline is candidate-independent, even if $\boldsymbol v^*\notin\mathcal F_n$. On $J_U=1$, all three fields are bounded coordinatewise by $U$. Cauchy--Schwarz and $w^2\leq\overline w w$ give
\[
 \xi_{\boldsymbol f}(t)^2J_U(t)
 \leq16\overline w dU^2w(t)
          \|\boldsymbol f(Q_t)-\boldsymbol v_t\|^2.
\]
Consequently,
\[
 |g_{\boldsymbol f}^U|\leq4\overline w dU^2,\qquad
 P(g_{\boldsymbol f}^U)^2\leq16\overline w dU^2\mathcal E_w(\boldsymbol f).
\]
Here Jensen's inequality over time and auxiliaries retains the full risk in the variance bound.

The discarded loss has a common envelope:
\[
\begin{aligned}
 |g_{\boldsymbol f}-g_{\boldsymbol f}^U|&\leq e_U(O),\\
 e_U(O)&=C\overline w d\int_0^1 \mathbb E_A[(U^2+M_{v^*}(t)^2+M_V(t)^2)(1-J_U(t))\mid O]\,\mathrm{d}t.
\end{aligned}
\]
Markov's inequality applied to the integrated exponential moments gives
\[
 \int_0^1\Pr(J_U(t)=0)\,\mathrm{d}t\leq4\exp\{-(U/K)^\tau\}.
\]
Cauchy--Schwarz under the time-averaged population law and the fourth-moment bounds yield
\begin{equation}
\label{fm_loss_tail_envelope}
 Pe_U\leq C_\tau\overline w dK^2\exp\{-c_\tau'(U/K)^\tau\}.
\end{equation}
Reducing $c_\tau'>0$ absorbs the factor $U^2$. Neither independence among state and velocities nor uniform-in-time moments is needed.

Apply Bernstein's inequality and a union bound to an $\eta$-net in the global norm. The preceding variance bound and absorption of its square root show that, with probability at least $1-2e^{-x}$,
\[
 |(P_n-P)g_{\boldsymbol f}^U|
 \leq\tfrac12\mathcal E_w(\boldsymbol f)
       +C\overline w dU^2\{H_n^\infty(\eta)+x\}/n
\]
at every net center. For two candidates at distance at most $\eta$,
\[
 |g_{\boldsymbol f}^U-g_{\boldsymbol h}^U|\leq4\overline w dU\eta,
 \qquad
 |\mathcal E_w(\boldsymbol f)-\mathcal E_w(\boldsymbol h)|
 \leq C_\tau\overline w dU\eta.
\]
The last inequality follows from $\int_0^1 \mathbb E M_{v^*}(t)\,\mathrm{d}t\leq C_\tau K$ and the global output bound. Extending from the net and restoring the discarded loss therefore gives, simultaneously over the class,
\[
 |(P_n-P)g_{\boldsymbol f}|
 \leq\tfrac12\mathcal E_w(\boldsymbol f)+a_n,
\]
where on this event one may take
\[
 a_n=C_\tau\overline w dU^2\{H_n^\infty(\eta)+x\}/n
       +C_\tau\overline w dU\eta+P_ne_U+Pe_U.
\]
Candidate-independent centering preserves empirical minimization. Comparing with each candidate and taking the infimum gives
\[
 \mathcal E_w(\widehat{\boldsymbol v}_n)
 \leq3\mathcal A_n+4a_n+2\varepsilon_{\mathrm{opt}}.
\]
Choose $x=\log(4/\zeta)$ and $U=U_{n,\zeta}$, with $c_\tau$ large enough that $c_\tau'c_\tau\geq2$ and $U\geq K$. Then (\ref{fm_loss_tail_envelope}) gives
\[
 Pe_U\leq C_\tau\overline w dK^2
              \left(\frac{\zeta}{2n}\right)^2.
\]
Markov's inequality gives $P_ne_U\leq2Pe_U/\zeta$ with probability at least $1-\zeta/2$ (and $P_ne_U=0$ almost surely if $Pe_U=0$). Both envelope terms are $O(\overline w dK^2/n)$ and are absorbed since $U\geq K$. Combining with the Bernstein event proves (\ref{fm_tail_oracle}), without bounding every auxiliary velocity.

For the expectation bound, keep the threshold fixed at $U_n$. Integrating the Bernstein bound for the positive part of the supremum of
$|(P_n-P)g_{\boldsymbol f}^U|-\mathcal E_w(\boldsymbol f)/2$
over the finite net bounds its expectation by
$C_\tau\overline w dU_n^2\{H_n^\infty(\eta)+1\}/n$.
Extend to the class as above and use $\mathbb E P_ne_{U_n}=Pe_{U_n}\leq C_\tau\overline w dK^2/n$. Taking expectations in the same empirical comparison proves (\ref{fm_tail_oracle_mean}).
\end{proof}

\subsection{Proofs of the H\"older rates under exponential tails}
\label{app_fm_tail_rates}

\begin{proof}[Proof of Corollary \ref{cor_fm_expanding_holder}]
Use the input- and output-clipped approximants on $K_{R_n}$ in (\ref{fm_approx_tail}). By (\ref{fm_tail_velocity}), Cauchy--Schwarz under the time-averaged population law, and the integrated target fourth moment,
\[
 \mathcal T_R(B)\leq C_\tau\overline w d
 \left\{K^2\exp\big[-\tfrac12(R/K_Q)^\nu\big]
             +B^2\exp\big[-(R/K_Q)^\nu\big]\right\}.
\]
Choosing the constant in $R_n$ sufficiently large makes this at most $Cn^{-2}$, since $B_n$ grows only as a power of $\log(2n)$. Hence
$\mathcal A_n\leq C\delta_n^2+Cn^{-2}$.

Use a fixed architecture containing the clipped approximants in (\ref{fm_expanding_approx}), allowing all admissible sparsity patterns and polynomially bounded parameters. Since $R_n$ is polylogarithmic and $\delta_n^{-1}$ polynomial in $n$, its approximation logarithm is $O(\log(2n))$, giving
\[
 s_n\leq C\delta_n^{-D/\beta}\log^{1+\rho/\nu}(2n),\quad
 L_n=O(\log n),
\]
polynomial width and parameter bounds, and thus a polynomial number of available parameter positions. With $\eta_n=\min\{1,K\}n^{-2}$, Lemma \ref{lem_fm_parameter_entropy} gives
\[
 H_n^\infty(\eta_n)\leq C s_n\log^2(2n)
 \leq C\delta_n^{-D/\beta}\log^{3+\rho/\nu}(2n).
\]
Finally, $U_n^2\leq C\log^{2\max\{h/\nu,1/\tau\}}(2n)$.
Substitution in (\ref{fm_tail_oracle_mean}) bounds the risk, up to smaller terms, by
\[
 C\left\{\delta_n^2+\frac{\delta_n^{-D/\beta}\log^q(2n)}{n}\right\}+2\varepsilon_{\mathrm{opt}}.
\] The choice $\delta_n=\delta_n(D,q)$ balances the terms for large $n$ and proves (\ref{fm_expanding_holder_rate}); enlarge $C$ for the capped cases.
\end{proof}

\subsection{Sufficient conditions for additive interpolation}
\label{app_additive_conditions}

For the additive model in Definition \ref{def_additive_interpolation} and (\ref{interpb}), the state and target are
\begin{equation}
\label{fm_additive_population}
 Y_t=a(t)Y_0+b(t)Y_1,
 \qquad
 V_t=\dot a(t)Y_0+\dot b(t)Y_1.
\end{equation}
Retain the endpoint and independence conditions of Definition \ref{cond_stoch_interp}, with $Y_0\sim N(0,I_d)$ independent of $(X,Y_1)$. The following conditions apply to Sections \ref{sec_theory} and \ref{sec_fm_intrinsic}, with covariate regularity on the support in the latter. Write $\|u\|_{\infty,t}=\operatorname*{ess\,sup}_{0<t<1}|u(t)|$.

\paragraph*{Second moments}
Let $m_{Y,2}=\mathbb E\|Y_1\|^2<\infty$. Independence and the centered Gaussian reference give
\begin{equation}
\label{fm_additive_moments}
 \int_0^1 w(t)\mathbb E\|V_t\|^2\,\mathrm{d}t
 =\int_0^1 w(t)
 \{d|\dot a(t)|^2+m_{Y,2}|\dot b(t)|^2\}\,\mathrm{d}t.
\end{equation}
Finiteness gives (\ref{fm_moment_condition}), hence Theorem \ref{thm_fm_global} for classes meeting its output and complexity conditions. Since $w\leq\overline w$, $a,b\in C^1([0,1])$ suffice, without moments on $X$.

\paragraph*{Exponential tails}
For $\tau\in\{1,2\}$, define the norm-tail scale of a random vector $U$ by
\[
 \|U\|_{\psi_\tau,\infty}
 :=\inf\{c>0:\mathbb E\exp[(\|U\|_\infty/c)^\tau]\leq2\}.
\]
Suppose $K_{Y,j}:=\|Y_j\|_{\psi_\tau,\infty}<\infty$, $j=0,1$; the reference scale $K_{Y,0}$ is finite and depends only on $d$ and $\tau$. The triangle inequality for this Orlicz norm yields the sufficient target scale
\begin{equation}
\label{fm_additive_tail_scale}
 K=\|\dot a\|_{\infty,t}K_{Y,0}
    +\|\dot b\|_{\infty,t}K_{Y,1}.
\end{equation}
If this scale is finite, any positive scale at least $K$ gives the exponential moment bound in (\ref{fm_target_tail}) for almost every time. Only unconditional endpoint tails are needed.

Likewise, for $\nu\in\{1,2\}$, finite $\psi_\nu$ norm-tail scales for $X,Y_0,Y_1$, together with bounded $a,b$, imply (\ref{fm_input_tail}). One can take
\[
 K_Q=\|X\|_{\psi_\nu,\infty}
 +\|a\|_{\infty,t}\|Y_0\|_{\psi_\nu,\infty}
 +\|b\|_{\infty,t}\|Y_1\|_{\psi_\nu,\infty},
\]
or any larger positive scale. Linear and standard trigonometric schedules therefore preserve these tails; fast rates also require smoothness and approximation. On compact covariate manifolds this gives (\ref{fm_intrinsic_response_tail}) without a covariate-tail assumption.

\paragraph*{Singular schedules and time weights}
For $a(t)=\sqrt{1-t^2}$, $b(t)=t$, and $w(t)=[t(1-t)]^\omega$, $\omega\geq0$, (\ref{fm_additive_moments}) is finite exactly when $\omega>0$, whereas $\int_0^1w^{-1}<\infty$ exactly when $\omega<1$. Thus $0<\omega<1$ permits moment control and, under the separate flow assumptions, finite stability factors. It does not give Assumption \ref{ass_sec4_tails}(b): the uniform-time velocity has polynomial tails (Subsection \ref{sub_fm_additive_assumptions}).

Equation (\ref{fm_follmer_importance_label}) gives a different route under endpoint exponential moments: its transformed labels have uniform exponential tails.

\paragraph*{Velocity smoothness and distribution transfer}
Schedule regularity alone does not ensure joint H\"older smoothness: dependence on $x$ may be irregular and smoothing in $y$ may degenerate at endpoints. Write
\[
 \boldsymbol v^*(x,y,t)
 =\dot a(t)m_0(x,y,t)+\dot b(t)m_1(x,y,t),
\]
where $m_j(x,y,t)=\mathbb E[Y_j\mid X=x,Y_t=y]$, $j=0,1$.
If $m_j$ have $\beta$-H\"older extensions on $K_R$ and $\dot a,\dot b$ are $\beta$-H\"older on $[0,1]$, the product rule gives Assumption \ref{ass_sec4_smoothness}. For $\beta=r+\theta$, schedules in $C^{r+1,\theta}$ suffice. Polynomial growth of the conditional-mean norms gives polynomial $H_R$; (\ref{fm_expanding_approx}) still requires verification. The same argument in charts gives intrinsic smoothness.

For a concrete smooth case, take $Y_0\sim N(0,I_d)$ and $Y_1\mid X=x\sim N(m(x),\Sigma)$ with a fixed positive-definite $\Sigma$. Put
\[
 S(t)=a(t)^2I_d+b(t)^2\Sigma,
 \qquad
 C(t)=a(t)\dot a(t)I_d
                                      +b(t)\dot b(t)\Sigma.
\]
Gaussian conditioning gives
\begin{equation}
\label{fm_additive_gaussian_drift}
 \boldsymbol v^*(x,y,t)
 =\dot b(t)m(x)+C(t)S(t)^{-1}\{y-b(t)m(x)\}.
\end{equation}
If $\inf_t(a(t)^2+b(t)^2)>0$ (for example, $a+b=1$), then $S(t)$ is uniformly positive definite. A $\beta$-H\"older $m$ and the preceding schedule regularity make (\ref{fm_additive_gaussian_drift}) $\beta$-H\"older on compact boxes through both endpoints. A globally bounded H\"older extension of $m$ gives $H_R\leq C(1+R)$ and hence (\ref{fm_expanding_approx}) with finite growth exponent. Bounded $m$ and schedule derivatives also give sub-Gaussian response and target tails; the ambient result still requires covariate tails.

The Gaussian population velocity field is affine in $y$ with bounded linear coefficient; its ODE has the stated marginals and finite averaged second moments when $\mathbb E\|m(X)\|^2<\infty$.

\subsection{Implementation and proofs for computational objectives}
\label{app_fm_computational_objectives}

\subsubsection{Simulation and quadrature criteria}
\label{app_fm_simulation_criteria}

\paragraph*{Random time and reference sampling}
The objective (\ref{fm_simulated_objective}) satisfies $\mathbb E[\widehat R_{n,M}(\boldsymbol f)\mid S_n]=\widehat R_n(\boldsymbol f)$, so random time sampling has no time-grid bias. The $nM$ auxiliary draws control conditional computational accuracy; the statistical units remain the $n$ observed pairs.

\paragraph*{Gaussian reference draws and conditional sub-Gaussian velocities}
Use the norm-tail scale of Appendix \ref{app_additive_conditions}. Its conditional version $\|U\|_{\psi_2,\infty\mid S_n}$ is the least $c>0$ with $\mathbb E_{A,t}[\exp\{(\|U\|_\infty/c)^2\}\mid S_n]\leq2$, where $t$ is independent and uniform.

\begin{theorem}[Monte Carlo discrepancy with sub-Gaussian velocities]
\label{thm_fm_mc_gaussian}
Suppose the candidate class satisfies
\[
 \sup_{\boldsymbol f\in\mathcal F_n}\|\boldsymbol f\|_\infty\leq B_n,
 \qquad H_n^\infty(\eta)<\infty.
\]
Conditional on $S_n$, suppose
\[
 \max_{1\leq i\leq n}
 \|V_{t}(O_i,A)\|_{\psi_2,\infty\mid S_n}\leq K_S<\infty.
\]
Retain independent auxiliary draws across $i,j$ in $\widehat R_{n,M}$ and write $N=nM$. For $0<\eta\leq B_n$ and $0<\delta<1$, with conditional probability at least $1-\delta$,
\begin{align*}
 \sup_{\boldsymbol f\in\mathcal F_n}
 |\widehat R_{n,M}(\boldsymbol f)-\widehat R_n(\boldsymbol f)|
 &\leq C\overline w d B_n(B_n+K_S)
     \sqrt{\frac{H_n^\infty(\eta)+\log(4/\delta)}{N}}\\
 &\quad+C\overline w d(B_n+K_S)\eta.
\end{align*}
The conditional expected discrepancy has the same bound with $\log(4/\delta)$ replaced by a numerical constant. There is no velocity truncation or truncation bias.
\end{theorem}
The deterministic class may depend on $n$. The clipped, parameter-bounded networks of Section \ref{sec_fm_unbounded} have finite global entropy. The proof appears below.

For linear interpolation with $Z\sim N(0,I_d)$ and bounded responses $\|\mathsf{Y}_i\|_\infty\leq R_1$, the velocity is $\mathsf{Y}_i-Z$, and one can take a deterministic
\[
 K_S\leq C\{R_1+\sqrt{\log(2d)}\}.
\]
More generally, additive interpolation with bounded derivatives and Gaussian reference satisfies
\[
 K_S\leq C\left\{
 \|\dot b\|_{\infty,t}\max_i\|\mathsf{Y}_i\|_\infty
 +\|\dot a\|_{\infty,t}
           \sqrt{\log(2d)}\right\}.
\]
These Gaussian bounds are uniform in time and require no bounded-state assumption. If $\|Y_1\|_{\psi_2,\infty}\leq K_1$, then $\max_i\|\mathsf{Y}_i\|_\infty\leq K_1\sqrt{\log(2n/\delta_D)}$ with probability $1-\delta_D$, giving joint probability $1-\delta_D-\delta$. For expectations, use $\mathbb E\max_i\|\mathsf{Y}_i\|_\infty\leq CK_1\sqrt{\log(2n)}$.

Write $L_S=\overline w dB_n(B_n+K_S)$ and $D_S=\overline w d(B_n+K_S)$. On any data event controlling these quantities, the sufficient budget
\[
 \eta\lesssim r_n/D_S,\qquad
 N\gtrsim L_S^2\{H_n^\infty(\eta)+\log(4/\delta)\}r_n^{-2}
\]
makes the discrepancy $O(r_n)$. Choose deterministic bounds for $L_S,D_S$ on the data event when fixing $\eta$. Lemma \ref{lem_fm_computational_transfer} then preserves rate $r_n$; expectation guarantees instead use expected discrepancy and $\mathbb E K_S$.


\paragraph*{Deterministic time quadrature}
Write $g_{i,\boldsymbol f}(t)=\mathbb E_A[\ell_{\boldsymbol f}(O_i,A,t)\mid S_n]$. For a partition into intervals $J_1,\ldots,J_L$ of maximum length $h$ and nodes $\tau_\ell\in J_\ell$, set
\[
 \widehat R_{n,h}(\boldsymbol f)
 =\frac1n\sum_{i=1}^n\sum_{\ell=1}^L
       |J_\ell|g_{i,\boldsymbol f}(\tau_\ell).
\]
Suppose these functions extend to $[0,1]$ and, for some $0<\vartheta\leq1$,
\[
 \sup_{\boldsymbol f\in\mathcal F_n}
 |g_{i,\boldsymbol f}(t)-g_{i,\boldsymbol f}(s)|
 \leq L_{i,n}|t-s|^\vartheta,
 \qquad \overline L_n=\frac1n\sum_{i=1}^n L_{i,n}<\infty.
\]
Integration over each interval gives
\[
 \sup_{\boldsymbol f\in\mathcal F_n}
 |\widehat R_{n,h}(\boldsymbol f)-\widehat R_n(\boldsymbol f)|
 \leq\overline L_n h^\vartheta=:r_{\mathrm{time}}.
\]
If auxiliary expectations at these nodes are also approximated with uniform discrepancy $r_{\mathrm{MC}}$, Lemma \ref{lem_fm_computational_transfer} applies with $r_{\mathrm{comp}}=r_{\mathrm{time}}+r_{\mathrm{MC}}$.

\subsubsection{Transfer from alternative computational objectives}
For other computational objectives, uniform discrepancy provides a separate sufficient route.

\begin{lemma}[Transfer from a computational objective]
\label{lem_fm_computational_transfer}
Under all conditions of Lemma \ref{lem_fm_basic_oracle}, let $\widetilde R_n$ be a computational objective and suppose, on an event $\mathcal C$,
\[
 \sup_{\boldsymbol f\in\mathcal F_n}
 |\widetilde R_n(\boldsymbol f)-\widehat R_n(\boldsymbol f)|\leq r_{\mathrm{comp}}.
\]
If $\widetilde{\boldsymbol v}_n\in\mathcal F_n$ minimizes $\widetilde R_n$ to tolerance $\varepsilon_{\mathrm{opt}}$, then on $\mathcal C$ it satisfies (\ref{fm_estimator}) with tolerance
$\varepsilon_{\mathrm{opt}}+2r_{\mathrm{comp}}$. In particular,
\[
 \mathcal E_w(\widetilde{\boldsymbol v}_n)
 \leq\mathcal A_n+2\Delta_n+\varepsilon_{\mathrm{opt}}+2r_{\mathrm{comp}}.
\]
\end{lemma}
The proof is given below.

Subsection \ref{app_fm_simulation_criteria} controls objective discrepancy from $nM$ conditionally independent draws. Proposition \ref{prop_fm_simulated_oracle} instead uses $n$ independent observation blocks and applies to every deterministic $M\geq1$, without discrepancy control.

For an expected rate, use the actual uniform discrepancy $D_n$ as the random bound and assume $\mathbb E D_n=O(r_n)$. Equivalently for the comparison, one may control the discrepancy on $\mathcal C$ and separately bound its expected contribution on $\mathcal C^c$. Applying the integrated oracle with tolerance $\varepsilon_{\mathrm{opt}}+2D_n$ preserves the order $O(r_n+\varepsilon_{\mathrm{opt}})$ when its statistical terms are $O(r_n)$. The same order holds for expected squared Wasserstein loss under Assumption \ref{ass_sec4_flow} with $\sup_n K_{n,w}(1)<\infty$. Proposition \ref{prop_fm_simulated_oracle} handles fixed simulation directly without this discrepancy argument.

\subsubsection{Computational error bounds}

\begin{proof}[Proof of Proposition \ref{prop_fm_simulated_oracle}]
Write
\[
 h_{\boldsymbol f}(O,A,t)=w(t)\{
 \|V_t-\boldsymbol f(Q_t)\|^2-\|V_t-\boldsymbol v^*(Q_t)\|^2\},
 \qquad
 \overline h_{\boldsymbol f,i}=\frac1M\sum_{j=1}^M
 h_{\boldsymbol f}(O_i,A_{ij},t_{ij}).
\]
The observation blocks $(O_i,(A_{ij},t_{ij})_{j=1}^M)$ are independent and identically distributed. The regression identity gives $\mathbb E\overline h_{\boldsymbol f,i}=\mathcal E_w(\boldsymbol f)$.

For part (a), use the same truncation indicator $J_U$ as in Appendix \ref{app_fm_tail_oracle}, with $U\geq\max\{B_n,K\}$. Set
\[
 \overline h_{\boldsymbol f,i}^{\,U}
 =\frac1M\sum_{j=1}^M
 h_{\boldsymbol f}(O_i,A_{ij},t_{ij})J_U(O_i,A_{ij},t_{ij}).
\]
The blocks are independent, and Jensen's inequality gives
\[
 |\overline h_{\boldsymbol f,i}^{\,U}|\leq4\overline w dU^2,
 \qquad
 \mathbb E(\overline h_{\boldsymbol f,i}^{\,U})^2
 \leq16\overline w dU^2\mathcal E_w(\boldsymbol f).
\]
Their means equal $Pg_{\boldsymbol f}^U$ in that appendix. For a pointwise envelope
\[
 e_U(O,A,t)=C\overline w d
 (U^2+M_{v^*}(t)^2+M_V(t)^2)(1-J_U(O,A,t)),
\]
put $\overline e_{U,i}=M^{-1}\sum_j e_U(O_i,A_{ij},t_{ij})$. Uniformly over candidates, the discarded block loss is bounded by $\overline e_{U,i}$, and
\[
 \mathbb E\overline e_{U,i}
 \leq C_\tau\overline w dK^2e^{-c_\tau'(U/K)^\tau}.
\]
This is (\ref{fm_loss_tail_envelope}) with no factor $M$. Global $\eta$-neighbors have truncated block-loss difference at most $4\overline w dU\eta$ and untruncated mean difference at most $C_\tau\overline w dU\eta$. Thus all envelope, variance, and net-extension bounds from Appendix \ref{app_fm_tail_oracle} hold for the independent blocks, uniformly in $M$. Repeating its Bernstein and empirical-comparison argument, with $P_ne_U$ replaced by $n^{-1}\sum_i\overline e_{U,i}$, proves (\ref{fm_tail_oracle}) at $U=U_{n,\zeta}$. Integrating the same net bound at fixed $U=U_n$ proves (\ref{fm_tail_oracle_mean}). Neither proof requires an event bounding all $nM$ velocities.

For Proposition \ref{prop_fm_simulated_oracle}(b), put $Q_{ij}=Q_{t_{ij}}(O_i,A_{ij})$ and $V_{ij}=V_{t_{ij}}(O_i,A_{ij})$, and define the reduced pointwise loss
$G_{ij,\boldsymbol f}=w(t_{ij})\{\|\boldsymbol f(Q_{ij})\|^2-2V_{ij}^{\top}\boldsymbol f(Q_{ij})\}$
and its block average $\overline G_{i,\boldsymbol f}=M^{-1}\sum_jG_{ij,\boldsymbol f}$.
The mean is $PG_{\boldsymbol f}$ from (\ref{fm_centered_loss}). Removing the almost surely finite candidate-independent target term permits the basic comparison; block symmetrization gives
\[
 \mathbb E\sup_{\boldsymbol f}\left|n^{-1}\sum_i\overline G_{i,\boldsymbol f}-PG_{\boldsymbol f}\right|
 \leq\frac2M\sum_{j=1}^M \mathbb E\sup_{\boldsymbol f}\left|n^{-1}\sum_i\epsilon_iG_{ij,\boldsymbol f}\right|.
\]
For fixed $j$, the draws across $i$ have the law in (\ref{fm_auxiliary_symmetrization}). Coordinatewise application of (\ref{fm_weighted_rad}), with linear weights $w(t_{ij})V_{ij,l}$ and quadratic contraction, bounds each expectation by
$C(d\overline w B_n^2+B_n\sqrt d\,M_2)\sqrt{v_n/n}$.
The sum cancels $M^{-1}$ regardless of within-block dependence, proving part (b) by the basic inequality. Substitution gives its rate consequence.
\end{proof}

\begin{proof}[Proof of Lemma \ref{lem_fm_computational_transfer}]
On $\mathcal C$, comparison with any $\boldsymbol f\in\mathcal F_n$ gives
\[
 \widehat R_n(\widetilde{\boldsymbol v}_n)
 \leq\widetilde R_n(\widetilde{\boldsymbol v}_n)+r_{\mathrm{comp}}
 \leq\widetilde R_n(\boldsymbol f)+\varepsilon_{\mathrm{opt}}+r_{\mathrm{comp}}
 \leq\widehat R_n(\boldsymbol f)+\varepsilon_{\mathrm{opt}}+2r_{\mathrm{comp}}.
\]
Taking the infimum proves the assertion, since the integrated squared objective differs from $\widehat R_n$ by a candidate-independent term. Apply Lemma \ref{lem_fm_basic_oracle} for the risk bound.
\end{proof}

\begin{proof}[Proof of Theorem \ref{thm_fm_mc_gaussian}]
Condition on $S_n$. For each observation and each candidate,
\[
 |\ell_{\boldsymbol f}(O_i,A,t)|
 \leq\overline w d\{B_n^2+2B_n\|V_t(O_i,A)\|_\infty\}.
\]
Its centered version has scalar $\psi_2$ norm at most $CL_S$, where $L_S=\overline w dB_n(B_n+K_S)$. Independence of the $N$ auxiliary draws implies that the centered average at each fixed candidate has sub-Gaussian scale $CL_S/\sqrt N$. A union bound over an $\eta$-net therefore gives maximum discrepancy at its centers at most
\[
 CL_S\sqrt{\{H_n^\infty(\eta)+\log(4/\delta)\}/N}
\]
with conditional probability at least $1-\delta/2$.

Let $\overline V_N=N^{-1}\sum_{i,j}\|V_{t_{ij}}(O_i,A_{ij})\|_\infty$. For two candidates at global distance at most $\eta$, the difference between their discrepancies is bounded by
\[
 2\overline w d\eta\left\{2B_n+\overline V_N+
       \frac1n\sum_i \mathbb E_{A,t}[\|V_t(O_i,A)\|_\infty\mid S_n]\right\}.
\]
The conditional expectations are at most $CK_S$. Sub-Gaussian concentration gives
$\overline V_N\leq CK_S\{1+\sqrt{\log(4/\delta)/N}\}$
with conditional probability at least $1-\delta/2$. Since $\eta\leq B_n$, the square-root contribution is absorbed by the finite-net bound. This proves the probability statement. For expectations, integrate the finite-net sub-Gaussian tail and use $\mathbb E[\overline V_N\mid S_n]\leq CK_S$ in the same extension argument. No independence between the velocity and the state is used.
\end{proof}

\subsection{Importance-sampled time and transformed regression}
\label{app_fm_importance_time}

\begin{proof}[Proof of Proposition \ref{prop_fm_importance_oracle}]
Let $T\sim\varrho$ independently of $(O,A)$, and set
$Q=(X,Y_T,T)$, $Z=V_T^\varrho$, $h=\boldsymbol f^\varrho$, and
$h^*=\sqrt{r_\varrho}\boldsymbol v^*$. The positive density has the same
time-null sets as Lebesgue measure. At each admissible fixed time, rescaling the
conditional regression identity gives the conditional mean of the transformed
label. Integrating these identities against $\varrho$ yields
$\mathbb E[Z\mid Q]=h^*(Q)$; the transformed exponential moment guarantees
integrability even when the raw $V_T$ is not integrable under $\varrho$.
In particular,
\begin{equation}
\label{fm_importance_risk_identity}
 \mathbb E\|h(Q)-h^*(Q)\|^2=\mathcal E_w(\boldsymbol f),\qquad
 \mathbb E[\|Z-h(Q)\|^2\mid O]
 =\int_0^1w(t)\mathbb E_A[\|V_t-\boldsymbol f(Q_t)\|^2\mid O]\,\mathrm dt.
\end{equation}
All expectations here use $T\sim\varrho$. The exponential moment of $Z$
implies $\mathbb E\|Z\|^2<\infty$, which is precisely the weighted moment
condition. The bounded transformed class supplies a common integrable squared
loss envelope, so the integrated and simulated objectives are simultaneously
finite almost surely. Conditional Jensen's inequality also gives
$\mathbb E\exp\{(\|h^*(Q)\|_\infty/K_\varrho)^\tau\}\leq2$.

Here are the deviation estimates, including the fixed-simulation case. Fix
$U\geq\max\{B_{n,\varrho},K_\varrho\}$ and put
\[
 J_U=\mathbbm1_{\{\|Z\|_\infty\leq U,\,\|h^*(Q)\|_\infty\leq U\}},\qquad
 \xi_h=(h(Q)-h^*(Q))^\top(h(Q)+h^*(Q)-2Z).
\]
Then $\mathbb E\xi_h=\mathcal E_w(\boldsymbol f)$, and
\[
 |\xi_hJ_U|\leq4dU^2,\qquad
 \mathbb E(\xi_hJ_U)^2\leq16dU^2\mathcal E_w(\boldsymbol f).
\]
For integrated estimation take conditional expectations given $O_i$ to define $g_h(O_i)=\mathbb E[\xi_h\mid O_i]$ and its truncation. For fixed simulation, average the original and truncated losses within each block, writing $\overline\xi_{h,i}=M^{-1}\sum_j\xi_h(O_i,A_{ij},T_{ij})$. Jensen's inequality preserves both bounds. In either case, the discarded loss is bounded by the corresponding expectation or block average of
\[
 e_U=C d\{U^2+\|Z\|_\infty^2+\|h^*(Q)\|_\infty^2\}(1-J_U).
\]
The two exponential moments, followed by Cauchy--Schwarz and the resulting
fourth-moment bounds, give
\[
 \mathbb E e_U\leq C_\tau dK_\varrho^2
       \exp\{-c_\tau'(U/K_\varrho)^\tau\}.
\]
These estimates are independent of $M$ and of the density's extrema.

An $\eta$-net of the transformed class has entropy $H_{n,\varrho}(\eta)$.
Bernstein's inequality and a union bound, absorbing the variance square root
into one half of the risk, give the same relative deviation estimate as in
Appendix \ref{app_fm_tail_oracle}, with $\overline w=1$.
At uniform distance $\eta$, truncated losses differ by at most $4dU\eta$
and risks by at most $C_\tau dU\eta$, so this estimate extends to the whole
class. Restoring the envelope and comparing the approximate minimizer with
each candidate gives three times the approximation error, four times the
additive deviation term, and $2\varepsilon_{\mathrm{opt}}$.
Choose $U=\max\{B_{n,\varrho},K_\varrho[c_\tau\log(2n/\zeta)]^{1/\tau}\}$
and apply Markov's inequality to the empirical envelope for the probability
bound. At the fixed threshold with $\zeta$ replaced by $1$, integrating the
Bernstein bound and using equality of the population and expected empirical
envelopes proves the expectation bound. This reproduces
(\ref{fm_tail_oracle})--(\ref{fm_tail_oracle_mean}) with the stated
substitutions. Identity (\ref{fm_importance_risk_identity}) preserves the
approximation error and tolerance for both objectives.
\end{proof}

\begin{corollary}[Importance-sampled H\"older rates]
\label{cor_fm_importance_holder}
Suppose $R_\varrho<\infty$. In Corollary \ref{cor_fm_expanding_holder}, replace
Assumption \ref{ass_sec4_tails}(b) by (\ref{fm_importance_tail})'s label-tail
condition and replace Assumption \ref{ass_sec4_tails}(c) by
\begin{equation}
\label{fm_importance_input_tail}
 \int_0^1\varrho(t)\mathbb E\exp\{(W_t/K_Q)^\nu\}\,\mathrm dt\leq2.
\end{equation}
Keep the same velocity smoothness, approximation, and polynomial growth
assumptions. Then (\ref{fm_expanding_holder_rate}) holds, with the same
exponents $D,q$, for the integrated estimator and the estimator based on
(\ref{fm_importance_objective}), uniformly in deterministic $M\geq1$.
The constants may also depend on $R_\varrho,K_\varrho$.
The analogous statement holds for Theorem \ref{thm_fm_intrinsic_unbounded},
using its response-tail assumption integrated against $\varrho(t)\,\mathrm dt$.
\end{corollary}

\begin{proof}[Proof of Corollary \ref{cor_fm_importance_holder}]
Let $T\sim\varrho$ independently of $(X,Y_0,Y_1)$ and set $Z=V_T^\varrho$, as in the preceding proof.
Use the original velocity approximants and their global output bound $B$.
Inside $K_R$, the contribution to $\mathcal E_w$ is at most
$d\delta^2\int_0^1w(t)\,\mathrm dt$. Outside, conditional Jensen and the
transformation give
\[
 \mathcal T_R(B)
 \leq2\mathbb E\big[(\|Z\|^2+dR_\varrho B^2)
              \mathbbm1_{\{W_T>R\}}\big]
 \leq C_\tau d\left\{K_\varrho^2e^{-(R/K_Q)^\nu/2}
                     +R_\varrho B^2e^{-(R/K_Q)^\nu}\right\}.
\]
The last step uses the transformed-label fourth moment and
(\ref{fm_importance_input_tail}), without requiring independence between
$Z$ and $W_T$. Thus the original expanding radii give
$\mathcal A_n\leq C\delta_n^2+Cn^{-2}$.
Equation (\ref{fm_importance_class_bounds}) controls the transformed output
and entropy using the same velocity networks. Multiplying the covering
radius by the fixed constant $1/\sqrt{R_\varrho}$ changes only constants in
the entropy bound. Hence
\[
 H_{n,\varrho}(\eta_n)
 \leq C\delta_n^{-D/\beta}\log^{3+\rho/\nu}(2n),\qquad
 U_{n,\varrho}^2\leq C\log^{2\max\{h/\nu,1/\tau\}}(2n)
\]
for a fixed positive multiple $\eta_n$ of $n^{-2}$. Proposition
\ref{prop_fm_importance_oracle} and the same bias--variance balance prove the
claim. For the intrinsic result, use the chartwise approximants, the
$\varrho$-averaged response-tail bound, and the same estimate outside the
expanding response box. The proof is identical with $D_{\mathcal M}$ and
$\rho_{\mathcal M}$ in place of $D$ and $\rho$.
\end{proof}

\subsection{What auxiliary replication reduces}
\label{app_replication_variance}

\begin{proposition}[Replication variance]
\label{prop_replication_variance}
Fix a candidate $\boldsymbol f$ and write its pointwise weighted excess loss as $h_{\boldsymbol f}(O,A,T)$, as in the proof of Proposition \ref{prop_fm_simulated_oracle}. Suppose it has finite second moment, and put $g_{\boldsymbol f}(O)=\mathbb E[h_{\boldsymbol f}\mid O]$. For conditionally independent and identically distributed auxiliary draws given $O$ within each observation block, define
\[
 \sigma_{\boldsymbol f,M}^2=\operatorname{Var}(g_{\boldsymbol f}(O))
       +M^{-1}\mathbb E\operatorname{Var}(h_{\boldsymbol f}\mid O).
\]
Writing $\overline h_{\boldsymbol f,i}=M^{-1}\sum_{j=1}^M h_{\boldsymbol f}(O_i,A_{ij},T_{ij})$, each block average has variance exactly $\sigma_{\boldsymbol f,M}^2$. For $n$ independent and identically distributed observation blocks,
\[
 \operatorname{Var}\!\left(\frac1n\sum_{i=1}^n\overline h_{\boldsymbol f,i}\right)
 =\frac{\sigma_{\boldsymbol f,M}^2}{n}.
\]
\end{proposition}

\begin{proof}
Conditional on $O$, the average of $M$ independent and identically distributed draws has mean $g_{\boldsymbol f}(O)$ and variance $M^{-1}\operatorname{Var}(h_{\boldsymbol f}\mid O)$. The law of total variance proves the block identity; independence across observation blocks gives the displayed variance of the empirical average.
\end{proof}


\subsection{Statistical interpretation of conditional-mean prediction}
\label{sub_fm_denoising_statistics}

Retain the assumptions of Proposition \ref{prop_conditional_mean_equivalence}. For a nonempty deterministic predictor class $\mathcal M_n$, define
\[
 \mathcal F_n^{\mathrm{mean}}
 =\{\boldsymbol f_m:m\in\mathcal M_n\},\qquad
 \boldsymbol f_m(x,y,t)=\alpha(t)y+\kappa(t)m(x,y,t).
\]
The coefficients are those of (\ref{denoising_schedule_coefficients}); on exceptional times choose the same representative for every candidate.
Under the assumptions of Subsection \ref{sub_fm_denoising}, use the deterministic class $\mathcal M_n=\{m_{\boldsymbol\theta}:\boldsymbol\theta\in\Theta_n\}$ and the induced fields $\boldsymbol v_{\boldsymbol\theta}=\boldsymbol f_{m_{\boldsymbol\theta}}$. Equation (\ref{denoising_sample_identity}) then rewrites the same empirical objective exactly as
\begin{equation}
\label{denoising_empirical_loss}
 \widehat{\mathcal L}_{n,w}(\boldsymbol\theta)
 =\frac1n\sum_{i=1}^n\int_0^1 w(t)\kappa(t)^2
  \mathbb E_Z\!\left[\|\mathsf Y_i-m_{\boldsymbol\theta}
      (X_i,a(t)Z+b(t)\mathsf Y_i,t)\|^2\mid S_n\right]\,\mathrm{d}t.
\end{equation}
The label is $\mathsf Y_i$. This identity preserves approximate minimizers and their tolerance over the induced field class, and holds termwise for fixed simulated losses.

\begin{proposition}[Statistical transfer for conditional-mean estimators]
\label{prop_mean_statistical_transfer}
Let $\widehat m_n$ be a measurable approximate minimizer of (\ref{denoising_empirical_loss}) or its fixed simulated version, to tolerance $\varepsilon_{\mathrm{opt}}$. Assume simultaneous finite losses on a common probability-one event and measurable suprema. Then $\widehat{\boldsymbol v}_n^{\mathrm{mean}}=\boldsymbol f_{\widehat m_n}$ satisfies the corresponding velocity-minimization condition with the same tolerance, and
\begin{align}
 \mathcal E_w(\widehat{\boldsymbol v}_n^{\mathrm{mean}})
 &=\int_0^1w\kappa^2\mathbb E\|\widehat m_n(X,Y_t,t)-m_1(X,Y_t,t)\|^2\,\mathrm dt,
 \label{fm_mean_statistical_risk}\\
 \mathcal A_n^{\mathrm{mean}}
 &:=\inf_{m\in\mathcal M_n}\int_0^1w\kappa^2\mathbb E\|m(X,Y_t,t)-m_1(X,Y_t,t)\|^2\,\mathrm dt.
 \label{fm_mean_approximation}
\end{align}
The fitted-field expectation uses a fresh population draw conditional on $\mathcal G_n$. If the induced class satisfies the hypotheses of Theorem \ref{thm_fm_global} or \ref{thm_fm_tail_oracle}, the respective bounds hold with approximation error $\mathcal A_n^{\mathrm{mean}}$ and complexity measured on $\mathcal F_n^{\mathrm{mean}}$. Proposition \ref{prop_fm_simulated_oracle} gives the same bounds for fixed simulation with every deterministic $M\geq1$, uniformly in $M$. In particular, these applications require the induced velocity output bound and the relevant pseudo-dimension or global entropy bound, not merely corresponding bounds for $m$.
\end{proposition}
\begin{proof}
The pointwise identity (\ref{denoising_sample_identity}) equates the objectives, including each simulated term. The excess-risk identity then gives (\ref{fm_mean_statistical_risk}); apply the stated oracle inequalities to the induced class.
\end{proof}

More generally, when $\kappa(t)\ne0$ almost everywhere, the construction
$m_{\boldsymbol f}=(\boldsymbol f-\alpha y)/\kappa$ gives the same induced
class on those times. Fitting either class with its corresponding weight
therefore gives the same estimator and tolerance. This is a parameterization
of an existing velocity class: it transfers its statistical and flow
properties, without establishing properties absent from that class. Section
\ref{sub_shape_mixture} constructs a conditional-mean class from known model
structure and verifies the needed generation conditions throughout the class.

For two predictors, the known linear term cancels:
\[
 \boldsymbol f_m-\boldsymbol f_{\widetilde m}
       =\kappa(t)(m-\widetilde m).
\]
Thus velocity approximation is measured by the weighted error in (\ref{fm_mean_approximation}), and velocity covering numbers are the covering numbers of $\mathcal M_n$ for the pseudometric
\[
 d_{\kappa,\mathcal U}(m,\widetilde m)
 :=\max_{1\leq j\leq d}\sup_{(x,y,t)\in\mathcal U}
       |\kappa(t)|\,|m_j(x,y,t)-\widetilde m_j(x,y,t)|.
\]
Here $\mathcal U$ is a domain on which the coefficients are defined; duplicate induced fields are identified. Distances may be infinite unless the class has suitable endpoint cancellation or envelope control. If $|\kappa|\leq K_\kappa$ there, with $0<K_\kappa<\infty$, then
\[
 N(\varepsilon,\mathcal F_n^{\mathrm{mean}},\|\cdot\|_{\infty,\mathcal U})
 \leq N(\varepsilon/K_\kappa,\mathcal M_n,\|\cdot\|_{\infty,\mathcal U}).
\]
A finite $K_\kappa$ need not exist on the full time interval. If $\int_0^1w\kappa^2=\infty$, uniform predictor accuracy alone does not give a finite velocity-risk bound; endpoint decay or cancellation must control the weighted error. Truncating to $[0,1-\epsilon]$ bounds the coefficients for linear and F\"ollmer schedules. Proposition \ref{prop_generation_early_stopping} then separates Wasserstein error at the stopping time from the remaining error to the terminal target. It does not assert an analogous KL bound.
\section{Supplement to Section \ref{sec_fm_intrinsic}}
\label{app_section5}

\subsection{Proofs of intrinsic approximation and velocity rates}
\label{app_fm_intrinsic}

Use the representative $\overline{\boldsymbol v}_R$ and chartwise extensions of Assumption \ref{ass_intrinsic_support_smoothness}(b). The partition supports lie compactly inside their charts and extension rectangles; only the response rectangles expand with $R$.

\begin{proof}[Proof of Lemma \ref{lem_fm_intrinsic_approx}]
Let $\pi_1,\ldots,\pi_J$ be the fixed partition of unity. With $h_{\ell,j}$ denoting the assumed H\"older extension in chart $\ell$, the velocity field on $\mathcal Q_R$ can be written as
\[
 \overline v_{R,j}(x,y,t)=\sum_{\ell=1}^J
       \pi_\ell(x)h_{\ell,j}(\psi_\ell(x),y,t),\qquad x\in\mathcal M.
\]
Set each summand to zero outside its chart. Choose a smooth cutoff $\chi_\ell$ supported in $U_\ell$ and equal to one near $\operatorname{supp}\pi_\ell$. Extend $\chi_\ell\psi_\ell$ by zero on $\mathcal M$, compose it and $\pi_\ell$ with a smooth tubular retraction, and multiply by an ambient cutoff supported in the tube and equal to one near $\mathcal M$. Zero extension gives smooth ambient maps $\Psi_\ell,\Pi_\ell$, with $\Psi_\ell=\psi_\ell$ on $\operatorname{supp}\pi_\ell$ and $\Pi_\ell=\pi_\ell$ on $\mathcal M$. Their fixed-order derivative bounds are independent of $n,R$.

Clip coordinate approximants to their extension rectangles, local-function approximants to $[-F_R,F_R]$ with $F_R=\max\{1,H_R\}$, and partition approximants to $[0,1]$. These projections preserve accuracy at the relevant true values.

ReLU approximation of each $\beta$-H\"older $h_{\ell,j}$ in $D_{\mathcal M}$ variables gives error $O(\delta)$, size $O(\delta^{-D_{\mathcal M}/\beta}\log(2/\delta))$, and depth $O(\log(2/\delta))$. Use $s=\min\{\beta,1\}$ only for chart-coordinate perturbations, retaining $\beta$ in this rate. Approximate coordinates to $O(\delta^{1/s})$ and partitions to $O(\delta)$ using a fixed smoothness order
\[
 q_{\mathrm{geo}}>\frac{k\beta}{sD_{\mathcal M}}.
\]
Smooth ambient extensions in $k$ variables then cost $O(\delta^{-k/(q_{\mathrm{geo}}s)}\log(2/\delta))$ parameters per coordinate map and no more per partition function. The chosen $q_{\mathrm{geo}}$, unrelated to $r$ in $\beta=r+\theta$, keeps these costs within the intrinsic bound. Depths are logarithmic and parameter magnitudes polynomial in $\delta^{-1}$.

Let $\widetilde\psi_\ell,\widetilde\pi_\ell,\widetilde h_{\ell,j}$ be the clipped approximants with tolerances $\epsilon_\psi,\epsilon_\pi,\epsilon_h$, measured in the coordinatewise maximum norm. Before clipping, the geometric approximations are uniform on the ambient box. Let $L_R$ bound the local $s$-H\"older moduli. Use
\[
 \widetilde\pi_\ell\widetilde h_{\ell,j}
       -\pi_\ell h_{\ell,j}
 =(\widetilde\pi_\ell-\pi_\ell)\widetilde h_{\ell,j}
       +\pi_\ell(\widetilde h_{\ell,j}-h_{\ell,j}),
\]
at the approximate and true coordinates. Only active charts enter the second term. Since $\pi_\ell\geq0$ and $\sum_\ell\pi_\ell=1$, multiplication error $\epsilon_\times$ per chart gives total error at most
\begin{equation}
\label{fm_intrinsic_assembly_error}
 JF_R\epsilon_\pi+\epsilon_h+L_R\epsilon_\psi^s
       +J\epsilon_\times
 \leq C_R(\epsilon_\pi+\epsilon_h+\epsilon_\psi^s+\epsilon_\times).
\end{equation}
Outside a partition support the first term controls leakage because the local approximant remains bounded. Choose explicitly
\[
 \epsilon_\pi=\frac{\delta}{4JF_R},\qquad
 \epsilon_h=\frac{\delta}{4},\qquad
 \epsilon_\psi=\left(\frac{\delta}{4\max\{1,L_R\}}\right)^{1/s},\qquad
 \epsilon_\times=\frac{\delta}{4J}.
\]
Each term in (\ref{fm_intrinsic_assembly_error}) is at most $\delta/4$. ReLU multiplication on $[0,1]\times[-F_R,F_R]$ has logarithmic size and depth. Summing charts and parallelizing coordinates gives error $\delta$ and the claimed complexity; passing response/time inputs and synchronizing depths adds only $O(\log(2/\delta))$ parameters. Input clipping is the identity on $\mathcal Q_R$, and output clipping preserves accuracy. The constants depend on $R$; normalization below controls their growth.
\end{proof}

\paragraph*{An explicit intrinsic approximation-growth exponent}
\label{app_intrinsic_growth_construction}
Suppose the chartwise radii satisfy $H_R\leq C(1+R)^h$. Define
\[
 \boldsymbol g_R(x,z,t)=\frac{\overline{\boldsymbol v}_R(x,Rz,t)}{A_R},
 \qquad A_R=C_1(1+R)^{h+\beta}\geq1,
 \qquad (x,z,t)\in\mathcal Q_1.
\]
Response rescaling increases chartwise H\"older norms by at most $C(1+R)^\beta$. Choose $C_1$ so the normalized extensions have norm at most one on fixed rectangles. Lemma \ref{lem_fm_intrinsic_approx} at tolerance $\delta/A_R$ then has constants independent of $R$. Compose with $z=y/R$, multiply the output by $A_R$, and clip inputs and outputs without affecting accuracy on $\mathcal Q_R$. This gives
\[
 S_{R,\delta}\leq C(1+R)^{D_{\mathcal M}(1+h/\beta)}
       \delta^{-D_{\mathcal M}/\beta}
       \log\!\left(\frac{2(1+R)}{\delta}\right),
 \qquad L_{R,\delta}\leq C\log\!\left(\frac{2(1+R)}{\delta}\right).
\]
The fixed-domain bounds and rescaling give polynomial width and parameter magnitudes in $(1+R)/\delta$, proving (\ref{fm_intrinsic_expanding_approx}) with (\ref{fm_intrinsic_explicit_growth}). Keeping the logarithm avoids an extra power of $1+R$. Normalization controls all component tolerances and multiplication bounds, without assuming uniform fixed-$R$ constants.

\subsubsection{Unbounded-response rates}
\begin{proof}[Proof of Theorem \ref{thm_fm_intrinsic_unbounded}]
Since $0<\delta_n\leq1/4$, use the intrinsic approximant on $\mathcal Q_{R_n}$ and the global output bound outside it. The representative agrees with $\boldsymbol v^*$ under the restricted $Q_w$ law. As $X\in\mathcal M$ almost surely, the complement is $\{\|Y_t\|_\infty>R_n\}$. Conditional Jensen and time-averaged Cauchy--Schwarz give
\begin{align*}
 \mathcal A_n
 &\leq d\overline w\delta_n^2
 +2\int_0^1 w(t)\mathbb E\big[\{\|V_t\|^2+dB_n^2\}
                      \mathbbm1_{\{\|Y_t\|_\infty>R_n\}}\big]\,\mathrm{d}t\\
 &\leq d\overline w\delta_n^2
 +C\overline w d\left\{K^2e^{-(R_n/K_Y)^\nu/2}
                            +B_n^2e^{-(R_n/K_Y)^\nu}\right\}.
\end{align*}
For large enough $c$ in $R_n$, the tail term is $O(n^{-2})$, using the integrated fourth moment from (\ref{fm_target_tail}), without independence of $Y_t,V_t$.

Choose a fixed ambient architecture accommodating the quantitative approximants, with all admissible sparsity patterns and the prescribed depth, width, and parameter bounds. Include input/output clipping in the complexity counts. This class depends only on the prescribed bounds and geometry, not the unknown velocity, and contains an approximant uniformly over the smoothness ball. Since $\log(2(1+R_n)/\delta_n)=O(\log(2n))$,
\[
 s_n\leq C\delta_n^{-D_{\mathcal M}/\beta}\log^{1+\rho_{\mathcal M}/\nu}(2n),\qquad L_n=O(\log n),
\]
with polynomial width $W_n$ and parameter bound $\Gamma_n$, hence $N_{\mathrm{par},n}\leq CL_n(W_n+1)^2\leq n^C$. Input clipping reduces the global metric to the clipped box. Lemma \ref{lem_fm_parameter_entropy} on $K_{\max\{R_X,R_n\}}$ gives support-selection cost $O(s_n\log(2n))$ and parameter-cover cost $O(s_n\log^2(2n))$. Thus, for $\eta_n=\min\{1,K\}n^{-2}$,
\[
 H_n^\infty(\eta_n)
 \leq C s_n\log^2(2n)
 \leq C\delta_n^{-D_{\mathcal M}/\beta}\log^{3+\rho_{\mathcal M}/\nu}(2n).
\]
Finally, $U_n^2\leq C\log^{2\max\{h/\nu,1/\tau\}}(2n)$. Substitution into (\ref{fm_tail_oracle_mean}) gives, up to smaller terms,
\[
 C\{\delta_n^2+\delta_n^{-D_{\mathcal M}/\beta}\log^{q_{\mathcal M}}(2n)/n\}
 +2\varepsilon_{\mathrm{opt}}.
\]
Balancing with $\delta_n(D_{\mathcal M},q_{\mathcal M})$ proves (\ref{fm_intrinsic_unbounded_rate}); enlarge $C$ for capped cases. Proposition \ref{prop_fm_simulated_oracle}(a) gives the same result for (\ref{fm_simulated_estimator}), uniformly in deterministic $M\geq1$.
\end{proof}

\subsection{Intrinsic geometry and conditional-mean prediction}
\label{sub_intrinsic_mean_prediction}

Write $g$ for a conditional-mean predictor, 
 and set $\boldsymbol f_g=\alpha(t)y+\kappa(t)g(x,y,t)$. Proposition \ref{prop_mean_statistical_transfer} applies without a covariate density.

\begin{corollary}[Intrinsic rate for an induced conditional-mean class]
\label{cor_intrinsic_mean_transfer}
Retain the model, moment, and tail assumptions of Theorem \ref{thm_fm_intrinsic_unbounded}, and the assumptions of Proposition \ref{prop_conditional_mean_equivalence}. Use the sequences $R_n,B_n,\delta_n$ and exponent $q_{\mathcal M}$ of that theorem. Let $\mathcal H_n^{\mathrm{mean}}$ be a nonempty deterministic class of conditional-mean predictors and set
\[
 \mathcal F_n^{\mathrm{mean}}=\{\boldsymbol f_g:g\in\mathcal H_n^{\mathrm{mean}}\}.
\]
Assume the measurability and common-event loss-finiteness conditions of Proposition \ref{prop_mean_statistical_transfer}, the global output bound $B_n$ for this induced class, and
\begin{align}
 \mathcal A_n^{\mathrm{mean}}
 &\leq C\delta_n^2+Cn^{-2},\label{fm_intrinsic_mean_approx}\\
 \log N(\eta_n,\mathcal F_n^{\mathrm{mean}},\|\cdot\|_\infty)
 &\leq C\delta_n^{-D_{\mathcal M}/\beta}
             \log^{3+\rho_{\mathcal M}/\nu}(2n),
 \qquad \eta_n=\min\{1,K\}n^{-2}.
 \label{fm_intrinsic_mean_entropy}
\end{align}
Here $\mathcal A_n^{\mathrm{mean}}$ is the schedule-weighted approximation error (\ref{fm_mean_approximation}), and $K$ is the velocity-tail scale in (\ref{fm_target_tail}). Let $\widehat g_n\in\mathcal H_n^{\mathrm{mean}}$ be a measurable approximate minimizer, to tolerance $\varepsilon_{\mathrm{opt}}$, of (\ref{denoising_empirical_loss}) or its fixed simulated version with any deterministic $M\geq1$, and define $\widehat{\boldsymbol v}_n^{\mathrm{mean}}=\boldsymbol f_{\widehat g_n}$. Bound (\ref{fm_intrinsic_unbounded_rate}) holds with $\widehat{\boldsymbol v}_n$ replaced by $\widehat{\boldsymbol v}_n^{\mathrm{mean}}$. The expectation includes all fitting randomness, and the constants are independent of $M$.
\end{corollary}
\begin{proof}
Apply the exponential-tail expectation bound through Proposition \ref{prop_mean_statistical_transfer}. The specified output bound gives $U_n^2\leq C\log^{2\max\{h/\nu,1/\tau\}}(2n)$. Substitution of (\ref{fm_intrinsic_mean_approx})--(\ref{fm_intrinsic_mean_entropy}) yields
\[
 C\left\{\delta_n^2+
    \delta_n^{-D_{\mathcal M}/\beta}\log^{q_{\mathcal M}}(2n)/n\right\}
 +2\varepsilon_{\mathrm{opt}},
\]
up to smaller terms. The stated choice of $\delta_n$ balances them; enlarging $C$ covers the capped cases. The same proposition supplies the fixed-simulation conclusion.
\end{proof}

For the linear schedule, apply (\ref{fm_mean_residual_construction}) to the velocity classes of Theorem \ref{thm_fm_intrinsic_unbounded}. This supplies a concrete $\mathcal H_n^{\mathrm{mean}}$ satisfying (\ref{fm_intrinsic_mean_approx})--(\ref{fm_intrinsic_mean_entropy}) and the output bound: its induced class is exactly the original velocity class. Other predictor classes require their own verification. Covariate geometry replaces $k$ by $m$; reducing response and time complexity requires additional structure. Section \ref{sec_stable_generation} states the distribution-transfer conditions, which the mixture model in Section \ref{sub_shape_mixture} verifies jointly with estimation.
\section{Supplement to Section \ref{sec_stable_generation}}
\label{app_stable_generation}

\begin{proof}[Proof of Theorem \ref{thm_fm_distribution}]
Condition on an admissible fitting outcome and fix an admissible covariate $x$. Theorem \ref{pro_b} gives narrow continuity and the weak continuity equation. By the conditional flux estimate in Appendix \ref{app_csi_properties},
$\int_0^1\int\|\boldsymbol v_x^*(y,s)\|\,\mu_{s,x}(\mathrm dy)\,\mathrm ds<\infty$
for almost every $x$. Apply the superposition principle \citep[Remark 3.2 and Theorem 3.4]{stepanov2017three} to this Borel field and the Euclidean smooth compactly supported test functions. Its derivation on a test $\varphi$ is $\nabla\varphi^\top\boldsymbol v_x^*$, bounded by the local Lipschitz constant of the test times the integrable field norm. We obtain a probability measure on absolutely continuous paths $Z_s^*$ with marginals $\mu_{s,x}$ and derivative $\boldsymbol v_x^*(Z_s^*,s)$ almost everywhere. To recover the vector equation simultaneously, use the finitely many coordinate functions with compact cutoffs on balls of integer radii and then exhaust space. For a related flow-matching coupling see \citet[Theorem 8.2]{shikhman2026functional}.

Start the learned flow at $\widehat Z_0=Z_0^*$. This has the required Gaussian law, even if the conditional path given its starting point is random. Fix $t>0$ with $K_{n,w}(t)<\infty$. We may assume the right side of (\ref{fm_distribution_transfer}) is finite. By Tonelli, for almost every $x$ and almost every path,
\[
  \int_0^t w(s)\|e_n(x,Z_s^*,s)\|^2\,\mathrm ds<\infty.
\]
Since $\int_0^t w^{-1}\leq K_{n,w}(t)$, weighted Cauchy--Schwarz gives pathwise integrability of the error norm. The common exceptional set in Assumption \ref{ass_sec4_flow} allows its use along both paths. For $\Delta_s=\widehat Z_s-Z_s^*$, almost everywhere,
\[
 \dot\Delta_s=
  \boldsymbol f_n(x,\widehat Z_s,s)
  -\boldsymbol f_n(x,Z_s^*,s)+e_n(x,Z_s^*,s).
\]
By (\ref{fm_one_sided_lipschitz}) and Gronwall's inequality, using a regularization of the norm at zero if needed,
\[
 \|\Delta_t\|\leq\int_0^t
 \exp\left\{\int_s^t\ell_n(u)\,\mathrm{d}u\right\}
  \|e_n(x,Z_s^*,s)\|\,\mathrm{d}s.
\]
Weighted Cauchy--Schwarz bounds the square of the right-hand side by
\[
  K_{n,w}(t)\int_0^t w(s)\|e_n(x,Z_s^*,s)\|^2\,\mathrm{d}s.
\]
Averaging over this coupling at fixed $x$ bounds $W_2^2(\widehat\mu_{n,t,x},\mu_{t,x})$ by
\[
 K_{n,w}(t)\int_0^t w(s)\int\|e_n(x,y,s)\|^2\,\mu_{s,x}(\mathrm dy)\,\mathrm ds.
\]
Both sides are measurable in $x$ by the specified probability kernels. Integration over $P_X$ now proves (\ref{fm_distribution_transfer}) without a measurable choice of the path measures as $x$ varies. At $t=0$ both laws coincide.
\end{proof}

\subsection{A response Jacobian criterion for induced velocities}
\label{app_mean_check}
For a locally response-Lipschitz predictor, a sufficient condition for (\ref{fm_one_sided_lipschitz}) is
\[
 \operatorname{Sym}\!\left\{\alpha(t)I_d+
              \kappa(t)\nabla_y\widehat m_n(x,y,t)\right\}
 \preceq\ell_n(t)I_d,
 \qquad \operatorname{Sym}(A)=(A+A^\top)/2,
\]
for almost every $y,t$ and admissible $x$, with the deterministic integrable bound of Assumption \ref{ass_sec4_flow}. For fixed admissible $x,t$, mollification in $y$ preserves the weak symmetric-Jacobian bound. Integration along segments followed by local uniform convergence gives (\ref{fm_one_sided_lipschitz}) for all $y,z$.
\subsection{KL transfer and sufficient response regularity}
\label{app_generation_kl}

\begin{proof}[Proof of Example \ref{ex_kl_oscillations}]
The trigonometric schedules give $a^2+b^2=1$ and $a\dot a+b\dot b=0$, so $Y_t\sim N(0,1)$ and $v^*=0$. Thus $\mathcal E_1(f_N)=\mathbb E[\sin^2(NY)]/N^2=(1-e^{-2N^2})/(2N^2)$ for $Y\sim N(0,1)$. Let $\Phi_N$ be the time-one flow of $f_N$ and $\Psi_N=\Phi_N^{-1}$. Since $|f_N|\leq N^{-1}$,
\[
 |\Phi_N(y)-y|\leq N^{-1},\qquad
 |\Psi_N(y)-y|\leq N^{-1},
\]
and the coupling $(Y,\Phi_N(Y))$ proves the Wasserstein bound. Solving $\dot\theta=\sin\theta$ on each interval between equilibria and extending by continuity gives
\[
 \Phi_N'(z)=\frac1{\cosh(1)-\sinh(1)\cos(Nz)},\qquad
 \Psi_N'(y)=\frac1{\cosh(1)+\sinh(1)\cos(Ny)}.
\]
At times $\pm a$ the same expressions hold with the arguments of both hyperbolic functions replaced by $a$. Consequently $q_N(y)=\phi_1(\Psi_N(y))\Psi_N'(y)$, and change of variables yields
\begin{align*}
 \mathrm{KL}(\phi_1\|q_N)
 &=\mathbb E\left[\frac{\Psi_N(Y)^2-Y^2}{2}
       +\log\{\cosh(1)+\sinh(1)\cos(NY)\}\right],\\
 \mathrm{KL}(q_N\|\phi_1)
 &=\mathbb E\left[\frac{\Phi_N(Y)^2-Y^2}{2}
       +\log\{\cosh(1)-\sinh(1)\cos(NY)\}\right].
\end{align*}
The quadratic differences converge to zero in $L^1$, since their absolute expectations are at most $N^{-1}\mathbb E|Y|+(2N^2)^{-1}$. For a smooth $2\pi$-periodic function $h$, its absolutely convergent Fourier series and $\mathbb E e^{ikNY}=e^{-k^2N^2/2}$ imply that $\mathbb Eh(NY)$ tends to the average of $h$. The two logarithms have the same average. With $r=\tanh(1/2)<1$,
\[
 \cosh(1)+\sinh(1)\cos\theta
 =\cosh^2(1/2)|1+r e^{i\theta}|^2.
\]
The power series of $\log(1+r e^{i\theta})$ has zero average; hence the common average is $2\log\cosh(1/2)$. This proves (\ref{fm_kl_oscillatory_limit}). Finally $f_N''(y)=-N\sin(Ny)$.
\end{proof}

\begin{proof}[Proof of Proposition \ref{prop_conditional_kl}]
Condition on an admissible fitting outcome and fix $x$ outside its exceptional null set. Suppress $x$ and write $v=\boldsymbol v_x^*$, $f=\boldsymbol f_{n,x}$, $p=p_{t,x}$, and $q=q_{t,x}$. Differentiation and integration by parts give
\begin{align*}
 \frac{\mathrm d}{\mathrm dt}\int p\log(p/q)
 &=\int (\partial_t p)\log(p/q)-\int(p/q)\partial_t q\\
 &=\int p\,v^\top\nabla\log(p/q)
    -\int q\,f^\top\nabla(p/q)\\
 &=\int p\,(f-v)^\top(\nabla\log q-\nabla\log p).
\end{align*}
The initial relative entropy is zero. Integrating in time and averaging over $X$ gives (\ref{fm_kl_identity}); weighted Cauchy--Schwarz gives absolute integrability and (\ref{fm_kl_transfer}). Applying Cauchy--Schwarz over fitting proves (\ref{fm_kl_mean_transfer}). Interchanging $p,q$ gives the reverse identity with the same product $(f-v)^\top(\nabla\log q-\nabla\log p)$ integrated under $q$. If $q\leq Ap$, both its weighted velocity factor and reciprocal-weight Fisher factor are at most $A$ times the corresponding factor under $p$, proving (\ref{fm_kl_reverse_transfer}).
\end{proof}

\begin{proof}[Proof of Proposition \ref{prop_kl_response_regularity}]
Fix $x$ and fitting, and let $\Psi^g_{t,s}(y)$ denote the state at time $s$ of the flow of $g$ whose state at time $t$ is $y$. Global Lipschitz continuity and linear growth give unique full-interval forward and backward flows, twice differentiable in response, with
\[
 \|\Psi^g_{t,s}(y)\|\leq e^L(\|y\|+B),\qquad
 \|D_y\Psi^g_{t,s}(y)\|_{\mathrm{op}}\leq e^L.
\]
For the density $\rho^g_{t,x}$ generated from $\phi_d$, change of variables gives
\begin{equation}
\label{eq_inverse_log}
 \log\rho^g_{t,x}(y)
 =\log\phi_d(\Psi^g_{t,0}(y))
 -\int_0^t\operatorname{div}_y g(\Psi^g_{t,s}(y),s)\,\mathrm ds.
\end{equation}
The time derivative of the log determinant of the forward flow is $\operatorname{div}_y g$ along the trajectory. Thus (\ref{eq_inverse_log}) needs only continuous first response derivatives and remains valid under Theorem \ref{thm_kl_sharp}. For the score calculation below we use the stronger assumptions of Proposition \ref{prop_kl_response_regularity}.
Differentiating and using $\nabla\log\phi_d(z)=-z$ yields
\begin{align*}
 \nabla_y\log\rho^g_{t,x}(y)
 &=-D_y\Psi^g_{t,0}(y)^\top\Psi^g_{t,0}(y)\\
 &\quad-\int_0^tD_y\Psi^g_{t,s}(y)^\top
     \nabla_y\operatorname{div}_y g(\Psi^g_{t,s}(y),s)\,\mathrm ds,\\
 \|\nabla_y\log\rho^g_{t,x}(y)\|
 &\leq e^{2L}(\|y\|+B)+e^L H.
\end{align*}
Both flows have second moments bounded uniformly by $C(d,B,L)$. Applying the score bound to both fields and integrating under $p$ proves $\mathcal J_{n,1/w}\leq CI_w$.

These assumptions also justify the entropy identities in both directions. Since $|\operatorname{div}_y g|\leq dL$ and the forward and inverse maps satisfy uniform linear-growth bounds, the density formula implies
\[
 |\log\rho^g_{t,x}(y)|\leq C(1+\|y\|^2),\qquad
 \rho^g_{t,x}(y)\leq C\exp(-c\|y\|^2).
\]
The continuity equation and score bound imply $|\partial_t\log\rho^g_{t,x}(y)|\leq C(1+\|y\|^2)$. These estimates justify entropy differentiation and integration by parts with smooth cutoffs in both directions.

At time one take any coupling $U\sim p,V\sim q$ of the two terminal densities for fixed $x$. For $H=\log(p/q)$ the score bound gives
\[
 J(p,q)=\mathbb E[H(U)-H(V)]
 \leq C\mathbb E[(1+\|U\|+\|V\|)\|U-V\|].
\]
Cauchy--Schwarz, the moment bounds and an optimal coupling give $J(p,q)\leq C W_2(p,q)$, as in \citet[Proposition 1]{polyanskiy2016wasserstein}. Average over $X$ and apply Theorem \ref{thm_fm_distribution} with $\ell_n=L$. Jensen's inequality gives the fitting expectation version.
\end{proof}

\subsection{Approximation and regularity of the finite spline class}
\label{app_smooth_class}
\begin{proof}[Proof of Corollary \ref{cor_smooth_class}]
Use the notation of Section \ref{sub_smooth_class}. Define $\chi_R$ by odd reflection, the identity on $[0,R]$, the value $R+u-u^3+u^4/2$ at $R+u$ for $0\leq u\leq1$, and the constant $R+1/2$ thereafter. Its first two derivatives match at the joins and are uniformly bounded.

\paragraph*{Coefficient control.}
Write $\widetilde c_j=\lambda(A(c))c_j$. The bound on $B_n^+$ places $A(c)$ within the interpolation interval. For $a=2^k u$ with $1\leq u\leq2$ we have $a\lambda(a)=u(3-u)/2\in[1,9/8]$. Thus $0<\lambda\leq1$ and
\[
 \|\widetilde c_0\|_\infty\leq9b_0/8,\quad
 \|\Delta_i\widetilde c_j\|_\infty\leq9b_1h/8,\quad
 \|\Delta_i\Delta_k\widetilde c_j\|_\infty\leq9b_2h^2/8 .
\]
The common multiplier is essential for the difference bounds.

\paragraph*{Spline identities and smoothness.}
For $m=1,2,3$ let $B_m$ be the $(m+1)$-fold convolution of the indicator of $[-1/2,1/2]$ with itself. The translates of $B_m$ are nonnegative and satisfy
\[
 \sum_{j\in\mathbb Z}B_m(u-j)=1,\qquad
 \sum_{j\in\mathbb Z}jB_m(u-j)=u.
\]
Both identities follow first for the linear hat $B_1$ and then by convolution with the centered unit box. For $m\geq2$,
$B_m'(u)=B_{m-1}(u+1/2)-B_{m-1}(u-1/2)$
\citep{deboor1993basic}. As $2h\leq1$, every contributing node after saturation lies strictly inside the enlarged cube. One may therefore use the full lattice identities in a neighborhood of each evaluation point.

Before composition with $\chi_R$, shifting indices converts a partial derivative into a convex average of $\Delta_i\widetilde c_j/h$ with shifted quadratic splines in coordinate $i$. A second derivative similarly averages $\Delta_i\Delta_k\widetilde c_j/h^2$, using linear splines if $i=k$ and two quadratic splines otherwise. The chain rule gives uniform derivative bounds after composition. At the origin each contributing node is at most $2d$ lattice steps from zero, so the origin and first-difference bounds suffice there. All derivatives through order two in $y$ are continuous in $(y,t)$ since the coefficients are continuous in $t$. The output bound $B_n^+$ follows from the convex average.

\paragraph*{Approximation.}
Let $B_*,L_*,H_*$ bound the absolute coordinate values at zero and the first and second response partials of the enlarged representative $\bar v$. Choose $b_0=B_*+1$, $b_1=L_*+2$, $b_2=H_*+4$. For an approximant within $\delta$ of $\bar v$, the three unnormalized quantities in (\ref{eq_spline_scale}) are at most
\[
 B_*+\delta,\qquad L_* h+2\delta,\qquad H_*h^2+4\delta ,
\]
by integration of the partial derivatives along grid segments. Since $\delta=h^2$, $A(c)=1$ and $\widetilde c=c$. On the original box, saturation is the identity. The spline average of the nodal errors is at most $\delta$ per coordinate. Affine reproduction cancels the first-order Taylor term of $\bar v$ and all active nodes are within $2h$ in maximum norm. Thus the approximation error is at most $\delta+C_dH_*h^2$. The restriction of the enlarged representative agrees with the target almost everywhere on the smaller box. This argument applies throughout the enlarged clipped covariate box, or on $\mathcal M$ in the intrinsic case. Enlarging $R_n$ by two changes only constants in the bounds for size and output. The tail estimate still uses the original radius.

\paragraph*{Realization and entropy.}
Maxima, absolute values and the continuous piecewise linear $\lambda$ use ReLU operations. Squared ReLU implements $z^2=(z_+)^2+((-z)_+)^2$ and hence exact multiplication by polarization. The saturation is piecewise polynomial and $B_3$ is a linear combination of shifted truncated cubes, so both admit finite implementations with these operations. For related spline constructions see \citet{belomestny2023simultaneous}.

Two base networks at global uniform distance $\eta$ have values of $A(c)$ within $C\eta/h^2$. Since $\lambda$ is $1$-Lipschitz, the output distance in (\ref{eq_smoothed_class}) is at most $(1+CB_n^+/h^2)\eta$. To cover the output at radius $\eta_n$, cover the base class at $\eta_n/(1+CB_n^+/h^2)$. The inverse of this radius grows at most polynomially in $n$. Lemma \ref{lem_fm_parameter_entropy} therefore gives the same entropy order as in Appendices \ref{app_fm_tail_rates} and \ref{app_fm_intrinsic}. Compactness and parameter continuity give measurable minimizers as in Appendix \ref{app_empirical_minimizers}. Theorem \ref{thm_fm_tail_oracle} and Proposition \ref{prop_fm_simulated_oracle} give the velocity bound, and Theorem \ref{thm_fm_distribution} and Proposition \ref{prop_kl_response_regularity} give the two distribution bounds.
\end{proof}

\paragraph*{Importance sampling for both constructions.}
Under Corollary \ref{cor_fm_importance_holder}, perform (\ref{eq_grid_class}) or (\ref{eq_smoothed_class}) on the original fields before multiplying by $\sqrt{r_\varrho}$. The multiplier increases the required covering precision by at most the fixed factor $\max\{1,\sqrt{R_\varrho}\}$. The approximation bounds on the box still contribute $O(\delta_n^2)$ to weighted risk. Use the transformed tail estimate of Appendix \ref{app_fm_importance_time} outside the box and apply Proposition \ref{prop_fm_importance_oracle}. The ODE uses the original fitted field, so the response bounds and distribution comparisons are unchanged.

\subsection{Numerical sampling}
\label{app_distribution_consequences}
Retain Assumption \ref{ass_sec4_flow} with finite deterministic $K_{n,w}(1)$. Couple a measurable solver output $\widehat Z^\Delta_{1,x}$ to the exact fitted flow using the same fresh reference, independent of $(\mathcal G_n,X)$. Let $\widehat\mu^\Delta_{n,1,x}$ include any solver randomness and set
\[
 \mathcal N_{n,\Delta}:=\mathbb E\mathbb E_{X,Y_0,\mathrm{sol}}
       \|\widehat Z^\Delta_{1,X}-\widehat Z_{1,X}\|^2.
\]
The inner expectation conditions on fitting randomness. If this error is finite, the Wasserstein triangle inequality, Minkowski's inequality, and Theorem \ref{thm_fm_distribution} give
\begin{equation}
\label{fm_distribution_numerical_root}
 \left\{\mathbb E\mathbb E_X
 W_2^2(\widehat\mu^\Delta_{n,1,X},\mu_{1,X})\right\}^{1/2}
 \leq\left\{K_{n,w}(1)\mathbb E\mathcal E_w(\boldsymbol f_n)\right\}^{1/2}
       +\mathcal N_{n,\Delta}^{1/2}.
\end{equation}
For the two fitted classes, randomized Euler sampling gives an explicit bound without a Lipschitz assumption in time. We give the argument for completeness. See \citet{kruse2017randomized} for randomized integration of time-irregular equations.

\begin{proposition}[Randomized Euler sampling]
\label{prop_euler}
Let the jointly measurable fitted field $g$ be $L$-Lipschitz in response and satisfy $\|g(x,0,t)\|\le B$ uniformly. Put $h=1/P$ for a positive integer $P$. Draw independent $U_j\sim\operatorname{Unif}[jh,(j+1)h]$ for $0\le j<P$, independently of training, the covariate and the Gaussian initial state. From that state iterate
\[
 Z_{j+1}=Z_j+h g(x,Z_j,U_j).
\]
The resulting solver error satisfies $\mathcal N_{n,\Delta}\le C_L(d+B^2)/P$. For the class of Corollary \ref{cor_smooth_class} under its hypotheses, if $hL\le1/2$, then
\begin{equation}
\label{eq_euler_kl}
 \mathbb E\mathbb E_X J(\mu_{1,X},\widehat\mu^\Delta_{n,1,X})
 \le C\big\{\sqrt{I_w a_n}+P^{-1/2}\big\},
\end{equation}
where $J$ is evaluated on the corresponding densities.
\end{proposition}

\begin{proof}
Fix the fit, $x$ and $Z_0$, and write $z(t)$ for the exact trajectory, $z_j=z(jh)$. Gronwall bounds the trajectory and its speed almost everywhere by $C_L V$ with $V=B+\|Z_0\|$. The errors
\[
 \xi_j=h g(x,z_j,U_j)-
   \int_{jh}^{(j+1)h}g(x,z_j,t)\,\mathrm dt
\]
are independent and centered under this conditioning, with second moments at most $C_L h^2 V^2$. Freezing the exact state at $z_j$ costs at most $C_Lh^2V$ per interval. Thus for $k\le P$
\[
 \|Z_k-z_k\|\le
 \max_{\ell\le P}\Big\|\sum_{j<\ell}\xi_j\Big\|
       + C_L hV + Lh\sum_{j<k}\|Z_j-z_j\|.
\]
The squared maximum has conditional expectation at most $C_L h V^2$ by the $L^2$ martingale maximal inequality. Discrete Gronwall and averaging give the asserted mean square bound.

For the spline class fix also the sampled times. Each map $F_j(y)=y+h g(x,y,U_j)$ is a diffeomorphism, since inversion solves a contraction and $D F_j$ is nonsingular. Its Jacobian determinant is positive by continuity from step size zero. The inverse Lipschitz constants have product at most $(1-hL)^{-P}\le e^{2L}$. The maps and inverse compositions have uniform linear growth by iteration, using $\|F_j(0)\|\le hB$. For each coordinate $i$,
\[
 \partial_i\log\det D F_j
 =\operatorname{tr}\{(D F_j)^{-1}\partial_i D F_j\}=O(h)
\]
by the uniform second response derivatives. Pulling the Gaussian density through the inverse maps and summing these log determinants gives a score bounded by $C(1+\|y\|)$, uniformly in the times. Indeed each term is composed with an inverse partial flow with derivative norm at most $e^{2L}$. The numerical law has uniformly bounded second moment as well.

Apply the terminal comparison in Appendix \ref{app_generation_kl} to this law and the target at fixed $x$ and fixed times. The triangle inequality through the exact fitted law and the common initial state bound the resulting $W_2$ distance. Average over times using convexity of KL in either argument, since $\widehat\mu^\Delta$ integrates out the times. Cauchy--Schwarz over all randomness, Corollary \ref{cor_smooth_class} and the first part of this proof yield (\ref{eq_euler_kl}).
\end{proof}

For Theorem \ref{thm_stable_grid}, take $B=\sqrt d B_n$ in Proposition \ref{prop_euler}. By (\ref{fm_distribution_numerical_root}), $P\gtrsim d(1+B_n^2)/a_n$ steps suffice to preserve the squared Wasserstein rate for fixed weight. For the spline class $B$ is fixed, so $P\gtrsim1/a_n$ with $hL\le1/2$ suffices for both the squared Wasserstein and KL rates at fixed dimension. The KL conclusion uses the extra response regularity of this class.

\section{Supplement to Section \ref{sec_lower_bounds}}
\label{app_section6}

\subsection{An oracle inequality for independent observation blocks}
\label{app_block_oracle}
\begin{lemma}[Bounded regression with auxiliary simulation]
\label{lem_block_oracle}
Let $O_1,\ldots,O_n$ be independent copies of an observation $O$. Auxiliary variables drawn from a fixed conditional kernel given $O$ define a scalar response $V$ and input $Q$, with $f_0(Q)=\mathbb E[V\mid Q]$ and
\[
 \mathbb E[e^{z\xi}\mid Q]\leq e^{\sigma^2z^2/2},\qquad
 \xi=V-f_0(Q),\quad z\in\mathbb R.
\]
Suppose $|f_0|\leq B$ and every member of a deterministic measurable class $\mathcal F$ is bounded by $B$. For $0<\eta\leq1$, let $H(\eta)$ be its finite log covering number in the uniform norm on the input support. Fit squared loss either by conditional integration over auxiliaries given each $O_i$, or by averaging $M\geq1$ draws from that kernel within each observation block. The blocks are independent; the draws within a block need only have the stated conditional marginal law. Every measurable approximate minimizer $\widehat f\in\mathcal F$ to deterministic tolerance $\varepsilon$ satisfies
\[
 \mathbb E R(\widehat f)\leq3\inf_{f\in\mathcal F}R(f)
       +C_{B,\sigma}\{(H(\eta)+1)/n+\eta\}+2\varepsilon,
 \qquad R(f)=\mathbb E|f(Q)-f_0(Q)|^2.
\]
Losses are assumed finite simultaneously over the class. The constant is independent of $n,M$, and the auxiliary kernel, provided $B,\sigma$ are uniform.
\end{lemma}
\begin{proof}
For $a_f=f-f_0$, the excess loss $h_f=a_f^2-2a_f\xi$ has mean $R(f)$. Boundedness and the conditional sub-Gaussian moment bound give
\[
 \mathbb E|h_f|^q\leq q!C^qR(f),\qquad q\geq2.
\]
Indeed, powers of $|a_f|$ beyond the second are bounded by powers of $2B$, while the conditional moments of $\xi$ are bounded by $q!C_\sigma^q$. Let $H_{i,f}$ be the conditional integral or the simulated average of $h_f$ in block $i$. Jensen's inequality gives the same moment bound for $H_{i,f}$, and centering changes only $C$. Thus $\mathbb EH_{i,f}=R(f)$ and
\[
 \mathbb E|H_{i,f}-R(f)|^q\leq q!C^qR(f),
\]
uniformly in $M$. No independence within a block or across its time evaluations is used.

Bernstein's inequality, a union bound on an $\eta$-net, and absorption of the square-root term give
\[
 \left|n^{-1}\sum_iH_{i,f}-R(f)\right|
 \leq\tfrac12R(f)+C\{H(\eta)+z\}/n
\]
at all net centers outside an event of probability $2e^{-z}$. At uniform distance $\eta$, excess losses differ by at most $C\eta(1+|\xi|)$ and risks by at most $C\eta$. Conditional sub-Gaussianity gives an exponential moment for $|\xi|$; Jensen preserves it under block averaging. Another Bernstein bound controls the empirical envelope by $C(1+\sqrt{z/n}+z/n)$ outside an event of probability $e^{-z}$. Since $\eta\leq1$, net extension adds at most $C\{\eta+(H(\eta)+z)/n\}$.

The original squared loss and this excess loss differ by a candidate-independent term. Comparing the approximate minimizer to any candidate in the relative deviation inequality gives $3R(f)+C\{\eta+(H(\eta)+z)/n\}+2\varepsilon$. Taking the infimum and integrating the exponential probability bound proves the result.
\end{proof}

\subsection{Proof for the varying-weight mixture model}
\label{app_shape_mixture}

\begin{proof}[Proof of Theorem \ref{thm_shape_mixture}]
Represent the endpoint by $Y_1=rS+E$, where $P(S=1\mid X)=p(X)$, $P(S=-1\mid X)=1-p(X)$, and $E,Y_0$ are independent standard Gaussians independent of $(X,S)$. Given $(X,S)$, the centered state $aY_0+bE$ and centered velocity $\dot aY_0+\dot bE$ are jointly Gaussian with covariance $a\dot a+b\dot b=0$. They are independent, and the conditional velocity mean is $r\dot bS$. Bayes' formula gives posterior odds $p(x)e^{2rb(t)y}/\{1-p(x)\}$, proving (\ref{shape_field}). The same argument holds for every candidate weight $u$.

Differentiating in the response gives
\[
 0\leq\partial_y f_u
 =r^2 b(t)\dot b(t)\operatorname{sech}^2
       \left(rb(t)y+\tfrac12\log\frac{u(x)}{1-u(x)}\right)
 \leq\pi r^2/4=L_r.
\]
The field is bounded by $\pi r/2$ and has a uniform global Lipschitz bound. Proposition \ref{prop_ode_identification}, applied to the interpolation with weight $u(x)$, identifies its unique flow with the candidate mixture marginals. These statements hold for any measurable $u$, including a fitted one, and give finite second moments. Since
\[
 \left|\frac{\mathrm d}{\mathrm du}
            \left(\tfrac12\log\frac u{1-u}\right)\right|
 \leq\{2\epsilon(1-\epsilon)\}^{-1},
\]
the $1$-Lipschitz property of $\tanh$ gives
$|f_u-f_p|\leq C|\dot b|\,|u-p|$, uniformly in $y,t$.
This bounds the velocity risk by $C\|u-p\|_2^2$. The time-dependent bound $\ell(t)=r^2b(t)\dot b(t)$ integrates to $r^2/2$, so Theorem \ref{thm_fm_distribution} with $w=1$ gives the middle inequality of (\ref{shape_risk_equivalence}); the squared difference of the two mixture means gives its first inequality with $c=4r^2$.

Approximate scalar weights on the cube, or use the manifold chart construction without response/time coordinates. At tolerance $\delta_n$, take a fixed ambient architecture with bounded parameters, all admissible sparsity patterns, input clipping to a containing box, and output clipping to $[\epsilon,1-\epsilon]$. The deterministic bounds depend only on the fixed ball and geometry, include clipping, and satisfy
\[
 s_n\leq C\delta_n^{-d_X/\beta}\log(2n),\qquad
 L_n\leq C\log(2n),\qquad N_{\mathrm{par},n}\leq n^C,
\]
with polynomial width and parameter bounds. The class uniformly contains the scalar approximants. Lemma \ref{lem_fm_parameter_entropy}, including support selection, gives on $\mathcal X_0$, at $\eta=cn^{-2}$,
\[
 \log N(\eta,\mathcal U_n,\|\cdot\|_{\infty,\mathcal X_0})
 \leq C s_n\log^2(2n)
 \leq C\delta_n^{-d_X/\beta}\log^3(2n).
\]
Here the scalar norm is the supremum over covariates in $\mathcal X_0$. The fixed transformation in (\ref{shape_field}) satisfies
\[
 \|f_u-f_v\|_{\infty,\mathcal X_0}
 \leq C\|u-v\|_{\infty,\mathcal X_0}.
\]
Thus field entropy has the same order. Finite unions of closed bounded parameter sets are compact. Loss continuity, justified for the integrated objective by bounded fields and finite conditional target moments, gives measurable minimizers.

The fixed field transformation need not be ReLU. To avoid truncation logarithms, put $\omega=\pi/2$, $\xi_t=V_t-f_p(Q_t)$, and $G_t=a(t)Y_0+b(t)E$ and $H_t=\dot a(t)Y_0+\dot b(t)E$. The pair is jointly Gaussian and independent of $(X,S)$, with
\[
 \operatorname{Cov}(G_t,H_t)=a\dot a+b\dot b=0,\qquad
 \operatorname{Var}(H_t)=\dot a^2+\dot b^2=\omega^2.
\]
Hence $H_t$ is independent of $(X,S,G_t)$, and therefore of the state $Y_t=rb(t)S+G_t$ and the sign. Conditionally on $Q_t=(X,Y_t,t)$,
\[
 \xi_t=r\dot b(t)\{S-\mathbb E[S\mid Q_t]\}+\omega Z,
 \qquad Z\sim N(0,1),
\]
where $Z$ is independent of the posterior sign. The first term is centered and has range length at most $2r|\dot b(t)|$. Hoeffding's lemma gives
\[
 \mathbb E[e^{z\xi_t}\mid Q_t]
 \leq\exp\{z^2\omega^2(1+r^2)/2\},\qquad z\in\mathbb R.
\]
Apply Lemma \ref{lem_block_oracle} with $O_i=(X_i,\mathsf Y_i)$, auxiliaries $(Y_0,T)$, input $Q=(X,Y_T,T)$, and response $V_T$. The preceding bound supplies a common $\sigma^2=\omega^2(1+r^2)$, while $B=\pi r/2$ bounds both the true and candidate fields. For $R_p(u)=\mathcal E_{1,p}(f_u)$, it yields
\begin{equation}
\label{shape_model_oracle}
 \mathbb E R_p(\widehat u_n)
 \leq3\inf_{u\in\mathcal U_n}R_p(u)
 +C\left\{\frac{H_{n,\mathcal X_0}^{\infty}(\eta)+1}{n}+\eta\right\}
 +2\varepsilon_{\mathrm{opt}}.
\end{equation}
The constant in (\ref{shape_model_oracle}) is uniform over $p\in\Pi_\beta$ and $M\geq1$. Substituting approximation and entropy gives
\[
 \mathbb E\mathcal E_{1,p}(f_{\widehat u_n})
 \leq C\{\delta_n^2+\delta_n^{-d_X/\beta}\log^3(2n)/n\}
 +2\varepsilon_{\mathrm{opt}}.
\]
Balance with the capped tolerance in part (b), enlarging $C$ for small $n$, and use (\ref{shape_risk_equivalence}) for generation. The scalar-to-field bound is uniform in responses, so no expanding-state approximation is needed.

For part (c) use disjoint H\"older bumps around the constant weight $1/2$, with amplitude small enough to remain inside $[\epsilon,1-\epsilon]$ and the stated ball. Conditional on $X=x$, adjoining the latent sign and then generating a Gaussian component gives, by data processing,
\[
 \mathrm{KL}(\mu_{p,x},\mu_{p',x})
 \leq\mathrm{KL}(\operatorname{Ber}(p(x)),
                        \operatorname{Ber}(p'(x)))
 \leq C_\epsilon|p(x)-p'(x)|^2.
\]
Thus the sample KL divergence is at most $C_\epsilon n\|p-p'\|_2^2$. On the cube, or in a fixed chart under the regular manifold design, the bump-testing argument of Appendix \ref{app_lower_bounds} gives minimax weight-estimation risk at least $cn^{-2\beta/(2\beta+d_X)}$. For any conditional-law estimator of finite risk, its conditional mean $\widehat m$ exists almost everywhere and
\[
 W_2^2(\widehat\mu_x,\mu_{p,x})
 \geq |\widehat m(x)-r(2p(x)-1)|^2
 =4r^2\left|\frac{\widehat m(x)/r+1}{2}-p(x)\right|^2.
\]
Clipping this inferred weight proves the lower bound for arbitrary conditional-law estimators. Randomization cannot improve testing, since it appends a common conditional kernel to the data.
\end{proof}

\subsection{KL comparison for the mixture benchmark}
\label{app_shape_kl}

\begin{proof}[Proof of Corollary \ref{cor_shape_kl}]
Fix $x$ and let $h_+,h_-$ be the densities of $N(r,1),N(-r,1)$. Adjoining the component indicator and using data processing and the Bernoulli chi-squared bound gives, for $v,z\in[\epsilon,1-\epsilon]$,
\[
 \mathrm{KL}(\mu_{v,x}\|\mu_{z,x})
 \leq\mathrm{KL}(\operatorname{Ber}(v(x))\|
                    \operatorname{Ber}(z(x)))
 \leq\frac{|v(x)-z(x)|^2}{z(x)\{1-z(x)\}}
 \leq\frac{|v(x)-z(x)|^2}{\epsilon(1-\epsilon)}.
\]
Using total variation in the convention $\mathrm{TV}(P,Q)=\sup_A|P(A)-Q(A)|$, we have
\[
 \mathrm{TV}(\mu_{u,x},\mu_{p,x})
 =|u(x)-p(x)|\,\mathrm{TV}(N(r,1),N(-r,1))
 =a_r|u(x)-p(x)|.
\]
Pinsker's inequality supplies the lower bound in both directions. Average over $X$ and use (\ref{shape_risk_equivalence}), whose mean lower bound has constant $4r^2$, to obtain
\[
 \|u-p\|_{L^2(P_X)}^2
 \leq\frac{e^{r^2}}{4r^2}\mathcal E_{1,p}(f_u).
\]
This proves (\ref{shape_kl_equivalence}); Theorem \ref{thm_shape_mixture}(b) gives (\ref{shape_kl_neural_rate}).

We also check the general KL hypotheses directly. The candidate density at time $t$ is
\begin{align*}
 \rho_{u,t,x}(y)&=u(x)\phi(y-rb(t))+
                       \{1-u(x)\}\phi(y+rb(t)),\\
 \nabla_y\log\rho_{u,t,x}(y)&=-y+rb(t)T_u(x,y,t).
\end{align*}
All candidate-to-population density ratios are at most $(1-\epsilon)/\epsilon$. Moreover,
\[
 |\partial_u T_u|\leq\{2\epsilon(1-\epsilon)\}^{-1},\qquad
 |\partial_y^2 f_u|\leq 2r^3|b(t)^2\dot b(t)|.
\]
Together with the existing bounds on $f_u$ and $\partial_y f_u$, this verifies (\ref{fm_kl_regularity}) uniformly over measurable weights, including fitted weights. The score formula gives
\[
 \mathcal J_{n,1}
 \leq C_{r,\epsilon}\|u-p\|_{L^2(P_X)}^2
 \leq C_{r,\epsilon}\mathcal E_{1,p}(f_u).
\]
No derivative with respect to $x$ is required in any of these checks.

Finally, under the assumptions of Theorem \ref{thm_shape_mixture}(c), an arbitrary conditional-law estimator $\widehat\mu_x$ induces the measurable weight estimator
\[
 \widetilde p(x)=\operatorname{clip}_{[\epsilon,1-\epsilon]}
 \left\{\frac{\widehat\mu_x((0,\infty))-\Phi(-r)}{a_r}\right\}.
\]
Since $\mu_{p,x}((0,\infty))=\Phi(-r)+a_r p(x)$, clipping and Pinsker give, for either ordered pair $(P,Q)=(\mu_{p,x},\widehat\mu_x)$ or $(\widehat\mu_x,\mu_{p,x})$,
\[
 |\widetilde p(x)-p(x)|^2
 \leq a_r^{-2}\mathrm{TV}(P,Q)^2
 \leq(2a_r^2)^{-1}\mathrm{KL}(P\|Q).
\]
The inequality remains valid if KL is infinite. The weight-estimation lower bound from Appendix \ref{app_lower_bounds} therefore proves the asserted minimax lower bound for either KL loss over all conditional-law estimators, without a moment assumption on their outputs.
\end{proof}

\subsection{Projection and testing for the mixture weight}
\label{app_lower_bounds}
For comparison with flow matching, the transformed response $Z=(Y_1/r+1)/2$ has conditional mean $p(X)$ and uniformly bounded conditional second moment. If $P_X$ is known, use an orthonormal basis of piecewise polynomials of degree $\lceil\beta\rceil-1$ on cells of side $J^{-1}$, using chartwise cells and the partition of unity on the manifold. Remove linear dependencies before orthonormalization. Estimating each coefficient by the sample average of $Z$ times its basis function contributes variance $O(1/n)$. There are $O(J^{d_X})$ coefficients, and local Taylor approximation gives squared bias $O(J^{-2\beta})$. Clipping the estimate to $[\epsilon,1-\epsilon]$ and taking $J=\lceil n^{1/(2\beta+d_X)}\rceil$ therefore gives the same order by (\ref{shape_risk_equivalence}) and (\ref{shape_kl_equivalence}).

\paragraph*{Bump testing}
Choose a nonzero smooth function $\psi$ compactly supported inside a unit coordinate cube. In the covariate cube, or in a coordinate cube compactly inside one manifold chart, place $N\asymp J^{d_X}$ disjoint cells of side $h=J^{-1}$ with corners $z_j$. In those coordinates set
\[
 p_\vartheta=\tfrac12+a_*h^\beta
       \sum_{j=1}^N\vartheta_j\psi((\,\cdot-z_j)/h),
 \qquad \vartheta\in\{0,1\}^N,
\]
and set $p_\vartheta=1/2$ outside the chart in the manifold case. The neighborhood assumption in part (c) permits a fixed small $a_*>0$ for which every alternative belongs to $\Pi_\beta$. The regular design and bounded chart Jacobian imply that neighboring alternatives have squared $L^2(P_X)$ distance comparable to $a_*^2h^{2\beta+d_X}$. The mixture KL bound in the preceding proof gives sample KL at most $Cna_*^2h^{2\beta+d_X}$. With $J=\lceil n^{1/(2\beta+d_X)}\rceil$ and $a_*$ sufficiently small, this is at most $1/8$, so Pinsker's inequality bounds neighboring total variation by $1/4$.

Decode each bit of any weight estimate by the closer restriction in $L^2(P_X)$ on its cell. An incorrect bit incurs squared error at least one quarter of the neighboring squared distance; neighboring testing errors sum to at least $3/4$. Averaging over bit vectors and summing cells gives risk at least
\[
 cN a_*^2h^{2\beta+d_X}\geq c'n^{-2\beta/(2\beta+d_X)}.
\]
Common conditional randomization cannot increase total variation. The conditional-mean comparison in the preceding proof transfers this weight lower bound to arbitrary conditional-law estimators, completing part (c).

\section{Computational details for the numerical illustrations}
\label{app_experiment_details}

\subsection{Exact variance of the location estimator}
\label{app_location_budget}
\begin{proof}[Proof of Proposition \ref{prop_location_budget}]
Write $D_i=\sum_j C_{ij}$ and $Q=\sum_{ij}C_{ij}^2/D^2$. The only corner where $D$ vanishes has all $T_{ij}=1$. There $D$ is comparable to $\sum_{ij}(1-T_{ij})^2$, so $\mathbb E D^{-1}<\infty$ for $N>2$. Conditional on all times, the mean is $\theta_0$ and the variance is
\[
 \frac{\sum_i D_i^2+\sum_{ij}C_{ij}(1-C_{ij})}{D^2}.
\]
The first term accounts for reuse of an observation within each block and the second for the independent reference draws. Exchangeability gives $\mathbb E[D_i/D]=1/n$, hence the stated conditional mean given $S_n$ and the decomposition by total variance.

The diagonal squares cancel. Among ordered pairs of distinct indices a fraction $(M-1)/(N-1)$ share an observation. By exchangeability,
\[
 V_{n,M}=\mathbb E[D^{-1}]+\frac{M-1}{N-1}(1-\mathbb E Q).
\]
Each $C=C_{ij}$ has density $1/(\pi\sqrt{c(1-c)})$ on $(0,1)$. Integration by parts gives $\mathbb E[(C-1/2)u(C)]=\mathbb E[C(1-C)u'(C)]$. Fix the other times, take $u(C)=1/D$ and sum over the indices. Since $D^{-1}$ is integrable and $Q\leq1$, this gives
\[
 1-\frac N2\mathbb E[D^{-1}]=-\mathbb E[D^{-1}]+\mathbb E Q.
\]
Substitution gives (\ref{eq_location_variance}).

The mean of $N+1$ observations is the average of their leave-one-out means. Strict Jensen for $z\mapsto1/(2z)$ and exchangeability give $A_{N+1}<A_N$. The other factor in (\ref{eq_location_variance}) is nonincreasing in $M$. Moreover $Q\geq1/N$ yields $A_N\leq(N-1)/(N-2)$. For $\bar C=D/N$, $\operatorname{Var}(\bar C)=1/(8N)$, whence
\[
 A_N=1+2\mathbb E[(\bar C-1/2)^2/\bar C]\geq1+1/(4N).
\]
Together these bounds give $V_{n,M}-1/n\asymp1/N$. For the lower bound use $(n-1)/(n(N-1))\geq1/(2N)$ if $n\geq2$ and the bound on $A_N-1$ if $n=1$.

The Gaussian noise in the interpolant is independent of its derivative because $a^2+b^2=1$. Thus $v^*=\dot b\,\theta_0$. The fitted flow translates the reference by $\widehat\theta_{n,M}$, and $\int_0^1\dot b(t)^2\,\mathrm dt=\pi^2/8$. The Gaussian loss formulas and unbiasedness give the remaining assertions.
\end{proof}

For Figure \ref{fig_targeted_experiments}(a), the Laplace representation of $D^{-1}$ and the arcsine density yield
$A_N=\int_0^\infty e^{-u}I_0(u/N)^N\,\mathrm du$, with $I_0$ the modified Bessel function of order zero. Increasing the Gauss--Legendre order from 128 to 192 and the upper limit from 90 to 130 changed $A_N$ by less than $3\times10^{-12}$ at every plotted integer budget.

\subsection{Mixture comparators and optimization diagnostics}
Let $B(x)\in\mathbb R^9$ denote the linear hat basis on the nine knots and let $u_c(x)=B(x)^\top c$, $c\in[0.1,0.9]^9$. Response regression minimizes
\[
 \sum_{i=1}^n\{(\mathsf Y_i+1)/2-B(X_i)^\top c\}^2
\]
by a box-constrained least-squares solver. Clipping an unconstrained least-squares solution is used only to initialize flow matching; it is not the regression comparator. The maximum regression KKT residual over the 90 fits was $3.12\times10^{-13}$.

Mixture maximum likelihood minimizes the convex average negative log likelihood
\[
 F_n(c)=-\frac1n\sum_{i=1}^n\log\left[
    u_c(X_i)\varphi(\mathsf Y_i-1)
       +\{1-u_c(X_i)\}\varphi(\mathsf Y_i+1)\right],
\]
where $\varphi$ is the standard Gaussian density. We use analytic gradients and L-BFGS-B from the constrained regression solution and the constant $0.5$. Convexity gives the computable bound
\[
 F_n(c)-\inf_{z\in[0.1,0.9]^9}F_n(z)
 \leq\max_{z\in[0.1,0.9]^9}\nabla F_n(c)^\top(c-z).
\]
The maximum on the right is evaluated coordinatewise, choosing $z_j=0.1$ when the gradient coordinate is nonnegative and $z_j=0.9$ otherwise. All 90 selected MLE runs converged; maximum projected-gradient residual, convex gap bound, and two-start objective gap were $6.45\times10^{-9}$, $1.60\times10^{-8}$, and $1.12\times10^{-15}$, respectively. These floating-point checks do not provide interval-certified error bounds. The nonconvex flow-matching problem has only the local diagnostics reported in Section \ref{sec_experiments} and Appendix \ref{sub_budget_detail}.

The archive \texttt{cfma3\_experiments.zip} contains scripts, seeds, coefficients, numerical checks and raw and paired results. The script \texttt{code/reproduce.py} computes the curves and paired comparisons in Figure \ref{fig_targeted_experiments} from the saved results and the analytic formulas. The mixture data use NumPy's default generator with seed 20260924. The comparison script replays the observed and auxiliary draws in the original order. Every saved flow-matching objective agrees with its replayed double-precision value. Standard errors of differences are the sample standard deviations of the 30 within-dataset differences divided by $\sqrt{30}$.

\subsection{Population integration and numerical flow checks}
Covariate integration uses eight Gauss--Legendre nodes in each spline cell, avoiding knot crossings. Velocity risk is evaluated under the true interpolation mixture with 32 time nodes and 32 Gauss--Hermite nodes for each Gaussian component. Conditional terminal squared Wasserstein distance uses the one-dimensional quantile formula with 256 Gauss--Legendre nodes. The candidate and target quantiles are computed from their known mixture CDFs. Fourth-order Runge--Kutta uses 128 time steps and is checked against the candidate mixture quantiles, separating numerical generation error from fitting error. Across all 270 fits, the largest quadrature-based squared Wasserstein discrepancy between the numerical flow and its candidate mixture is $4.63\times10^{-21}$.

For KL, let $p_x$ and $q_x$ be the target and candidate mixture densities. We evaluate $\int p_x\log(p_x/q_x)$ and $\int q_x\log(q_x/p_x)$ using Gaussian-component expectations with 64 Gauss--Hermite nodes per component and log-sum-exp density evaluation. The first fit at each sample size, selected before examining results, is reevaluated for each method with every quadrature order doubled and 256 Runge--Kutta steps. The largest velocity or terminal-risk change is $1.64\times10^{-8}$; the largest KL change is $4.28\times10^{-9}$. These checks assess convergence numerically and are not interval bounds.

The constrained population $L^2(P_X)$ projection of $p$ uses 32 nodes per spline cell. Doubling this order changed the coefficients by at most $1.12\times10^{-15}$. Its velocity risk and squared Wasserstein risk are $1.1243\times10^{-4}$ and $1.3201\times10^{-4}$, respectively. Forward and reverse KL are $3.7788\times10^{-5}$ and $3.7685\times10^{-5}$. This projection minimizes weight MSE alone.

For the endpoint-cancellation diagnostic, use the first flow-matching fit at $n=2048$, selected in advance, on 41 covariates in $[0,1]$ and 81 response values in $[-4,4]$. At $1-t=10^{-8}$, the separate terms $\alpha y$ and $\kappa m_u$ have maximum magnitude about $4\times10^8$, whereas the cancelled field has maximum magnitude $2.47\times10^{-8}$. Direct double-precision subtraction differs from the stable expression by up to $8.18\times10^{-8}$. The generation solver always uses the cancelled expression, including its zero endpoint value.

\subsection{Paired simulation budgets and integrated reference}
\label{sub_budget_detail}
The script \texttt{budget.py} replays all 90 datasets and their first eight time and reference draws per observation. Independent streams with seeds 20261216, 20261215 and 20261217 supply 56 more pairs per observation for $n=128,512,2048$, respectively. Each budget uses the first $M$ pairs. All 90 saved $M=8$ objectives were reproduced exactly. Refitting changed the squared Wasserstein risks by less than $3.6\times10^{-15}$.

The integrated reference uses 24 Gauss--Legendre time nodes and 32 Gauss--Hermite nodes for the Gaussian reference per observation. We refitted all 30 datasets at $n=512$ and the first dataset at each other sample size with $48\times64$ nodes. The largest changes in knot values, weight MSE and squared Wasserstein risk were $3.08\times10^{-8}$, $5.73\times10^{-11}$ and $3.36\times10^{-10}$, respectively. For the first dataset at each sample size we doubled the covariate and quantile orders for risk evaluation at every budget and both quadrature resolutions. The maximum change in squared Wasserstein risk was $1.61\times10^{-8}$.

All 572 fits, including quadrature checks, used the same two initializations and L-BFGS-B settings. Both starts converged in every fit. The largest selected projected-gradient residual was $2.40\times10^{-7}$ and the largest two-start objective gap was $8.92\times10^{-13}$. These are local diagnostics. Timings include both optimizations and exclude input preparation, quadrature construction and risk evaluation. We used Python 3.12, NumPy 2.3.5 and SciPy 1.18.1 on an Intel CPU with single-threaded BLAS.

\begin{table}[!htbp]
\centering\small
\caption{Paired simulation budgets at $n=128$ and $2048$. As in Table \ref{tab_budget}, risks and paired differences are in units of $10^{-3}$, with standard errors over 30 datasets in parentheses. The last column gives median optimization time in milliseconds.}
\label{tab_budget_other}
\setlength{\tabcolsep}{4pt}
\begin{tabular}{@{}lrrrrr@{}}
\toprule
$M$ & Weight MSE & Squared $W_2$ & $\Delta$ MSE & $\Delta W_2^2$ & Time\\
\midrule
\multicolumn{6}{@{}l}{$n=128$}\\
$1$ & 42.33 (3.20) & 188.44 (13.60) & 17.78 (3.17) & 77.59 (13.53) & 3.9\\
$4$ & 28.95 (2.61) & 129.69 (11.13) & 4.40 (2.07) & 18.84 (8.87) & 4.8\\
$8$ & 25.93 (1.84) & 116.99 (7.96) & 1.38 (1.26) & 6.14 (5.45) & 5.4\\
$16$ & 24.69 (1.95) & 111.29 (8.40) & 0.15 (0.84) & 0.43 (3.71) & 6.7\\
$64$ & 24.03 (2.06) & 108.51 (8.90) & -0.52 (0.53) & -2.34 (2.31) & 12.8\\
Integrated & 24.55 (2.06) & 110.85 (8.92) & --- & --- & 139.8\\
\midrule
\multicolumn{6}{@{}l}{$n=2048$}\\
$1$ & 4.34 (0.34) & 20.19 (1.57) & 2.48 (0.31) & 11.46 (1.39) & 3.6\\
$4$ & 2.31 (0.15) & 10.86 (0.72) & 0.44 (0.10) & 2.13 (0.46) & 6.6\\
$8$ & 2.13 (0.15) & 10.00 (0.72) & 0.27 (0.07) & 1.26 (0.34) & 10.5\\
$16$ & 2.04 (0.14) & 9.55 (0.65) & 0.17 (0.06) & 0.82 (0.28) & 17.1\\
$64$ & 1.87 (0.14) & 8.77 (0.66) & 0.01 (0.04) & 0.04 (0.17) & 150.3\\
Integrated & 1.86 (0.15) & 8.73 (0.72) & --- & --- & 1640.3\\
\bottomrule
\end{tabular}
\end{table}

\newpage
\subsection{Oscillatory KL and reciprocal-weight diagnostics}
For Example \ref{ex_kl_oscillations}, the exact time-$t$ flow used by the code is
\[
 \Phi_{N,t}(y)=y+\frac2N\operatorname{atan2}\!\left(
    \tanh(t/2)\sin(Ny),\,1-\tanh(t/2)\cos(Ny)\right).
\]
The second argument is positive for $|t|\leq1$, so this expression defines a continuous displacement without branch unwrapping. The inverse is obtained with $t=-1$. Composite Gauss--Legendre quadrature has cells no wider than one period $2\pi/N$. Orders 32 and 64 on $[-10,10]$, followed by a radius-12 check at order 64, give a maximum change $1.28\times10^{-8}$. The reported values use order 64. For $N=1,2,4,\ldots,64$ on a fixed 801-point probe grid, the maximum exact-flow/RK4 discrepancies at 256 and 512 steps are $1.27\times10^{-12}$ and $8.02\times10^{-14}$; inverse composition agrees within $8.89\times10^{-16}$.

For $s=1/2,1$ in Theorem \ref{thm_kl_sharp} we evaluate the same maps at times $\pm N^{-s}$, with the Jacobians in that proof. For every power of two from 1 to 128 we compare order 64 on $[-12,12]$ against order 32 on $[-10,10]$. The largest change in either unscaled KL integral for these two exponents was below $3.18\times10^{-11}$. The file \texttt{fractional\_kl.csv} records both directions for all three exponents, including $s=0$. At the finer resolution the direct integrals agree with the Gaussian integration-by-parts formula to within $10^{-13}$.

\paragraph*{Translation with a vanishing weight}
\label{sub_experiment_weight_failure}
Let the independent endpoints be standard Gaussian and use trigonometric interpolation, so the population marginals are stationary and $v^*=0$. For $0<\delta<1$, set
\[
 w(t)=(1-t)^2,\qquad
 f_\delta(y,t)=\frac{2(t-1+\delta)_+}{\delta^2}.
\]
This continuous response-independent field translates every initial draw by one, while direct integration gives
\[
 \mathcal E_w(f_\delta)=\frac{2\delta}{15},\qquad
 \mathcal L(\widehat Z_1)=N(1,1),\qquad
 W_2^2(N(1,1),N(0,1))=1.
\]
Gaussian quadrature and 128-step Runge--Kutta integration on the active time interval reproduce these identities for $\delta\in\{0.2,0.1,0.05,0.02,0.01\}$. Weighted risk decreases from $0.02667$ to $0.001333$, while terminal squared Wasserstein error remains one, with numerical discrepancy below $10^{-11}$. Here $\int_0^1w^{-1}=\infty$ and $\|f_\delta\|_\infty=2/\delta$ is not uniformly bounded. This deliberate perturbation illustrates the missing weight/envelope control in Example \ref{ex_weight_failure}; it is not a fitted estimator or a violation of the distribution-transfer theorem.

\bibliography{cfma3}

\end{document}